\documentclass[a4paper,fleqn]{cas-dc}

\usepackage[authoryear]{natbib}
\usepackage{booktabs}
\usepackage{tabularx}
\usepackage{array}
\usepackage{makecell}
\usepackage{placeins}
\usepackage{capt-of}
\usepackage{pdflscape}
\usepackage[figuresright]{rotating}
\usepackage{iftex,refcount}

\AddToHook{shipout/before}{%
    \ifnum\value{page}=\getpagerefnumber{tab:sota_comparison}\relax
        \ifPDFTeX
            \pdfpageattr\expandafter{\the\pdfpageattr /Rotate 90}%
        \fi
        \ifLuaTeX
            \pdfvariable pageattr\expandafter{%
                \the\pdfvariable pageattr /Rotate 90}%
        \fi
        \ifXeTeX
            \setbox\ShipoutBox=\vbox{%
                \box\ShipoutBox
            }%
        \fi
    \fi
}

\ExplSyntaxOn
\cs_gset:Npn \__first_footerline:
{
    \group_begin:
    \small
    \sffamily
    \__short_authors:
    \group_end:
}
\ExplSyntaxOff

\begin{document}
\let\WriteBookmarks\relax
\renewcommand{\floatpagefraction}{0.80}
\renewcommand{\dblfloatpagefraction}{0.85}
\renewcommand{\topfraction}{0.9}
\renewcommand{\textfraction}{0.1}

\setcounter{topnumber}{4}
\setcounter{totalnumber}{5}

\setlength{\floatsep}{8pt plus 2pt minus 2pt}
\setlength{\textfloatsep}{10pt plus 2pt minus 2pt}

\shorttitle{}    

\shortauthors{L. Ji et al.}  

\title [mode = title]{Open-Vocabulary Oriented Object Detection in Remote Sensing Imagery via Consistency-Guided Incomplete Annotation Handling}  

\author[1]{Linxia Ji}
\ead{linxia.ji@whu.edu.cn}
\credit{Conceptualization of this study, Data curation, Investigation, Writing – original draft preparation, Methodology, Validation, Formal analysis}

\author[1]{Li Yan}
\credit{Resources, Writing—review and editing, Supervision, Funding acquisition, Project administration}

\author[1]{Changjun Chen}
\credit{Investigation, Writing—review and editing, Supervision, Project administration}

\author[1]{Hao Wu}
\credit{Writing—review and editing, Formal analysis}

\author[1]{Longze Zhu}
\credit{Writing—review and editing, Formal analysis}

\author[1]{Shengming Xu}
\credit{Writing—review and editing}

\author[1]{Tengfei Wang}
\credit{Writing—review and editing, Validation}

\author[1]{Hong Xie}
\cormark[1]
\credit{Conceptualization of this study, Project administration, Investigation, Writing—review and editing, Supervision}

\affiliation[1]{organization={School of Geodesy and Geomatics, Wuhan University},
            city={Wuhan},
            postcode={430079}, 
            state={},
            country={China}}

\cortext[1]{Corresponding author: Hong Xie (hxie@sgg.whu.edu.cn)}

\begin{abstract}
Open-vocabulary object detection (OVD) enables dynamic category specification via text prompts, providing a flexible paradigm for remote sensing applications with varying detection requirements. However, OVD heavily relies on large-scale training data with extensive category coverage, driving the integration of existing multi-source remote sensing datasets. Nevertheless, integrating these datasets for joint training still faces significant challenges. Firstly, the heterogeneity of multi-source datasets in annotation formats, image dimensions, and category terminology hinders their straightforward joint training. Additionally, inconsistent annotation completeness across datasets introduces conflicting supervision from unannotated objects. Furthermore, the limited granularity of cross-modal alignment impedes the effective discrimination of fine-grained categories. To address these issues, this paper proposes Geo-DINO, a framework specifically designed for open-vocabulary oriented detection in remote sensing imagery. First, a unified data organization and training strategy is established, integrating selective horizontal-to-oriented box conversion, category prompt expansion, and dynamic resolution with dynamic batching to achieve efficient multi-source joint training. Second, a consistency-guided missing-annotation handling strategy is developed without requiring auxiliary teacher models. This strategy first leverages cross-layer prediction consistency to mine suspected unannotated objects online and suppress their erroneous negative supervision. Cross-epoch stability filtering then converts these mined candidates into supplementary annotations, recovering their positive sample utility for subsequent self-training. Lastly, a phrase-level visual-semantic alignment mechanism is introduced to elevate supervision granularity from local tokens to holistic category phrases. During inference, token and phrase scores are further fused for candidate reranking, significantly enhancing fine-grained category discrimination. Experiments on 11 established datasets demonstrate that the proposed Geo-DINO achieves highly competitive detection accuracy compared to existing advanced OVD methods. Finally, zero-shot cross-dataset evaluations on four unseen datasets further validate its robust generalization capability. This study delivers a practical and effective solution for open-vocabulary oriented detection across diverse remote sensing scenarios. The code and models will be released at \href{https://github.com/jilinxia0825/Geo-DINO}{https://github.com/jilinxia0825/Geo-DINO}.

\end{abstract}




\maketitle

\section{Introduction}\label{sec1}

Object detection in remote sensing imagery provides object-level spatial information for urban management~\citep{chen2023building}, traffic monitoring~\citep{du2018uavdt,krajewski2018highd}, resource surveys~\citep{brandt2020trees,weinstein2021treecrowns}, and emergency response~\citep{zheng2021changeos}. Compared with natural images, remote sensing imagery is characterized by substantial scale variations, arbitrary object orientations, and dense spatial distributions. Oriented bounding boxes (OBBs) more accurately represent object location, size, and orientation, thereby establishing them as a more suitable choice for remote sensing object detection~\citep{ding2022dotav2}. However, traditional oriented detectors rely on predefined categories, and expanding their category coverage typically requires additional annotations and retraining, limiting their flexibility in meeting diverse detection requirements~\citep{li2024castdet,huang2025openrsd}. Open-vocabulary object detection (OVD) enables target categories to be dynamically specified through text prompts, providing a flexible paradigm for extending detection beyond predefined categories~\citep{zareian2021ovrcnn}.

Advances in vision--language models have accelerated the development of OVD. CLIP~\citep{radford2021clip} pioneeringly establishes a shared semantic space between visual and textual modalities through image-text contrastive learning. Subsequent studies~\citep{zareian2021ovrcnn,gu2022vild,zhong2022regionclip} explored how to transfer knowledge from pretrained vision--language models to conventional object detectors. GLIP~\citep{li2022glip} extends vision–language alignment to the object level by reformulating object detection as phrase grounding. Grounding DINO~\citep{liu2024groundingdino} further incorporated language guidance into the DEtection TRansformer (DETR) framework, achieving deep vision-language interaction via a cross-modality encoder and decoder. In remote sensing scenarios, domain-specific vision–language foundation models have been developed to address the domain gap with natural imagery and support open-category recognition~\citep{hu2025rsgpt,liu2024remoteclip,wang2024skyscript}. In remote sensing open-vocabulary detection, LAE-DINO~\citep{pan2025laedino} draws on a large training set assembled from multiple remote sensing datasets, while OpenRSD~\citep{huang2025openrsd} supports multimodal prompting and oriented bounding box prediction. Other studies have begun to explore cross-dataset generalization~\citep{kini2025crossview,tao2025uavovd,weng2025crossmodal} and multi-task collaboration~\citep{wei2026otadet}. Despite these advances, challenges remain in organizing multi-source supervision, handling incomplete annotations, and improving fine-grained category recognition.

First, open-vocabulary detection benefits from large-scale training data with broad category coverage. Individual aerial object detection datasets are often task-specific, with limited category coverage and object diversity, motivating the integration of multiple data sources~\citep{pan2025laedino}. Such integration must account for differences in annotation formats, image dimensions, and category terminology. In particular, some datasets adopt OBB annotations, whereas others provide only horizontal bounding boxes (HBBs), preventing their annotations from being directly combined for oriented object detection training. Furthermore, variations in image size and aspect ratio inevitably lead to uneven computational and memory demands across training batches. To reduce this variation, images are often resized or cropped to a fixed input size, potentially obscuring small-object details or truncating large objects~\citep{ding2022dotav2,li2020dmnet}. At the semantic level, different names for the same category require consistent mappings across datasets. Therefore, multi-source joint training requires simultaneously addressing issues in annotation utilization, object information preservation, and computational overhead.

Second, incomplete annotations introduce conflicting supervision during multi-source joint training. Annotation completeness varies across remote sensing datasets, and even objects within their predefined categories may remain unlabeled due to small size, dense distributions, or annotation omissions~\citep{ding2022dotav2,xu2022aitodv2}. In such cases, unmatched predictions for these objects receive negative classification supervision, which conflicts with the positive supervision for annotated instances of the same category in other datasets. This conflict hinders cross-source knowledge sharing, suppresses responses to true objects, and leaves potential positive samples underutilized. Existing studies address missing annotations through pseudo-labeling~\citep{wang2021comining}, self-supervised constraints~\citep{suri2023sparsedet}, and teacher model assistance~\citep{wang2023calibrated}. However, inaccurate pseudo-labels can compromise supervision quality, while auxiliary teacher models introduce additional computational costs. Therefore, cross-dataset joint training calls for a highly reliable and efficient missing-annotation handling strategy.

Finally, the prevalence of fine-grained similar categories in multi-source data imposes higher requirements on the granularity of vision-language alignment~\citep{sun2022fair1m,yang2026sra}. Existing token-level supervision represents categories via local tokens~\citep{liu2024groundingdino,pan2025laedino}. When different categories share a head noun but differ only in their modifiers (e.g., \textit{small vehicle} and \textit{large vehicle}), the model tends to yield high responses to all categories containing this shared word. This behavior weakens fine-grained category discrimination. Therefore, beyond relying on local tokens for alignment, it is necessary to explicitly establish a correspondence between target visual features and holistic category concepts.

To address these challenges, this study develops a comprehensive framework for open-vocabulary oriented object detection in multi-source remote sensing imagery. First, a unified data organization and training strategy is developed for heterogeneous datasets. Specifically, HBBs with reliable orientation information are selectively converted to OBBs to expand the oriented supervision for joint training. To accommodate varying image dimensions, dynamic resolution and dynamic batching are adopted to preserve object information while improving training efficiency. Additionally, semantically consistent category phrase sets are constructed to harmonize cross-dataset naming. Second, a missing-annotation handling strategy is explored to mitigate conflicting supervision across multiple datasets. Cross-layer prediction consistency is leveraged to mine suspected unannotated objects online and suppress their negative supervision. Cross-epoch stability further filters reliable candidates to serve as supplementary annotations. This entire process eliminates the need for additional forward passes or auxiliary teacher models. Lastly, a phrase-level visual-semantic alignment mechanism (PhraseAlign) is proposed to mitigate fine-grained category confusion. This mechanism elevates the supervision granularity from local tokens to holistic category phrases. During inference, token and phrase scores are fused to rerank candidate boxes, thereby significantly enhancing the discrimination of fine-grained categories. The main contributions of this study are summarized as follows:

1. A multi-source joint training strategy is developed with selective HBB-to-OBB conversion, dynamic resolution, and dynamic batching. This strategy extends training data scale and category coverage, while preserving object information and improving training efficiency.

2. A missing-annotation handling strategy is proposed without requiring auxiliary teacher models. Cross-layer consistency is leveraged to mine suspected unannotated objects online and ignore their false negative supervision. Cross-epoch stability then filters these candidates to recover potential positive samples.

3. A phrase-level visual-semantic alignment mechanism is introduced to mitigate fine-grained category confusion. By elevating supervision granularity from local tokens to holistic category phrases and fusing token and phrase scores for inference reranking, it significantly enhances fine-grained discriminative capability.

\section{Related Work}\label{sec2}

\subsection{Open-Vocabulary Object Detection}
\label{subsec3: ovd}

Conventional object detectors~\citep{ren2015faster,carion2020detr,redmon2016yolo,lin2017retinanet} predict a fixed set of predefined categories, limiting their generalizability~\citep{liu2024groundingdino}. Open-vocabulary object detection dynamically specifies categories via text prompts, transcending fixed-category constraints to recognize broader object concepts~\citep{zareian2021ovrcnn}.

Early OVD research primarily focused on transferring vision-language pre-training knowledge to region-level recognition. For instance, ViLD~\citep{gu2022vild} distills knowledge from a vision–language model pretrained on image–text pairs into a detector, aligning region representations with text and image embeddings. RegionCLIP~\citep{zhong2022regionclip} employs region-level vision–language pretraining to narrow the gap between image-level pretraining and local object recognition. Regarding supervision resource utilization, Detic~\citep{zhou2022detic} incorporates image-level classification data to expand the detection vocabulary. OWLv2~\citep{minderer2023owlv2} uses pseudo-box annotations generated from large-scale image–text data to expand the training data available for open-vocabulary detection. These studies exploit pretrained knowledge and alternative supervision to reduce reliance on exhaustive manual box annotations.

Another line of research integrates language information more deeply into detection architectures. GLIP~\citep{li2022glip} unifies object detection and phrase grounding, learning language-conditioned object representations through region-text alignment. Grounding DINO~\citep{liu2024groundingdino} further introduces cross-modal interaction at the stages of feature enhancement, query selection, and detection decoding. YOLO-World~\citep{cheng2024yoloworld} incorporates open-vocabulary recognition into a real-time detection framework via vision–language feature fusion and region–text contrastive learning. Notably, these methods differ primarily in how text features are encoded for classification. Certain approaches~\citep{gu2022vild,zhong2022regionclip,cheng2024yoloworld} embed category names or descriptions into a single holistic vector, potentially losing fine-grained semantic information. Conversely, methods like Grounding DINO~\citep{liu2024groundingdino} retain contextualized token features to facilitate fine-grained vision-language interaction. Nevertheless, its token-level classification supervision lacks explicit constraints on the complete category semantics. Consequently, token-level models tend to simultaneously produce high responses to multiple categories sharing common words, weakening the distinctions imposed by their specific modifiers (e.g., different aircraft models). This motivates us to supplement token-level interactions with explicit phrase-level discrimination.

Recent studies further refine semantic matching. SRA-Det~\citep{yang2026sra} retrieves multiple semantic facets from token-level text features and uses soft-min matching to penalize attribute mismatches. Disentangle-DINO~\citep{zhang2026disentangledino} decouples attribute and category features and employs boundary-adaptive contrastive learning to address differences between caption-level and class-level annotations. Overall, these methods emphasize attribute-sensitive matching and alignment across annotation granularities. Building upon these advances, this study elevates the alignment from fragmented query–token interactions to holistic category-level understanding. By integrating phrase-level classification supervision with inference reranking, the framework effectively mitigates the confusion among fine-grained categories.

\subsection{Open-Vocabulary Object Detection in Remote Sensing Imagery}
\label{subsec3: ovd_rs}

The established paradigms in natural images provide a foundation for open-vocabulary detection in remote sensing~\citep{huang2025openrsd}. However, significant domain gaps between remote sensing imagery and natural images in terms of imaging perspectives, object scales, and visual appearances hinder the direct adaptation of general OVD models~\citep{ding2022dotav2,pan2025laedino}. To bridge this gap, some studies~\citep{liu2024remoteclip,zhang2024georsclip} leverage diverse remote sensing image-text data to conduct domain-specific pre-training or adaptation, thereby establishing robust vision-language representations for remote sensing.

Building on these vision-language foundations, recent works have developed various strategies for remote sensing open-vocabulary detection. DescReg~\citep{zang2024descreg} regularizes class embeddings using inter-class visual similarities derived from textual descriptions, improving knowledge transfer to unseen aerial object categories. CastDet~\citep{li2024castdet} incorporates RemoteCLIP~\citep{liu2024remoteclip} as an external teacher and maintains a dynamic label queue, enabling student–teacher learning from unlabeled aerial imagery for novel-category detection. SOAR~\citep{liu2026soar} constructs foreground priors through background modeling and denoises the resulting candidate boxes to generate pseudo-labels for semi-supervised aerial detection. OpenRSD~\citep{huang2025openrsd} supports multimodal prompting and both horizontal and oriented object detection, employing different detection heads and staged training to balance accuracy and efficiency. More recently, ITC-OVAD~\citep{wei2026itcovad} uses category text to enhance visual features and visual context to refine category embeddings for remote sensing open-vocabulary detection. OTA-Det~\citep{wei2026otadet} jointly trains open-vocabulary aerial detection and visual grounding with expression-level and attribute-level supervision. These developments extend remote sensing open-vocabulary detection to unlabeled data utilization, multimodal prompting, oriented object localization, and multi-task collaboration.

Beyond algorithmic advancements, the demand for broad\-er supervision has driven the integration of multi-source data. LAE-DINO~\citep{pan2025laedino} constructs LAE-1M through dataset integration and automatic annotation, focusing on horizontal detection. OpenRSD~\citep{huang2025openrsd} integrates multiple datasets into ORSD+ and employs multi-stage training for a detector supporting both horizontal and oriented object detection. However, it remains to be investigated how heterogeneous annotations facilitate oriented detection and how to efficiently train models on images of varying dimensions under limited computational resources.

To bridge these gaps, this study combines selective HBB-to-OBB conversion and consistent category expressions to support joint oriented detection training across datasets. Dynamic resolution and dynamic batch construction further coordinate image detail preservation and training efficiency.

\subsection{Object Detection with Incomplete Annotations}
\label{subsec3: Incomplete Annot}

Incomplete annotations may cause true objects to be treated as background during training, reducing positive supervision and suppressing object responses due to erroneous negative supervision~\citep{wang2021comining,suri2023sparsedet}. Existing studies generally address this problem via two paradigms: mitigating erroneous negative supervision or recovering unannotated objects. For the former, SparseDet~\citep{suri2023sparsedet} mines potentially unannotated foreground regions and applies cross-view feature consistency constraints. For the latter, Co-mining~\citep{wang2021comining} uses two weight-sharing branches to generate pseudo-labels from original and augmented images. Additionally, Calibrated Teacher \citep{wang2023calibrated} combines confidence-calibrated teacher predictions with Focal IoU Weight to recover missing annotations. Despite their effectiveness, these methods inevitably rely on additional view processing or auxiliary teacher models, which significantly increases the training computational cost. Therefore, a highly reliable and efficient missing-annotation handling strategy is urgently required.

To this end, this study directly reuses multi-layer predictions and cross-epoch records to handle incomplete annotations. Specifically, cross-layer consistency is used to mine missing-object candidates and mask their unreliable negative supervision online, while cross-epoch stability filtering generates supplementary pseudo-annotations for self-training. This approach mitigates erroneous negative supervision and recovers potential positive samples, without additional teacher models or extra forward passes.

\section{Methods}\label{sec3}

\begin{figure*}[!t]
    \centering
    \includegraphics[width=\linewidth,page=1]{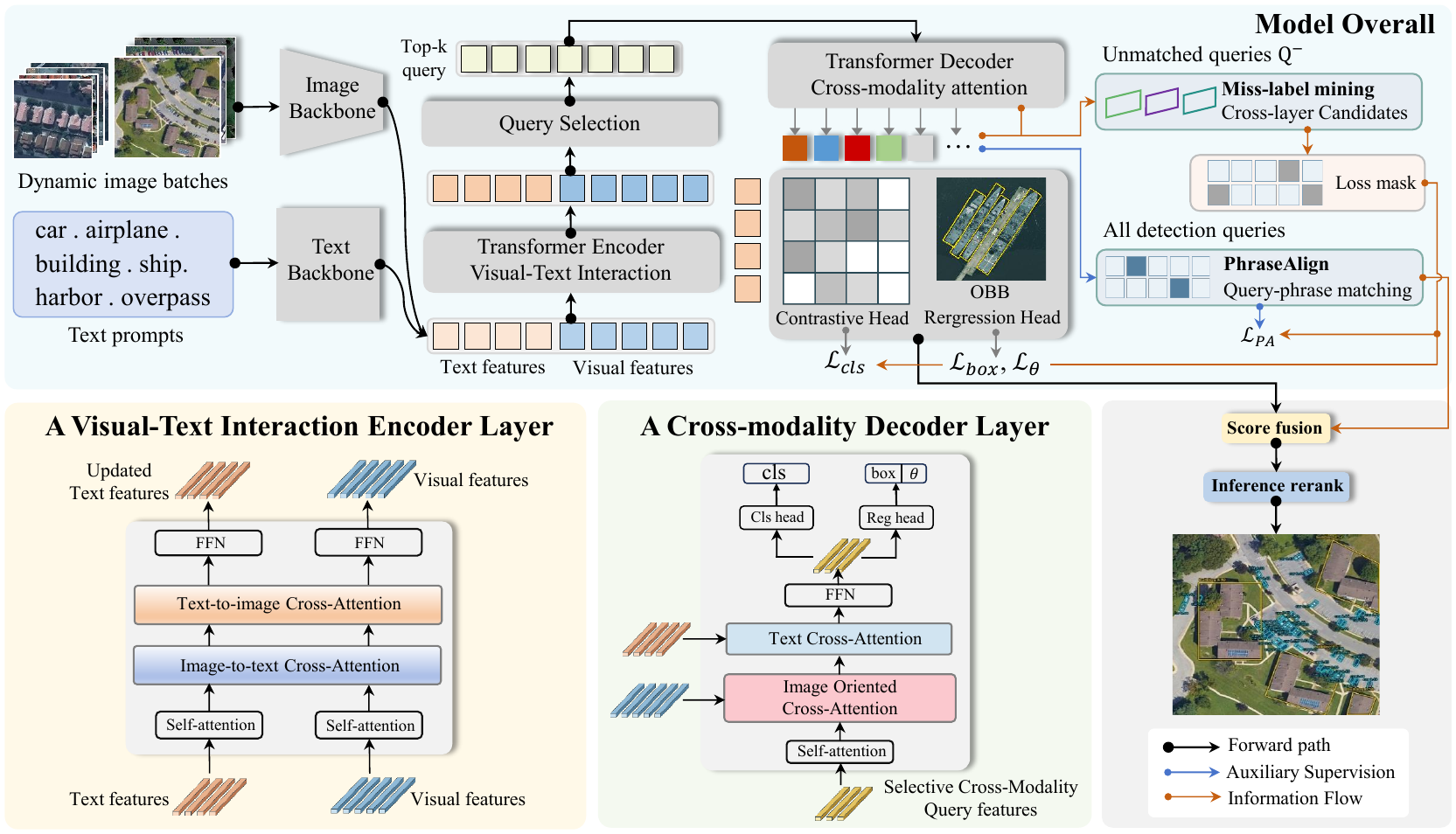}
    \caption{Overview of the proposed Geo-DINO framework for open-vocabulary oriented object detection. The architecture integrates two key mechanisms: missing-annotation mining for handling incomplete annotations and PhraseAlign for phrase-level semantic alignment.}
    \label{fig:overview}
\end{figure*}

\subsection{Overall Framework}
\label{subsec3: model_overall}

This paper presents an open-vocabulary oriented object detection framework for multi-source remote sensing imagery, as illustrated in Fig.~\ref{fig:overview}. First, multi-source aerial image datasets are integrated, and input images of varying sizes are organized into \textit{Dynamic image batches} through pixel-budget-aware input adaptation. During training, category phrases with expanded expressions are randomly sampled to construct \textit{Text prompts}, which are jointly fed into the model with the images.

Given an image and the corresponding text prompts, the \textit{Image Backbone} and \textit{Text Backbone} separately extract visual and textual features. These features are fed into a Transformer Encoder for visual-text interaction, producing cross-modal representations with category-aware semantics. The detailed implementation of the Visual-Text Interaction Encoder Layer is illustrated in Fig.~\ref{fig:overview}. Based on these representations, the \textit{Query Selection} module selects \textit{Top-k queries} as candidate object queries. The Transformer Decoder then updates these queries via self-attention, image oriented cross-attention, and text cross-attention. The structure of the Cross-modality Decoder Layer is also presented in Fig.~\ref{fig:overview}. Finally, the \textit{Contrastive Head} and \textit{Regression Head} predict object category responses and oriented bounding boxes, respectively. The classification loss, bounding box loss, and angle loss are then computed to optimize the model through backpropagation.

Building upon this framework, this paper introduces a missing-annotation handling strategy and a PhraseAlign mechanism. Specifically, online missing-annotation mining leverages the cross-layer prediction consistency of the decoder to identify potentially unannotated objects from the \textit{unmatched queries} \(\mathcal{Q}^-\), and generates a loss mask to suppress erroneous negative supervision. Simultaneously, the PhraseAlign mechanism performs \textit{query-phrase matching} on \textit{all detection queries} and computes a phrase alignment loss \(\mathcal{L}_{PA}\) to enforce the alignment between visual representations and holistic category concepts. Finally, during inference, the model integrates these token-level and phrase-level matching scores for inference reranking, yielding the final robust predictions.

\subsection{Dataset Preparation}
\label{subsec3: data_pre}

To construct a remote sensing image dataset for open-vocabulary oriented object detection, this study integrates multi-source data with native OBB annotations and data that provide only HBB annotations. Details of the datasets used for joint training are summarized in Table~\ref{tab:datasets} in Appendix \ref{data}. As shown on the left side of Fig.~\ref{fig:dataset_dynamic_training}, the multi-source data first undergo image preprocessing, including slicing large images into patches and removing low-quality or duplicate samples. Subsequently, we apply selective annotation conversion to the data annotated only with HBBs. All dataset annotations are then organized into a unified format. On this basis, category prompt expansion is employed to enrich the textual expressions for each category, yielding a large-scale multi-source training set assembled from 18 data sources for joint training.

The selective conversion of HBB annotations combines box-prompted instance segmentation with geometric fitting. Specifically, each horizontal box $[x_{\min}, y_{\min}, x_{\max}, y_{\max}]$ is fed into SAM2~\citep{ravi2025sam2} as a box prompt to generate an instance mask. Principal component analysis~\citep{pearson1901pca} is then applied to the mask pixel coordinates to estimate the dominant orientation of the object. A tight enclosing rectangle is fitted in the coordinate system defined by the principal and secondary axes. Whether to adopt the converted oriented box depends on the geometric characteristics of the object and the reliability of the orientation estimation. For near-circular or square-like objects, as well as regions with ambiguous boundaries such as bare soil areas and construction sites, the original HBBs are retained to avoid introducing unreliable orientation annotations or reducing object coverage.

Following selective conversion, all bounding boxes are represented by four corner coordinates, $[x_1,y_1,x_2,y_2,x_3,y_3, \allowbreak x_4,y_4]$, where $(x_i,y_i)$ denotes the pixel coordinates of the $i$th vertex. We then adopt a modified Object Detection and Visual Grounding (ODVG)~\citep{liu2024groundingdino} format to organize image information, instance bounding boxes, and category labels into image-level records.

Lastly, category prompt expansion establishes a set of semantically equivalent phrases for each category. The detailed principles for constructing these cross-dataset phrase sets are provided in Appendix \ref{prompt_extend}. During training, expressions are randomly sampled from the corresponding sets to construct text prompts. This procedure associates each visual category with multiple textual expressions without altering its definition. 

Ultimately, the resulting training set integrates multi-source imagery with standardized annotations, which significantly increases the number of training samples and broadens category coverage. This integration provides richer supervision, laying a solid foundation for enhancing open-vocabulary oriented object detection.

\begin{figure*}[!t]
    \centering
    \includegraphics[width=\linewidth,page=1]{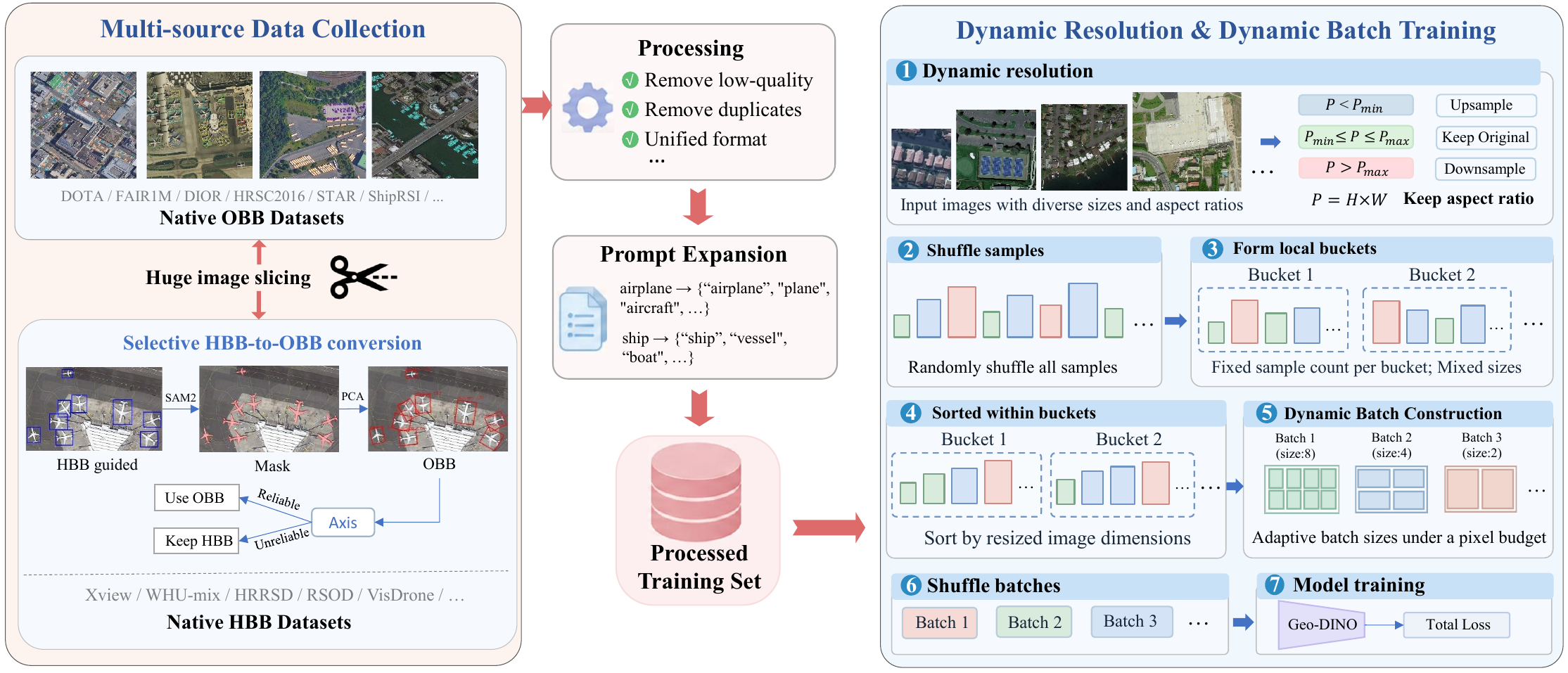}
    \caption{Overview of multi-source data preparation, dynamic resolution, and dynamic batch construction. The data preparation stage involves multi-source data collection, selective HBB-to-OBB conversion, image preprocessing, and category prompt expansion. The dynamic training stage illustrates the dynamic resolution strategy (Step 1) and the dynamic batch construction workflow (Steps 2–6). HBB, OBB, and PCA denote horizontal bounding box, oriented bounding box, and principal component analysis, respectively.}
    \label{fig:dataset_dynamic_training}
\end{figure*}

\subsection{Dynamic Resolution and Dynamic Batch Training}
\label{subsec3: dynamic_batch}

Existing OVD models~\citep{minderer2022owlvit,minderer2023owlv2,huang2025openrsd} typically resize, crop, or pad images of varying dimensions and aspect ratios to a fixed input size. While this fixed-size strategy facilitates batch training, it inevitably compromises spatial information and computational efficiency~\citep{dehghani2023navit,ding2022dotav2}. Specifically, excessive downsampling of large images can obscure local details of small, elongated, and densely distributed objects~\citep{ding2022dotav2}. Cropping may truncate objects or compromise contextual information~\citep{li2020dmnet}, while excessive padding introduces redundant computation~\citep{dehghani2023navit}. These limitations become more pronounced in multi-source joint training, as datasets differ in image size, aspect ratio, spatial resolution, and object density.

To address these limitations, this study proposes a strategy that combines dynamic resolution and dynamic batch training, as illustrated in the right part of Fig.~\ref{fig:dataset_dynamic_training}. Specifically, the dynamic resolution strategy (Step 1) adaptively adjusts input sizes, maintaining image aspect ratios while maximally preserving image information, whereas dynamic batching (Steps 2–6) focuses on constructing size-aware batches to improve computational efficiency.

Firstly, limited by Graphics Processing Unit (GPU) memory capacity, dynamic resolution requires predefining a maximum pixel budget \(P_{\mathrm{max}}\). If the original image area \(H \times W\) exceeds this budget, downsampling is performed while preserving the aspect ratio. The scaling factor is calculated as:
\begin{equation}
    s = \sqrt{\frac{P_{\mathrm{max}}}{HW}},
\end{equation}
where the resized dimensions are \((H', W') = (sH, sW)\), satisfying \(H'W' \leq P_{\max}\).

Furthermore, the dynamic resolution strategy must not only constrain the computational overhead of large images but also ensure sufficient visual tokens for small images during feature encoding. Since DETR-like detectors rely on a fixed number of object queries (e.g., \(N=900\)) for matching, the input must generate enough visual tokens to support stable query selection. Accordingly, a minimum visual-token requirement \(N_{\min}=900\) is imposed across the multi-scale feature maps to match the number of object queries \(N\). Images yielding fewer than \(N_{\min}\) visual tokens are moderately upsampled with aspect ratios preserved and dimensions aligned to multiples of 32, which determines the corresponding lower pixel budget \(P_{\mathrm{min}}\). After dynamic adjustment, the pixel counts of all input images satisfy:
\begin{equation}
    P_{\min} \leq H'W' \leq P_{\max}.
\end{equation}

Under the dynamic resolution setting, the number of pixels varies across images. With a fixed batch size, the actual computational cost of each batch fluctuates significantly with sample sizes, leading to unstable memory usage and reduced resource utilization efficiency. To address this, this study introduces a dynamic batching strategy constrained by a batch-level pixel budget \(B_{\max}\). 

Specifically, since images within a batch must be padded to uniform dimensions \((H'_{pad}, W'_{pad})\), the computational cost for the \(i\)-th image is represented by its padded pixel count \(c_i = H'_{pad} W'_{pad}\). For a batch \(\mathcal{B}\), the total pixel cost is constrained by:
\begin{equation}
    \sum_{i \in \mathcal{B}} c_i \leq B_{\mathrm{max}}.
\end{equation}

However, arbitrarily grouping images under this budget introduces a severe issue: large dimension differences within a batch result in substantial redundant padding. To mitigate this overhead, a bucketed local size reordering strategy is integrated into the dynamic batching process, as depicted in Steps 2–6 of Fig.~\ref{fig:dataset_dynamic_training}. Specifically, all image samples are first randomly shuffled and partitioned into local buckets of a fixed sample count (Steps 2–3). Samples within each bucket are then sorted by their dynamically scaled dimensions, and adjacent images of similar sizes are grouped into a batch under the \(B_{\max}\) constraint (Steps 4–5). Finally, the constructed batches are randomly shuffled before training (Step 6). This strategy reduces padding redundancy via local sorting, while the random shuffling at both the sample and batch levels maintains cross-dataset mixing and randomness during training.

A conventional fixed batch size must be restricted to accommodate the largest image in the dataset to avoid out-of-memory errors, thereby severely wasting computational resources on smaller images. In contrast, the proposed dynamic batching strategy, governed by \(B_{\max}\), adaptively adjusts the number of samples per batch. Consequently, batches containing large images will automatically include fewer samples, whereas those with small images can accommodate more, thereby stabilizing the computational load and maximizing GPU utilization across different iterations.

\subsection{Adaptation to Oriented Detection}
\label{subsec:oriented_adaptation}
To adapt the open-vocabulary detection framework to oriented object detection in remote sensing imagery, this study incorporates an existing angle coder and a rotation-aware attention mechanism. Specifically, the Phase-Shifting Coder (PSC)~\citep{yu2023psc} is employed for angle encoding. By mapping angles into a continuous phase space, PSC effectively mitigates the boundary discontinuity problem caused by angular periodicity, thereby achieving smooth and stable angle regression. Furthermore, a rotation-aware attention module~\citep{ji2026rdadetr} is incorporated into the image cross-attention of the decoder. This module explicitly encodes oriented information into the sampling point offset learning of the decoder, enabling the model to accurately capture the local spatial features of oriented targets. Ultimately, the regression head predicts the geometric parameters and PSC-encoded angles of the oriented bounding boxes. The angle encoding is supervised by the Smooth L1 loss and decoded back into orientation angles during inference, with the bounding box and angle predictions jointly optimized by the bounding box loss \(\mathcal{L}_{box}\) and angle loss \(\mathcal{L}_{\theta}\).

\subsection{Missing-annotation Handling}
\label{subsec3: miss_label}

Multi-source remote sensing datasets differ in annotated object sizes and annotation completeness. For example, small objects of the same category may be left unannotated in some datasets but included in the annotations of others. Even under comprehensive annotation protocols, objects may be missed due to difficulties in identifying them or human annotation errors~\citep{ding2022dotav2,xu2022aitodv2}. In multi-source joint training, such annotation inconsistency leads to conflicting supervision for these objects. The model learns to detect such objects from more fully annotated data, yet receives background supervision for unannotated instances of the same category in other datasets. This conflicting supervision can suppress responses to true objects and degrade detection performance. Moreover, these unannotated objects could serve as valid positive samples but remain unexploited, wasting potential positive supervision.

\begin{figure}[pos=!t]
    \centering
    \includegraphics[
    width=0.87\linewidth,
    height=0.70\textheight,
    keepaspectratio
    ]{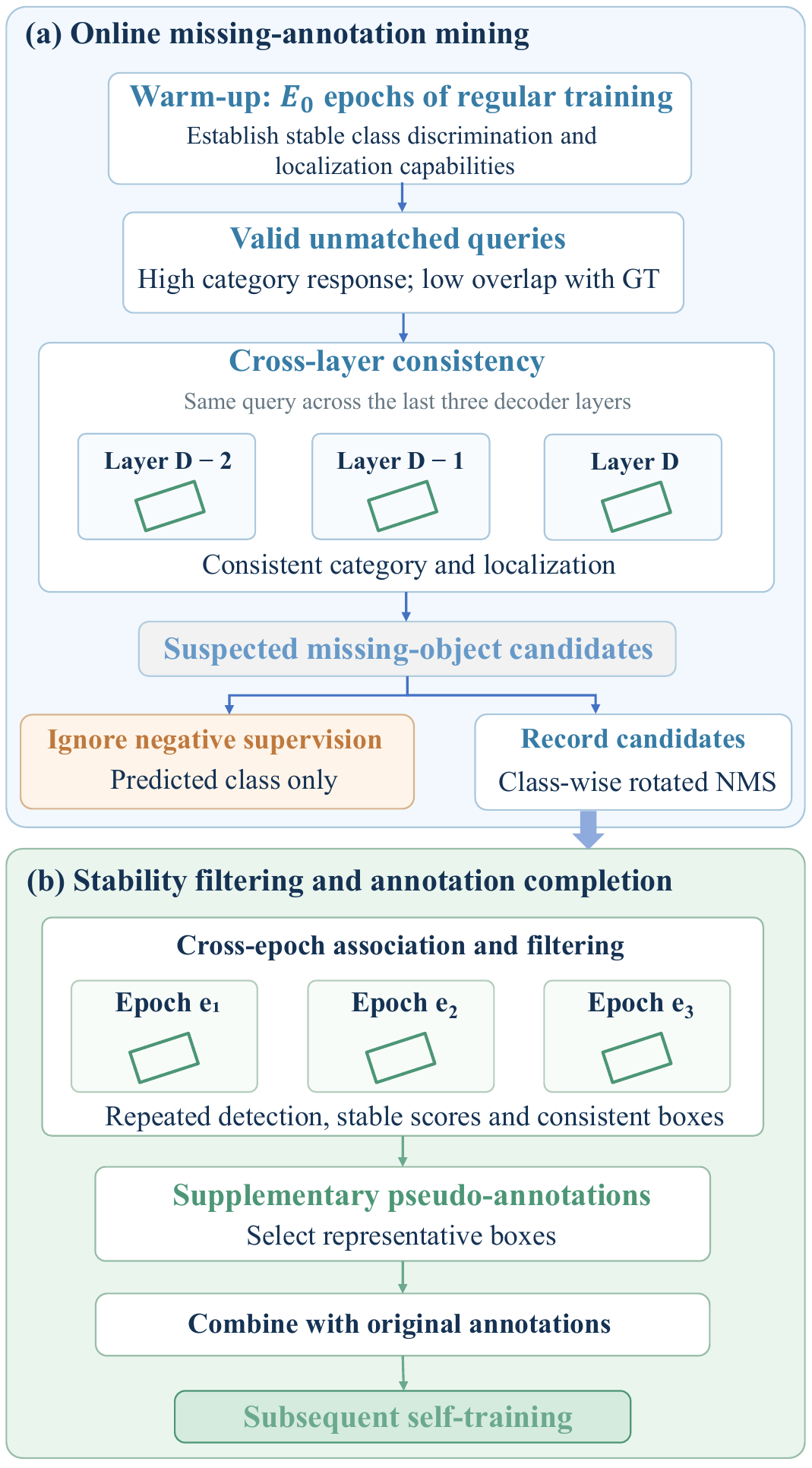}
    \caption{Missing-annotation mining and completion.
    (a) Cross-layer category and localization consistency identifies
    candidates from unmatched queries, whose negative supervision
    is ignored only for the predicted class.
    (b) Recorded candidates are filtered by cross-epoch stability
    to generate supplementary pseudo-annotations for subsequent
    self-training.}
    \label{fig:missing_annotation_mining}
\end{figure}

To address these issues, this study proposes a comprehensive missing-annotation handling strategy that operates without relying on external teacher models. This strategy consists of two sequential stages, as illustrated in Fig.~\ref{fig:missing_annotation_mining}. First, an online missing-annotation mining process (Section \ref{subsubsec3: online_mining}) leverages cross-layer prediction consistency to identify suspected unannotated objects and suppresses their erroneous negative supervision. Second, a cross-epoch stability filtering process (Section \ref{subsubsec3: cross_epoch}) filters these candidates to generate reliable supplementary positive samples, thereby recovering their latent supervision.

\subsubsection{Online Missing-annotation Mining}
\label{subsubsec3: online_mining}

As illustrated in Fig.~\ref{fig:missing_annotation_mining}(a), the first stage aims to resolve the conflicting supervision induced by unannotated instances. The model first undergoes \(E_0\) epochs of regular training to establish stable class discrimination and localization capabilities. Starting from the \((E_0 + 1)\)-th epoch, the online mining process is activated. To improve reliability without introducing auxiliary teacher models, this strategy leverages multi-layer prediction consistency during the forward pass to identify queries that potentially correspond to unannotated objects. For these identified candidates, their erroneous negative supervision is suppressed, while they are recorded for subsequent annotation completion.

Specifically, given a decoder with \(D\) layers, let \(Z^{(l)} \in \mathbb{R}^{N \times L}\) denote the query--text token classification logits at layer \(l\), where \(N\) and \(L\) are the numbers of queries and text tokens. Let \(\mathcal{P}\) denote the set of candidate category phrases in the current text prompt, and let \(\Omega_p\) denote the set of valid token indices for phrase \(p \in \mathcal{P}\). The response score of query \(q\) to phrase \(p\) at layer \(l\) is defined as the mean token probability:
\begin{equation}
    s_{q,p}^{(l)}
    =
    \frac{1}{|\Omega_p|}
    \sum_{k \in \Omega_p}
    \sigma\!\left(Z_{q,k}^{(l)}\right),
\end{equation}
where \(\sigma(\cdot)\) is the sigmoid function. Let \(\mathcal{M}^{(l)}\) denote the set of matched queries via Hungarian matching. By filtering out invalid boxes from the final-layer unmatched queries, an initial candidate set \(\mathcal{Q}^-\) is obtained. For each \(q \in \mathcal{Q}^-\), its predicted class \(c_q\) is determined by the phrase with the highest final-layer response, i.e., \(c_q = \arg\max_{p \in \mathcal{P}} s_{q,p}^{(D)}\).

Let $\hat{b}_q^{(D)}$ denote the oriented bounding box predicted by query $q$ at the final layer, and \(\mathcal{G}\) denote all ground-truth boxes in the current image corresponding to the input prompt categories. Based on the final-layer class response and its overlap with existing annotations, the candidate set is defined as:
\begin{equation}
    \mathcal{C}
    =
    \left\{
        q \in \mathcal{Q}^{-}
        \;\middle|\;
        s_{q,c_q}^{(D)} \geq \tau_s,\quad
        \max_{g \in \mathcal{G}}
        \operatorname{rIoU}\!\left(\hat{b}_q^{(D)}, g\right)
        < \tau_{\mathrm{gt}}
    \right\}.
\end{equation}
Here, $\operatorname{rIoU}$ denotes rotated intersection over union, $\tau_s$ is the final-layer category-response threshold, and $\tau_{\mathrm{gt}}$ is the overlap threshold applied to the maximum rotated IoU between a candidate and existing ground-truth boxes, which serves to exclude duplicate predictions of already annotated objects. When $\mathcal{G}$ is empty, the maximum overlap is set to 0.

Subsequently, category and localization consistency of the same query is checked across the last three decoder layers. Let $\mathcal{L} = \{D-2, D-1, D\}$. A candidate $q \in \mathcal{C}$ must simultaneously satisfy:
\begin{equation}
\begin{aligned}
    \arg\max_{p \in \mathcal{P}} s_{q,p}^{(l)}
    &= c_q,
    && \forall l \in \mathcal{L}, \\
    s_{q,c_q}^{(l)}
    &\geq \tau_v,
    && \forall l \in \mathcal{L}, \\
    \operatorname{rIoU}\!\left(\hat{b}_q^{(l)}, \hat{b}_q^{(D)}\right)
    &\geq \tau_g,
    && \forall l \in \mathcal{L}, \\
    \operatorname{rIoU}\!\left(\hat{b}_q^{(D-1)}, \hat{b}_q^{(D)}\right)
    &\geq \tau_{\mathrm{adj}},
\end{aligned}
\end{equation}
where $\hat{b}_q^{(l)}$ is the oriented bounding box predicted by query $q$ at the \(l\)-th decoder layer; $\tau_v$ is the category-response threshold applied at each layer, and $\tau_g$ is the overlap threshold between the predicted box at each layer and the final-layer prediction. The threshold $\tau_{\mathrm{adj}} > \tau_g$ imposes a stricter localization consistency constraint on the final two layers. Queries satisfying all conditions constitute the suspected missing-object set \(\mathcal{U}\).

For suspected missing-object queries, only negative classification supervision for their predicted categories is ignored, without treating them as positive samples. Let $y_{q,k}^{(l)} \in \{0,1\}$ denote the binary classification supervision label generated based on the matching results at the \(l\)-th layer, where 1 and 0 represent positive and negative labels, respectively. Let $w_{q,k}^{(l)}$ denote the corresponding original loss weight. The set of valid token positions exclusive to the predicted category $c_q$ is denoted by $\widetilde{\Omega}_{c_q}$. The ignore mask is defined as:
\begin{equation}
    m_{q,k}^{(l)}
    =
    \begin{cases}
        1, & \text{if } q \in \mathcal{U} \setminus \mathcal{M}^{(l)} \text{ and } k \in \widetilde{\Omega}_{c_q} \text{ and } y_{q,k}^{(l)} = 0, \\
        0, & \text{otherwise}.
    \end{cases}
\end{equation}
The masked classification loss at the \(l\)-th layer is given by:
\begin{equation}
    \mathcal{L}_{\mathrm{cls}}^{(l)}
    =
    \frac{1}{A^{(l)}}
    \sum_{q=1}^{N}
    \sum_{k=1}^{L}
    w_{q,k}^{(l)}
    \left(1-m_{q,k}^{(l)}\right)
    \operatorname{FL}\!\left(
        \sigma\!\left(Z_{q,k}^{(l)}\right),
        y_{q,k}^{(l)}
    \right),
\end{equation}
where \(\mathrm{FL}\) denotes the Focal Loss, and $A^{(l)}$ is the normalization factor of the original classification loss. This masking operation is applied to the loss at all decoder layers, retaining full supervision for matched queries. 

In parallel, the identified candidates are recorded for subsequent annotation completion. Before recording, class-wise rotated non-maximum suppression (NMS) is applied to the final-layer boxes associated with queries in $\mathcal{U}$ to eliminate the dense, overlapping predictions for the same unannotated object, yielding a clean set of candidate observations. The retained boxes are mapped back to the original image coordinates and stored together with their predicted categories, response scores, and training epochs. These records are then used for cross-epoch filtering and supplementary annotation generation prior to self-training.

\subsubsection{Cross-Epoch Stability Filtering and Annotation Completion}
\label{subsubsec3: cross_epoch}

While the online mining stage effectively identifies suspected unannotated objects and suppresses their erroneous negative supervision, these candidates have not yet been utilized as positive training samples. To fully exploit their latent supervision, this section introduces a cross-epoch stability filtering process, as illustrated in Fig.~\ref{fig:missing_annotation_mining}(b). By evaluating the consistency of these recorded candidates across different training epochs, high-quality instances are selected and converted into reliable supplementary annotations for subsequent self-training.

The mined candidates are first aggregated by image and dataset category across all epochs. Subsequently, cross-epoch predictions are matched one-to-one based on their rIoU in the original image coordinates. This process groups predictions of the same object into candidate groups, with at most one observation per epoch in each group. Let \(\mathcal{E}_j\) denote the set of observation epochs for the \(j\)-th candidate group. A new candidate box $\hat{b}$ can be added to this group only if it satisfies:
\begin{equation}
    \min_{e \in \mathcal{E}_j}
    \operatorname{rIoU}\!\left(
        \hat{b}, \hat{b}_j^{(e)}
    \right)
    \geq \tau_{\mathrm{assoc}},
\end{equation}
where $\hat{b}_j^{(e)}$ is the predicted box in group $j$ at epoch $e$, and $\tau_{\mathrm{assoc}}$ is the cross-epoch association threshold. This condition requires the new candidate to maintain geometric consistency with all existing observations in the group, thereby suppressing positional drift caused by relying solely on adjacent-epoch matching.

For candidate group \(j\), let $\mathcal{V}_j$ denote the set of training epochs with valid detection conditions for this target, i.e., the corresponding image and category participate in training and the target region is retained after data augmentation. Let $\mathcal{E}_j \subseteq \mathcal{V}_j$ denote the epochs in which the candidate passes the online mining criteria. The number of detection epochs $n_j$ and the detection frequency $f_j$ are defined as
\begin{equation}
    n_j = |\mathcal{E}_j|, \qquad
    f_j = \frac{n_j}{|\mathcal{V}_j|}.
\end{equation}

For candidate groups with $n_j \geq n_{\min}$, the mean category response $\bar{s}_j$ and mean pairwise rotated IoU $\rho_j$ are computed as
\begin{equation}
\begin{aligned}
    \bar{s}_j
    &= \frac{1}{n_j}
    \sum_{e \in \mathcal{E}_j} s_j^{(e)}, \\
    \rho_j
    &= \frac{2}{n_j(n_j-1)}
    \sum_{\substack{e,e' \in \mathcal{E}_j \\ e<e'}}
    \operatorname{rIoU}\!\left(
        \hat{b}_j^{(e)}, \hat{b}_j^{(e')}
    \right),
\end{aligned}
\end{equation}
where $s_j^{(e)}$ denotes the category response of the observation in group $j$ at epoch $e$. Only candidate groups satisfying all of the following conditions are retained:
\begin{equation}
    n_j \geq n_{\min}, \quad
    f_j \geq \tau_f, \quad
    \bar{s}_j \geq \tau_{\mu}, \quad
    \rho_j \geq \tau_{\rho},
\end{equation}
where $n_{\min} \geq 2$ is the minimum detection count. The thresholds $\tau_f$, $\tau_{\mu}$, and $\tau_{\rho}$ specify the lower bounds on detection frequency, mean category response, and mean pairwise rotated IoU, respectively. These criteria jointly constrain detection recurrence, category-response strength, and prediction stability across epochs.

For each candidate group that passes stability filtering, the predicted box with the highest summed rotated IoU with all other boxes within the group is selected as the representative box:
\begin{equation}
    e_j^*
    =
    \arg\max_{e \in \mathcal{E}_j}
    \sum_{e' \in \mathcal{E}_j}
    \operatorname{rIoU}\!\left(
        \hat{b}_j^{(e)}, \hat{b}_j^{(e')}
    \right),
    \qquad
    b_j^* = \hat{b}_j^{(e_j^*)},
\end{equation}
where $e_j^*$ is the training epoch yielding the maximum sum of rIoU, and $b_j^*$ is the corresponding representative box of the candidate group. This approach directly selects an existing prediction box rather than computing an average, thereby avoiding ambiguities caused by angular periodicity and the averaging of width and height parameters. Finally, the retained representative boxes $b_j^*$ and their categories are converted into supplementary missing-object annotations for subsequent self-training.

\subsection{Phrase-level Visual–Semantic Alignment}
\label{subsec3: phrase_align}

\begin{figure*}[pos=!t,belowcap=8pt]
    \centering
    \includegraphics[
        width=0.78\linewidth,
        height=0.85\textheight,
        keepaspectratio
    ]{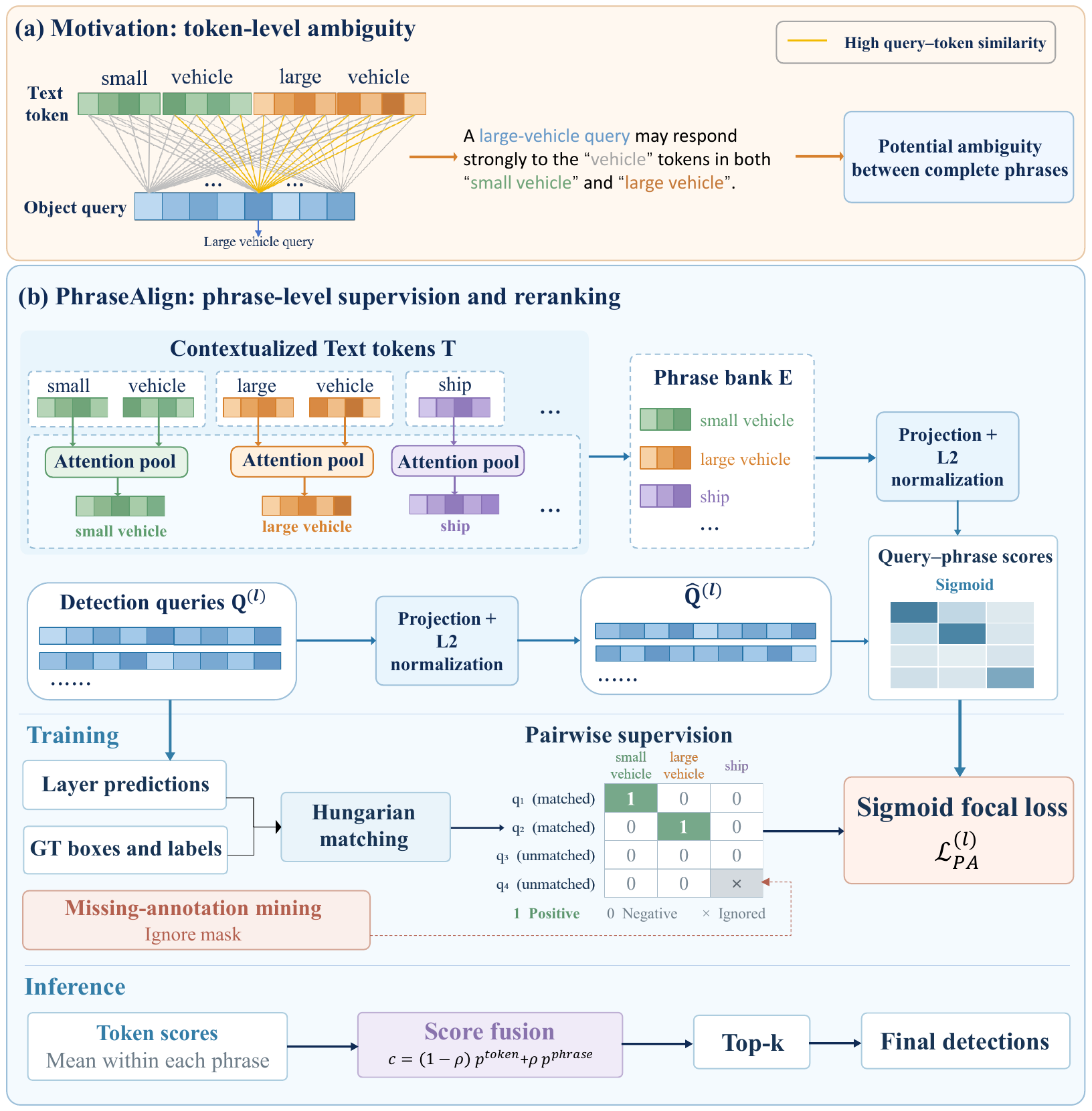}

    \caption{Motivation and design of PhraseAlign.
    (a) Token-level matching may produce ambiguous responses
    to semantically related category phrases.
    (b) Contextualized token features are aggregated into complete
    phrase representations for query--phrase matching.
    Phrase-level classification supervision strengthens category
    discrimination during training, while phrase-level scores
    are combined with token-level scores for candidate reranking
    during inference.}
    \label{fig:phrase_align}
\end{figure*}

Open-vocabulary object detection relies on accurate alignment between visual features and category text features~\citep{gu2022vild,cheng2024yoloworld}. Open-vocabulary detectors, represented by Grounding DINO~\citep{liu2024groundingdino}, typically perform classification based on query-token similarity. However, token-level supervision lacks the capacity to regard each holistic category concept as an independent classification unit~\citep{wei2026otadet}. As shown in Fig.~\ref{fig:phrase_align}(a), we take \textit{small vehicle} and \textit{large vehicle} sharing the head noun \textit{vehicle} as an example. Although contextual encoding produces distinct representations for the two \textit{vehicle} tokens, a query corresponding to a large vehicle may respond strongly to both. Such cross-category high responses weaken the discrimination between the correct category and other candidates, thereby increasing the risk of category confusion.

To address this issue, this study introduces a phrase-level visual-semantic alignment mechanism (PhraseAlign), as illustrated in Fig.~\ref{fig:phrase_align}(b). This mechanism elevates the supervision granularity from local tokens to holistic category phrases. As shown in the upper part of the figure, contextualized text tokens are aggregated via attention pooling to construct a phrase bank, which is then matched against the detection queries to produce query-phrase scores. During training, guided by Hungarian matching results, a phrase alignment loss (\(\mathcal{L}_{PA}\)) based on the Sigmoid focal loss is applied to densely supervise these query-phrase pairs, establishing explicit discriminative constraints. Finally, during inference, the model fuses token-level and phrase-level scores for candidate reranking, thereby enhancing fine-grained category discrimination.

Specifically, let the object query features at the \(l\)-th decoder layer be \(\mathbf{Q}^{(l)} \in \mathbb{R}^{N \times d}\), and the text token features be \(\mathbf{T} \in \mathbb{R}^{L \times d}\), where \(N\), \(L\), and \(d\) denote the numbers of queries, text tokens, and feature dimensions, respectively. For the \(P = |\mathcal{P}|\) candidate category phrases in the current text prompt, let \(\Omega_j\) denote the set of valid token indices for the \(j\)th phrase. To account for the different semantic contributions of tokens within a phrase, a learnable attention pooling operation is adopted to construct the phrase representation. First, the importance score of the $k$th token is computed as:
\begin{equation}
    r_k = \mathbf{w}_2^{\top}
    \tanh\left(\mathbf{W}_1 \mathbf{t}_k + \mathbf{b}_1\right),
\end{equation}
where $\mathbf{t}_k \in \mathbb{R}^{d}$ is the $k$th contextualized token feature, and $\mathbf{W}_1 \in \mathbb{R}^{d \times d}$ and $\mathbf{b}_1 \in \mathbb{R}^{d}$ are the weight matrix and bias of the first mapping layer. The parameter $\mathbf{w}_2 \in \mathbb{R}^{d}$ maps the hidden representation to the scalar score $r_k$. Subsequently, the scores are normalized over the valid tokens within each phrase, and the token features are aggregated using the resulting weights:
\begin{equation}
    \alpha_{jk} =
    \frac{\exp(r_k)}
    {\sum_{m \in \Omega_j} \exp(r_m)},
    \quad k \in \Omega_j,
    \qquad
    \mathbf{e}_j =
    \sum_{k \in \Omega_j} \alpha_{jk}\mathbf{t}_k,
\end{equation}
where $\alpha_{jk}$ denotes the weight assigned to token $k$ in phrase $j$, and tokens outside the phrase are assigned zero weight. The representations of all candidate phrases form the phrase bank for the current image:
\begin{equation}
    \mathbf{E} =
    [\mathbf{e}_1, \ldots, \mathbf{e}_P]^{\top}
    \in \mathbb{R}^{P \times d}.
\end{equation}
This bank contains all candidate category phrases in the current text prompt. The query and phrase features are then separately projected and $\ell_2$-normalized, yielding $\hat{\mathbf{Q}}^{(l)}$ and $\hat{\mathbf{E}}$, respectively. The phrase-level matching logits at the \(l\)-th layer are computed, and the corresponding matching probabilities are derived via the sigmoid function:
\begin{equation}
    \mathbf{Z}_{\mathrm{phrase}}^{(l)}
    = s\,\hat{\mathbf{Q}}^{(l)}\hat{\mathbf{E}}^{\top}
    + b\,\mathbf{1}_{N \times P},
    \qquad
    p_{ij}^{(l)} = \sigma\left(z_{ij}^{(l)}\right),
\end{equation}
where $s > 0$ and $b$ are a learnable scaling factor and bias, respectively, and $\mathbf{1}_{N \times P}$ is an all-ones matrix. The entry \(z_{ij}^{(l)}\) represents the matching logit between query \(i\) and phrase \(j\). The corresponding matching probability \(p_{ij}^{(l)}\) is obtained via the sigmoid function \(\sigma\), which also serves as the confidence score for ranking.

Hungarian matching at decoder layer $l$ determines the binary target $y_{ij}^{(l)} \in \{0,1\}$ for query $i$ and candidate phrase $j$. The target is set to 1 only for the matched pair corresponding to the ground-truth category, and 0 otherwise. Furthermore, the missing-annotation mining results are also applied to this branch to mask the unreliable negative supervision for the corresponding categories in the current layer. For each valid query--phrase pair with matching probability $p$ and binary target $y$, the sigmoid focal loss is applied:
\begin{equation}
    \ell_{\mathrm{FL}}(p,y)
    = -\alpha_{\mathrm{F}} y (1-p)^{\gamma} \log p
      - (1-\alpha_{\mathrm{F}})(1-y)p^{\gamma} \log(1-p),
\end{equation}
where $\alpha_{\mathrm{F}}$ controls the relative weights of the positive and negative terms, and $\gamma$ controls the down-weighting degree for easily classified pairs. To simplify the notation, image indices are omitted in the following; the summation covers the entire training batch, and each query is paired only with the candidate phrases of its corresponding image. The phrase alignment loss at the \(l\)-th layer is defined as:
\begin{equation}
    \begin{aligned}
        N_{+}^{(l)}
        &= \max\left(\sum_{i,j} w_{ij}^{(l)} y_{ij}^{(l)},\, 1\right), \\
        \mathcal{L}_{\mathrm{PA}}^{(l)}
        &= \frac{1}{N_{+}^{(l)}} \sum_{i,j} w_{ij}^{(l)}
        \ell_{\mathrm{FL}}\left(p_{ij}^{(l)}, y_{ij}^{(l)}\right),
    \end{aligned}
\end{equation}
where \(w_{ij}^{(l)}\) is the supervision weight obtained by combining the validity mask, the missing-annotation mining mask, and the sample weight. \(N_+^{(l)}\) is a normalization factor constructed from the sum of valid positive-pair weights, used to uniformly scale the positive and negative losses. Its lower bound is set to 1 to accommodate batches without valid positive samples. 

All decoder layers receive phrase-level supervision and share the parameters for phrase pooling and feature projection. The overall training objective is defined as:
\begin{equation}
    \mathcal{L}
    = \mathcal{L}_{\mathrm{det}}
    + \lambda_{\mathrm{PA}} \sum_{l=1}^{D} \mathcal{L}_{\mathrm{PA}}^{(l)},
\end{equation}
where $\mathcal{L}_{\mathrm{det}}$ is the original detection loss, $D$ is the number of decoder layers, and $\lambda_{\mathrm{PA}}$ is the loss weight for phrase alignment.

To enable the trained phrase-level discriminative capability to directly guide the final predictions, this study further performs a phrase-level semantic reranking during inference. This mechanism fuses the token-level scores from the original detection head with the complete category semantic matching scores to jointly score query-class candidates. For query $i$ and category phrase $j$, the token-level confidence score \(p_{ij}^{\mathrm{token}}\) is the mean of the sigmoid probabilities assigned by the original detection head to the valid tokens in phrase $j$. The phrase-level confidence score \(p_{ij}^{\mathrm{phrase}} = p_{ij}^{(D)}\) is the matching probability at the final decoder layer. Since both are sigmoid-based confidence scores in the range of \([0, 1]\), they are fused into a final ranking score as:
\begin{equation}
    c_{ij} = (1 - \rho)p_{ij}^{\mathrm{token}} + \rho p_{ij}^{\mathrm{phrase}},
\end{equation}
where \(\rho \in [0, 1]\) is the fusion weight, and this scoring is performed prior to top-\(k\) candidate selection. Building upon the integration of phrase-level supervision into feature learning, it further enables the phrase-level matching to directly participate in candidate retention and class ranking.

\subsection{Self-training}
\label{subsec3: self_train}

Multi-source aerial image datasets vary in their category taxonomies and annotation scopes. Certain categories have instance-level annotations in some datasets but remain unannotated in others, despite the corresponding objects being abundant in the imagery. Relying solely on original annotations for joint training fails to fully leverage the potential supervision provided by these unannotated objects. Therefore, this study conducts a self-training phase that jointly utilizes newly generated pseudo-annotations for out-of-scope categories and the previously mined missing-object annotations, aiming to maximize the utilization of all available training data.

Given differences in spatial resolution, object scale, and annotation scopes, suitable expansion categories are determined individually for each dataset. The trained detector then generates predictions for the selected categories. Predictions below a confidence threshold and pseudo-annotations conflicting with original manual annotations are both discarded. The retained pseudo-annotations are combined with the original annotations and the supplementary missing-object annotations derived from cross-epoch stability filtering for subsequent self-training. This process leverages cross-dataset knowledge to assign positive labels to previously unannotated objects, thereby synergistically expanding the training instances and enhancing cross-dataset generalization.

\section{Experiments}\label{sec4}

\subsection{Experimental settings}
\label{subsec4: Exper_set}

\textbf{Data and Evaluation Protocol.} The training set is assembled from 18 object detection data sources, with detailed dataset information and
evaluation splits provided in Appendix~\ref{data}. During training, detection performance is evaluated every 5,000 iterations.  AP50 denotes the average precision
for an individual category at a rotated bounding-box IoU threshold of 0.5, and mAP50 denotes the mean AP50 across all evaluated categories.

\textbf{Model and Implementation.} The model is implemented using PyTorch and MMRotate, with pretrained Swin-T~\citep{liu2021swin} and BERT-base-uncased~\citep{devlin2019bert} serving as the visual backbone and text backbone, respectively. The number of detection queries is set to 900. Distributed training is performed on three NVIDIA GeForce RTX 4090 D GPUs, each upgraded to 48~GB of GPU memory.

\textbf{Optimization Settings.} The model is trained for 24 epochs using the AdamW optimizer~\citep{loshchilov2019adamw}. The main learning rate is set to \(10^{-4}\), and the backbone learning rate is set to \(10^{-5}\). The weight decay is \(10^{-4}\). A linear warm-up is employed for the first 1,000 iterations, starting with a learning rate of 0.1 times the target learning rates. Subsequently, the learning rate is decayed by a factor of 0.1 after the 14th and 19th epochs. For the self-training phase, the model is fine-tuned for 6 epochs with an initial learning rate of \(2 \times 10^{-5}\), which is multiplied by 0.1 after the 4th and 5th epochs.

\textbf{Input processing and training strategy.} Images undergo aspect-ratio-preserving dynamic scaling, with a maximum pixel budget of \(1280^2\) per image and a minimum visual-token budget of \(N_{\min}=900\). Dynamic batching uses a per-GPU pixel budget \(B_{\max} = 2,949,120\), calculated from the padded image dimensions, with a local bucket size of 256 images, resulting in batch sizes ranging from 1 to 8 per GPU. Random flipping is applied with a probability of 0.75 during training, and text prompts are limited to 128 tokens. Online handling of missing annotations is enabled from epoch 11 onward. The specific filtering thresholds are collectively reported in Appendix \ref{addition_exper_set}.

\subsection{Ablation Study}
\label{subsec4: ablations}
The ablation experiments take Grounding DINO adapted for oriented bounding box prediction as the baseline, which achieves an mAP50 of 63.93\% on DOTA-v2.0~\citep{ding2022dotav2}.
Incorporating the existing Phase-Shifting Coder (PSC) \citep{yu2023psc} and rotation-aware attention (RotAttn) module~\citep{ji2026rdadetr} for oriented detection increases mAP50 to 67.33\%, while category prompt expansion further improves it to 68.97\%. Starting from this configuration, PhraseAlign, missing-annotation mining, and self-training are introduced sequentially to evaluate their incremental contributions, as reported in Table~\ref{tab:component_ablation}. Besides the detection accuracy reported above, we further investigate the training efficiency brought by the dynamic batching strategy in the next subsection.

\begin{table}[!htbp]
    \centering
    \caption{Component-wise ablation study on DOTA-v2.0.}
    \label{tab:component_ablation}
    \small
    \setlength{\tabcolsep}{3pt}
    \renewcommand{\arraystretch}{1.15}
    \begin{tabular}{@{}ccccccc@{}}
        \toprule
        Baseline & \makecell[c]{PSC +\\RotAttn} & PE & PhraseAlign & MAM & ST & mAP50 (\%) \\
        \midrule
        $\checkmark$ & & & & & & 63.93 \\
        $\checkmark$ & $\checkmark$ & & & & & 67.33 \\
        $\checkmark$ & $\checkmark$ & $\checkmark$ & & & & 68.97 \\
        $\checkmark$ & $\checkmark$ & $\checkmark$ &
        $\checkmark$ & & & 69.81 \\
        $\checkmark$ & $\checkmark$ & $\checkmark$ &
        $\checkmark$ & $\checkmark$ & & 72.67 \\
        $\checkmark$ & $\checkmark$ & $\checkmark$ &
        $\checkmark$ & $\checkmark$ & $\checkmark$ &
        \textbf{73.53} \\
        \bottomrule
    \end{tabular}
    \par\smallskip
    \begin{minipage}{\linewidth}
        \footnotesize
        \textit{Note:} PE: prompt expansion;
        MAM: missing-annotation mining; ST: self-training.
        PhraseAlign: the category phrase-level semantic alignment mechanism, including phrase-level supervision and inference reranking.
    \end{minipage}
\end{table}

\subsubsection{Effect of Dynamic Batching}

Due to the significant variations in training image dimensions, the fixed batch size is constrained by the peak memory requirements of large images. Under this experimental configuration, the maximum stable fixed batch size on a 48 GB GPU is 2 images per GPU; further increases would lead to out-of-memory errors when processing large images. Therefore, fixed batching with 2 images per GPU is adopted as the baseline and compared with dynamic batching, which adaptively adjusts the batch size based on image dimensions and the pixel budget. As shown in Table \ref{tab:dynamic_batching}, dynamic batching reduces the time per epoch from 16.67 to 12.76 hours and the total 24-epoch time from 400.0 to 306.2 hours, yielding a 23.5\% reduction. These results demonstrate that dynamic batching accommodates image size variations under GPU memory constraints while improving training efficiency.

\begin{table}[!htbp]
    \centering
    \caption{Runtime comparison of fixed and dynamic batching.}
    \label{tab:dynamic_batching}
    \small
    \setlength{\tabcolsep}{3pt}
    \renewcommand{\arraystretch}{1.15}
    \begin{tabular*}{\linewidth}{@{\extracolsep{\fill}}lcc@{}}
        \toprule
        \multicolumn{1}{@{}c}{Batching strategy} & Time per epoch (h) & Total time (h) \\
        \midrule
        Fixed (2 images/GPU) & 16.67 & 400.0 \\
        \multicolumn{1}{@{}c}{Dynamic} & \textbf{12.76} & \textbf{306.2} \\
        \bottomrule
    \end{tabular*}
    \par\smallskip
    \begin{minipage}{\linewidth}
        \footnotesize
        \textit{Note.} Total time is measured over 24 epochs. Reported times include training, validation, and model checkpoint saving.
    \end{minipage}
\end{table}

\subsubsection{Ablation Study on PhraseAlign}

The effectiveness of PhraseAlign is first evaluated in terms of detection accuracy on DOTA-v2.0. Combining PhraseAlign with inference reranking achieves an mAP50 of 69.81\%, exceeding the reference configuration at 68.97\% by 0.84 percentage points. To isolate the contribution of inference reranking, Table \ref{tab:reranking} compares detection performance with reranking disabled and enabled, yielding mAP50 values of 69.27\% and 69.81\%, respectively. These results indicate that reranking with phrase-level scores further improves detection accuracy beyond phrase-level alignment training.

\begin{table}[!htbp]
    \centering
    \caption{Detection performance with and without reranking on DOTA-v2.0.}
    \label{tab:reranking}
    \begin{tabular}{lcc}
        \toprule
        Dataset & Without reranking & With reranking \\
        \midrule
        DOTA-v2.0 & 69.27 & 69.81 (+0.54) \\
        \bottomrule
    \end{tabular}
\end{table}

Given that FAIR1M2.0~\citep{sun2022fair1m} contains numerous fine-grained categories such as aircraft, ships, and vehicles, the fine-grained detection performance is further evaluated on its full validation set. As shown in Table \ref{tab:fair1m_group_performance}, combining PhraseAlign with reranking increases the mAP50 from 45.07\% to 46.88\% (+1.81), with AP improving for 24 of the 37 categories. Among the five major category groups, four show an increase in mean AP, with the largest gain occurring in the ship group (+3.90), followed by the roads group (+2.33). The courts group exhibits a slight decrease of 0.13. Detailed AP comparisons for all 37 categories are provided in Table~\ref{tab:fair1m_per_class} in Appendix \ref{supple_phrase_align}.

\begin{table}[!htbp]
    \centering
    \caption{Overall and category-group detection performance
    on the FAIR1M2.0 validation set.}
    \label{tab:fair1m_group_performance}
    \small
    \setlength{\tabcolsep}{3pt}
    \renewcommand{\arraystretch}{1.2}
    \begin{tabular}{@{}lccc@{}}
        \toprule
        \makecell{Category group} &
        \makecell{No. of\\categories} &
        \makecell{Baseline\\AP50 (\%)} &
        \makecell{PhraseAlign +\\reranking AP50 (\%)} \\
        \midrule
        Aircraft & 11 & 43.67 & 44.62 (+0.96) \\
        Ships    & 9  & 38.83 & 42.73 (+3.90) \\
        Vehicles & 10 & 37.98 & 39.47 (+1.49) \\
        Courts   & 4  & 73.66 & 73.53 (-0.13) \\
        Roads    & 3  & 54.47 & 56.79 (+2.33) \\
        \midrule
        Overall mAP50 & 37 & 45.07 & \textbf{46.88 (+1.81)} \\
        \bottomrule
    \end{tabular}
\end{table}

To further assess the effects of PhraseAlign and reranking on fine-grained category discrimination, bidirectional confusion counts are compared for selected category pairs. As shown in Table~\ref{tab:fair1m_pair_confusion}, the bidirectional confusion events between Airbus A321 and Airbus A220, as well as between Airbus A330 and Airbus A350, decrease by 23.22\% and 47.31\%, respectively. The confusion between motorboat and fishing boat, and between small car and dump truck, decreases by 32.51\% and 11.71\%, respectively. However, the changes vary across category pairs: confusion between Boeing 737 and Airbus A220 increases by 17.75\%. Overall, these results demonstrate that PhraseAlign effectively alleviates the confusion among fine-grained categories sharing the same head noun (e.g., specific aircraft or ship types). Although some pairs exhibit increased confusion, the overall fine-grained discrimination capability is substantially enhanced, consistent with the improved detection accuracy. More statistics on bidirectional confusion for additional category pairs are provided in Table~\ref{tab:fair1m_confusion_extended} in Appendix \ref{supple_phrase_align}.

\begin{table}[!htbp]
    \centering
    \caption{Bidirectional confusion for selected fine-grained
    category pairs on the FAIR1M2.0 validation set.}
    \label{tab:fair1m_pair_confusion}
    \small
    \setlength{\tabcolsep}{4pt} 
    \renewcommand{\arraystretch}{1.15}
    \begin{tabular}{@{}lcc@{}} 
        \toprule
        \multicolumn{1}{@{}c}{Category pair} & \makecell[c]{Baseline\\count} & \makecell[c]{PhraseAlign +\\reranking count} \\
        \midrule
        Airbus A321 $\leftrightarrow$ Airbus A220
            & 646 & 496 (\(-23.22\%\)) \\
        Airbus A330 $\leftrightarrow$ Airbus A350
            & 260 & 137 (\(-47.31\%\)) \\
        passenger ship $\leftrightarrow$ dry cargo ship
            & 845 & 492 (\(-41.78\%\)) \\
        motorboat $\leftrightarrow$ fishing boat
            & 926 & 625 (\(-32.51\%\)) \\
        small car $\leftrightarrow$ van
            & 85,493 & 82,431 (\(-3.58\%\)) \\
        small car $\leftrightarrow$ dump truck
            & 5,653 & 4,991 (\(-11.71\%\)) \\
        Boeing 737 $\leftrightarrow$ Airbus A220
            & 3,116 & 3,669 (\(+17.75\%\)) \\
        \bottomrule
    \end{tabular}
\end{table}

\subsubsection{Ablation Study on Missing-annotation Mining}

To evaluate the effectiveness of missing-annotation handling, this study conducts experiments from three perspectives: cross-layer consistency constraints, candidate quality, and cross-epoch stability filtering.

\textbf{Cross-layer consistency constraints.} Missing-annotation mining is performed using strategies that enforce consistency across the last layer, the last two layers, and the last three layers, respectively. All three experiments are initialized from the same checkpoint at the end of epoch 10 and trained for three additional epochs with other settings kept identical. The highest mAP50 on the DOTA-v2.0 validation set within this period is reported. As shown in Table~\ref{tab:layer_consistency}, the three strategies achieve accuracies of 68.23\%, 68.64\% and 69.01\%, respectively. The three-layer strategy outperforms the single-layer strategy by 0.78 percentage points, indicating that cross-layer consistency constraints improve detection performance under the same short training budget.

\begin{table}[!htbp]
    \centering
    \caption{Effect of cross-layer consistency in missing-annotation
    mining on the DOTA-v2.0 validation set.}
    \label{tab:layer_consistency}
    \begin{tabular}{lc}
        \toprule
        Decoder layers used & mAP50 (\%) \\
        \midrule
        Last layer        & 68.23 \\
        Last two layers   & 68.64 \\
        Last three layers & \textbf{69.01} \\
        \bottomrule
    \end{tabular}
\end{table}

\textbf{Quality of missing-object candidates.} To assess the quality of the online mining candidates, we manually reviewed a randomly sampled subset of 300 candidates and inspected their representative predicted boxes. The review results were categorized into three classes: true missing objects, invalid candidates, and uncertain cases. As shown in Table~\ref{tab:candidate_quality}, 202 samples were confirmed as true missing objects (67.33\% of the total), 17 were identified as invalid candidates (5.67\%), and the remaining 81 were ambiguous (27.00\%). These results demonstrate that online mining identifies many instances omitted from the original annotations. However, invalid and uncertain candidates remain, requiring further filtering prior to their use as supplementary annotations.

\begin{table}[!htbp]
    \centering
    \caption{Manual review of online-mined candidates and stability-filtered candidates.}
    \label{tab:candidate_quality}
    \small
    \setlength{\tabcolsep}{4pt}
    \begin{tabular}{@{}lcc@{}}
        \toprule
        Review result & Online mining & After stability filtering \\
        \midrule
        True missing object & 202 (67.33\%) & 266 (88.67\%) \\
        Invalid candidate   & 17 (5.67\%)  & 6 (2.00\%)    \\
        Uncertain           & 81 (27.00\%) & 28 (9.33\%)   \\
        \midrule
        Total               & 300 (100\%)  & 300 (100\%)   \\
        \bottomrule
    \end{tabular}
    \par\smallskip
    \begin{minipage}{\linewidth}
        \footnotesize
        \textit{Note:} Two independent random samples of 300 candidates each were drawn from the online mining results and the stability-filtered results for manual review.
    \end{minipage}
\end{table}

\textbf{Cross-epoch stability filtering.} Similarly, an independent random sample of 300 candidates was drawn from the stability-filtered set and manually reviewed using the same criteria. Compared with the reviewed online-mined candidates, the proportion of true missing objects increased from 67.33\% to 88.67\% (266 samples), while the proportions of invalid candidates and uncertain samples decreased from 5.67\% to 2.00\% and from 27.00\% to 9.33\%, respectively. These results indicate that cross-epoch stability filtering helps reduce invalid and ambiguous candidates, thereby providing a more reliable candidate set for supplementary annotation.

\textbf{Qualitative results.} Fig.~\ref{fig:qualitative_mining} in Appendix \ref{append_miss_vis} presents representative examples of online mining, covering vehicles, ships, helicopters, and bridges across different datasets. Visual comparisons and zoomed-in views are presented for the original images, ground-truth annotations, and mining results. These results reveal that the proposed method identifies unannotated instances, including small objects easily missed in dense or complex scenes. We infer that this capability stems from category knowledge transfer during multi-source joint training, where the model leverages object features learned from sufficiently annotated data sources to discover unannotated instances of the same category in other data sources.

\subsubsection{Ablation Study on Self-Training}

\begin{table*}[!t]
    \centering
    \caption{Ablation study on the self-training strategy across multiple datasets. The best results for each dataset are highlighted in bold.}
    \label{tab:ablation_selftraining}
    \resizebox{\textwidth}{!}{
        \begin{tabular}{l c c c c c c c c c c}
            \toprule
            \textbf{Setting} & \textbf{DIOR} & \textbf{DOTA-v1.0} & \textbf{DOTA-v1.5} & \textbf{DOTA-v2.0} & \textbf{FAIR1M2.0} & \textbf{HRSC2016} & \textbf{ShipRSImageNet} & \textbf{HRRSD} & \textbf{STAR} & \textbf{GLH-Bridge} \\
            \midrule
            w/o Self-training & 66.78 & \textbf{73.57} & 73.07 & 72.67 & \textbf{47.50} & 63.75 & 53.65 & \textbf{78.92} & 36.10 & \textbf{74.57} \\
            w/ Self-training  & \textbf{73.05} & 73.02 & \textbf{74.07} & \textbf{73.53} & 46.60 & \textbf{67.17} & \textbf{56.13} & 78.45 & \textbf{36.48} & 72.10 \\
            \bottomrule
        \end{tabular}
    }
\end{table*}

To evaluate the self-training strategy, the detection performance with and without self-training is compared across multiple datasets. As shown in Table~\ref{tab:ablation_selftraining}, the mAP improves on 6 out of the 10 datasets after self-training. Among them, DIOR~\citep{li2020dior,cheng2022diorr} exhibits the largest gain of 6.27 percentage points, and the mAP on DOTA-v2.0 increases from 72.67\% to 73.53\%. These performance gains are primarily driven by the increased number of target instances generated through pseudo-labeling and missing-annotation completion, as well as the resulting enhancement in cross-dataset generalization.

In contrast, the mAP declines on the remaining 4 datasets, with GLH-Bridge~\citep{li2024glhbridge} exhibiting the largest degradation of 2.47 percentage points. This is primarily due to the query competition induced by category expansion. For GLH-Bridge, which originally contains only the single ``bridge'' class, the self-training phase introduces 14 additional categories through category-expansion pseudo-annotations. This drastic expansion from 1 to 15 classes forces object queries to distribute their limited capacity across a much larger classification space, inevitably compromising the accuracy of the original class. Despite the marginal decrease in mAP, the self-training strategy effectively utilizes unannotated data to supplement previously unannotated categories in specific datasets, thereby significantly enhancing cross-dataset adaptability and robustness in open scenarios.

\subsection{State-of-the-art Comparison}\label{subsec4:sota}

To evaluate the effectiveness and advancement of the proposed Geo-DINO, extensive comparative experiments are conducted on 11 public remote sensing object detection datasets. The comparison baselines include fully supervised oriented detectors trained separately on individual datasets, such as Oriented R-CNN~\citep{xie2021orientedrcnn} and RTMDet-R~\citep{lyu2022rtmdet}, as well as oriented variants of general-purpose open-vocabulary detectors like Grounding DINO-R~\citep{liu2024groundingdino} and YOLO-World-R~\citep{cheng2024yoloworld}. The comparison also covers open-vocabulary methods that draw on multi-source data or domain-specific knowledge for remote sensing, including CastDet~\citep{li2024castdet}, LAE-DINO~\citep{pan2025laedino}, OpenRSD~\citep{huang2025openrsd}, OTA-Det-L~\citep{wei2026otadet}, and ITC-OVAD~\citep{wei2026itcovad}, along with general-purpose foundation models such as SAM 3~\citep{carion2026sam3} and LocateAnything~\citep{wang2026locateanything}. Table~\ref{tab:sota_comparison} summarizes the comparison results across these 11 datasets.

\begin{sidewaystable*}[p]
    \centering
    \caption{Comparison with state-of-the-art methods on multiple remote sensing datasets. The best results are highlighted in bold.}
    \label{tab:sota_comparison}
    \small
    \setlength{\tabcolsep}{2.4pt}
    \renewcommand{\arraystretch}{1.15}
    \resizebox{\linewidth}{!}{%
        \begin{tabular}{@{}lllll*{11}{c}@{}}
            \toprule
            \multicolumn{1}{@{}c}{Method} & \multicolumn{1}{c}{Publication} & \multicolumn{1}{c}{Visual Backbone} & \multicolumn{1}{c}{Text Backbone} & \multicolumn{1}{c}{Data} & DIOR & \makecell[c]{DOTA-\\v1.0} & \makecell[c]{DOTA-\\v1.5} & \makecell[c]{DOTA-\\v2.0} & \makecell[c]{FAIR1M\\2.0} & \makecell[c]{WHU-\\Mix} & \makecell[c]{HRSC\\2016} & \makecell[c]{ShipRS\\ImageNet} & HRRSD & STAR & \makecell[c]{GLH-\\bridge} \\
            \midrule
            RetinaNet-OBB~\citep{lin2017retinanet} & ICCV17 & ResNet-50 & -- & Dataset-specific & 51.7 & 61.3 & 59.16 & 60.0 & 35.9 & 77.3 & 41.2 & 20.08 & \textbf{89.30} & 21.8 & 61.48 \\
            RoI Transformer~\citep{ding2019roitransformer} & CVPR19 & ResNet-50 & -- & Dataset-specific & 61.6 & 73.1 & 65.03 & 64.1 & 43.5 & 79.6 & 51.9 & 60.98 & -- & 35.7 & 69.58 \\
            S\(^2\)ANet~\citep{han2022s2anet} & TGRS22 & ResNet-50 & -- & Dataset-specific & 61.3 & 70.8 & 64.26 & 63.8 & 44.0 & 79.5 & 64.2 & 49.39 & -- & 27.3 & -- \\
            R\(^3\)Det-KFIoU~\citep{yang2023kfiou} & ICLR23 & ResNet-50 & -- & Dataset-specific & 57.2 & 66.6 & 64.69 & 61.1 & 41.4 & 78.5 & 50.8 & -- & -- & -- & -- \\
            Oriented R-CNN~\citep{xie2021orientedrcnn} & ICCV21 & ResNet-50 & -- & Dataset-specific & 59.7 & 70.2 & 66.88 & 63.0 & 43.2 & 79.3 & 57.2 & \textbf{71.76} & -- & 33.2 & 69.87 \\
            Oriented R-CNN~\citep{xie2021orientedrcnn} & ICCV21 & Swin-T & -- & Dataset-specific & 65.8 & 76.0 & -- & 67.4 & 45.0 & 79.3 & 79.1 & -- & -- & -- & -- \\
            MTP~\citep{wang2024mtp} & JSTARS24 & ViT-B & -- & Dataset-specific & 72.1 & \textbf{76.8} & -- & 67.8 & 44.2 & 80.0 & \textbf{80.1} & -- & -- & -- & -- \\
            RTMDet-R-M~\citep{lyu2022rtmdet} & arXiv22 & RTMDet-M & -- & Dataset-specific & 69.4 & 74.5 & 73.36 & 61.4 & 46.9 & 79.9 & 79.5 & -- & -- & -- & -- \\
            RTMDet-R-L~\citep{lyu2022rtmdet} & arXiv22 & RTMDet-L & -- & Dataset-specific & 70.1 & 71.5 & 73.82 & 66.7 & \textbf{47.6} & 79.9 & 79.9 & -- & -- & -- & -- \\
            PKINet~\citep{cai2024pkinet} & CVPR24 & PKINet-T & -- & ORSD+ & 56.7 & 64.9 & -- & 59.6 & 34.6 & 62.6 & 41.3 & -- & -- & -- & -- \\
            CastDet~\citep{li2024castdet} & ECCV24 & RemoteCLIP ResNet-50 & RemoteCLIP text enc. & ORSD+ & 63.3 & 72.1 & -- & 63.1 & 37.7 & 77.7 & 74.1 & -- & -- & -- & -- \\
            YOLO-World-R\textsuperscript{*}~\citep{cheng2024yoloworld} & CVPR24 & YOLOv8 CSPDarknet & CLIP ViT-B/32 & Our data & 62.12 & 64.46 & 63.74 & 57.71 & 42.08 & 73.41 & 41.00 & 24.93 & 71.78 & 27.94 & 66.44 \\
            Grounding DINO-R\textsuperscript{*}~\citep{liu2024groundingdino} & ECCV24 & Swin-T & BERT & Our data & 67.57 & 67.64 & 67.30 & 63.93 & 42.66 & 79.58 & 66.35 & 50.26 & 74.20 & 29.66 & 54.92 \\
            LAE-DINO-R\textsuperscript{*}~\citep{pan2025laedino} & AAAI25 & Swin-T & BERT & Our data & 67.31 & 63.49 & 64.80 & 62.75 & 41.01 & 77.97 & 29.18 & 22.95 & 68.93 & 25.71 & 65.48 \\
           OpenRSD\(^{\dagger}\)~\citep{huang2025openrsd} & ICCV25 & RTMDet-L CSPNeXt-L & SkyCLIP ViT-L & ORSD+ & 73.65 & 73.28 & 71.85 & 69.65 & 46.15 & 79.23 & 75.58 & 62.05 & 35.57 & 8.70 & 70.46 \\
            LocateAnything~\citep{wang2026locateanything} & ECCV26 & MoonViT-SO-400M & Qwen2.5-3B-Instruct & LocateAnything-Data & 6.25 & 7.60 & 8.17 & 7.16 & 1.80 & 27.89 & 0.98 & 0.28 & 16.54 & 1.54 & 0.06 \\
            SAM 3~\citep{carion2026sam3} & ICLR26 & Perception Encoder-L+ & Perception Encoder text enc. & SA-Co + SA-1B & 21.99 & 29.11 & 30.39 & 26.10 & 10.77 & 70.90 & 9.22 & 6.23 & 27.09 & 6.99 & 9.53 \\
            OTA-Det-L~\citep{wei2026otadet} & ICML26 & DINOv3 ViT-S/16 & SigLIP 2 text enc. & LAE-1M & -- & -- & -- & 52.0 & -- & 32.70 & 9.61 & 9.58 & 73.40 & 6.68 & 44.80 \\
            ITC-OVAD~\citep{wei2026itcovad} & TGRS26 & CLIP ResNet-50 & CLIP text enc. & LAE-1M & \textbf{78.5} & -- & -- & 53.8 & -- & 47.44 & 5.23 & 6.69 & 38.42 & 3.21 & 45.57 \\
            \midrule
            \textbf{Geo-DINO (Ours)}\textsuperscript{*} & -- & \textbf{Swin-T} & \textbf{BERT} & \textbf{Our data} & 73.05 & 73.02 & \textbf{74.07} & \textbf{73.53} & 46.60 & \textbf{84.81} & 67.17 & 56.13 & 78.45 & \textbf{36.48} & \textbf{72.10} \\
            \bottomrule
        \end{tabular}%
    }
    \par\smallskip
    \parbox{\linewidth}{\footnotesize\raggedright
    \textit{Notes.}\par
    \hangindent=1.6em\hangafter=1
    \makebox[1.6em][l]{(1)}\textsuperscript{*} indicates a method trained on our data; the symbol \(\dagger\) attached to OpenRSD denotes results obtained by our re-evaluation using standard category names as text prompts, which may differ from the original paper due to prompt variations. ORSD+ is from OpenRSD~\citep{huang2025openrsd}, and LAE-1M is from LAE-DINO~\citep{pan2025laedino}.\par\smallskip
    \hangindent=1.6em\hangafter=1
    \makebox[1.6em][l]{(2)}For Geo-DINO, only the DOTA-v2.0 training split is used among the three DOTA versions. Evaluation is conducted on the official validation splits of DOTA-v1.0, DOTA-v1.5, and DOTA-v2.0.\par\smallskip
    \hangindent=1.6em\hangafter=1
    \makebox[1.6em][l]{(3)}Results obtained in our experiments are reported to two decimal places, while results taken from prior work retain their original precision.
    }
\end{sidewaystable*}

As shown in Table~\ref{tab:sota_comparison}, the proposed Geo-DINO achieves highly competitive detection accuracy on the vast majority of datasets. Notably, Geo-DINO matches or surpasses fully supervised oriented detectors on numerous datasets. For instance, on the highly challenging DOTA-v2.0 and DOTA-v1.5 datasets, Geo-DINO achieves mAPs of 73.53\% and 74.07\%, respectively, significantly outperforming the strong fully supervised baselines RTMDet-R-L (66.7\% / 73.82\%) and Oriented R-CNN (63.0\% / 66.88\%). Geo-DINO also achieves high accuracies of 73.05\% and 73.02\% on DIOR and DOTA-v1.0, respectively. These results challenge the assumption that open-vocabulary detection necessarily comes at the cost of detection accuracy. This demonstrates that effective multi-source joint training facilitates inter-dataset sample complementarity, thereby significantly expanding category diversity and scene richness. Consequently, it substantially enhances model adaptability and detection accuracy in open remote sensing scenarios.

Compared with existing OVD methods, Geo-DINO demonstrates distinct advantages. More importantly, general OVD models (e.g., Grounding DINO-R and YOLO-World-R) and early remote sensing OVD models (e.g., LAE-DINO) were trained on the identical multi-source dataset we assembled. Despite sharing this extensive training data, these baselines consistently underperform Geo-DINO, strongly validating the effectiveness of our dedicated framework design. The multi-source open-vocabulary model OpenRSD performs relatively well overall, achieving 73.28\% and 75.58\% on DOTA-v1.0 and HRSC2016, respectively. Although OpenRSD slightly leads on these specific datasets, Geo-DINO achieves superior accuracy on the majority of the evaluated benchmarks. Particularly on the HRRSD, WHU-Mix, and GLH-Bridge datasets, Geo-DINO achieves accuracies of 78.45\%, 84.81\%, and 72.10\%, significantly outperforming OpenRSD's 35.57\%, 79.23\%, and 70.46\%. Furthermore, as more recent multi-source open-vocabulary models, OTA-Det-L and ITC-OVAD achieve competitive results on specific datasets, with ITC-OVAD reaching 78.5\% on DIOR. Nevertheless, their performance drops sharply on other datasets, such as 38.42\% on HRRSD, indicating a lack of cross-dataset robustness compared to Geo-DINO. 

Additionally, general vision foundation models such as SAM 3 and LocateAnything possess strong zero-shot capabilities on natural images but suffer from severe performance degradation when directly applied to remote sensing imagery. For instance, on the GLH-Bridge dataset, the mAPs of SAM 3 and LocateAnything are only 9.53\% and 0.06\%, respectively. These results illustrate that large models struggle to handle remote sensing open-vocabulary detection directly, highlighting the persistent domain gap between natural and remote sensing imagery. Ultimately, by combining efficient multi-source data organization, phrase-level semantic alignment, and missing-annotation handling, Geo-DINO shows strong potential for open-vocabulary oriented object detection in remote sensing imagery.

\subsection{Zero-Shot Cross-Dataset Evaluation}\label{subsec4:cross_dataset}

To verify the generalization capability of the proposed method in unseen remote sensing imagery, zero-shot evaluations are conducted on four datasets excluded from the training stage, including DOSR~\citep{han2022dosr}, SODA-A~\citep{cheng2023soda}, UAV-OBB~\citep{ahmad2026uavobb}, and DroneVehicle, which contains both visible RGB and infrared (IR) imagery~\citep{sun2022dronevehicle}. Detailed descriptions of these datasets and their per-category AP50 comparisons are provided in Appendix \ref{supple_cross-dataset}.

\begin{table}[t]
    \centering
    \caption{Performance comparison on unseen datasets. The best results are highlighted in bold.}
    \label{tab:unseen_datasets}
    \resizebox{\columnwidth}{!}{
        \begin{tabular}{l c c c c c c}
            \toprule
            \multicolumn{1}{c}{\textbf{Method}} & \textbf{DOSR} & \textbf{SODA-A} & \textbf{UAV-OBB} & \makecell[c]{\textbf{DroneVehicle}\\\textbf{-RGB}} & \makecell[c]{\textbf{DroneVehicle}\\\textbf{-IR}} & \textbf{Average} \\ 
            \midrule
            YOLO-World-R     & 13.46 & 47.80 & 22.86 & 19.16 & 16.87 & 24.03 \\
            LAE-DINO-R       & 10.74 & 45.66 & 27.90 & 23.21 & 19.26 & 25.35 \\
            Grounding DINO-R & 10.99 & 47.49 & 36.60 & 27.72 & 19.24 & 28.41 \\
            OpenRSD          & \textbf{28.75} & \textbf{60.36} & 24.14 & 18.67 & 12.79 & 28.94 \\
            LocateAnything  & 1.38  & 10.45 & 35.07 & 11.93 & 13.13 & 14.39 \\
            OTA-Det-L        & 20.20 & 40.79 & \textbf{40.54} & 25.05 & 19.28 & 29.17 \\
            ITC-OVAD         & 11.60 & 44.85 & 20.12 & 20.29 & 17.29 & 22.83 \\
            \midrule
            \textbf{Geo-DINO (Ours)} & 17.22 & 57.88 & 33.66 & \textbf{31.06} & \textbf{22.68} & \textbf{32.50} \\
            \bottomrule
        \end{tabular}
    }
\end{table}

As shown in Table~\ref{tab:unseen_datasets}, Geo-DINO achieves the highest average mAP of 32.50\%, outperforming the second-best method, OTA-Det-L (29.17\%), by 3.33 percentage points. Particularly on the DroneVehicle-RGB and DroneVehicle-IR (cross-modal infrared imagery) datasets, Geo-DINO reaches 31.06\% and 22.68\%, respectively, both achieving the highest results. These results indicate the strong cross-domain generalization capability of the proposed Geo-DINO.

\enlargethispage{\baselineskip}
Furthermore, although OpenRSD leads on the DOSR and SODA-A datasets, Geo-DINO ranks second on SODA-A with 57.88\%. Moreover, Geo-DINO exhibits significant advantages over OpenRSD on UAV-OBB (33.66\% vs. 24.14\%), DroneVehicle-RGB (31.06\% vs. 18.67\%), and DroneVehicle-IR (22.68\% vs. 12.79\%). More critically, under the same multi-source data training, Geo-DINO outperforms Grounding DINO-R (28.41\%) and YOLO-World-R (24.03\%) by absolute margins of 4.09 and 8.47 percentage points in average mAP, respectively. These substantial margins directly confirm the effectiveness of the holistic framework design.

Notably, the general vision large model LocateAnything achieves moderately acceptable performance on the UAV-OBB dataset (35.07\%). This outcome is primarily because the dataset shares a similar imaging perspective and natural-image categories, allowing the model to leverage its pretrained visual knowledge. Conversely, its performance drops drastically on other remote sensing datasets (e.g., a mere 1.38\% on DOSR). This sharp contrast highlights the persistent domain gap between natural pre-training and remote sensing scenarios.

In summary, although some comparative methods excel on particular datasets, they suffer from significant performance variance. In contrast, the proposed Geo-DINO maintains more consistent and robust detection performance across unseen datasets, demonstrating its strong practical potential for real-world remote sensing applications.

\subsection{Qualitative Results}\label{subsec4:visual_results}

\begin{figure*}[pos=t]
    \centering

    \includegraphics[width=0.24\linewidth]{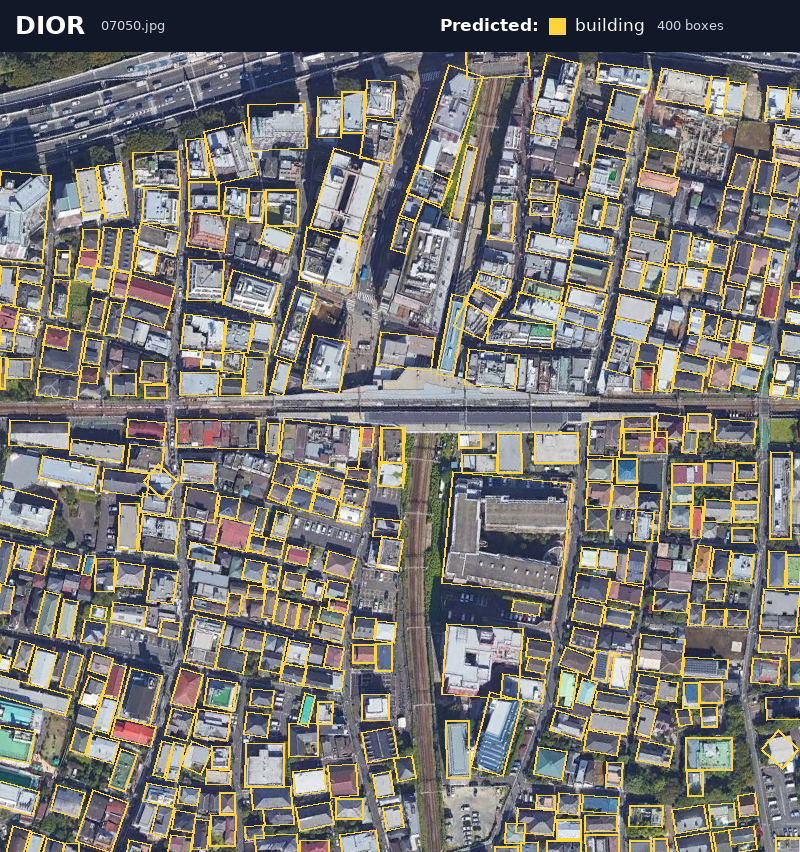}%
    \hfill
    \includegraphics[width=0.24\linewidth]{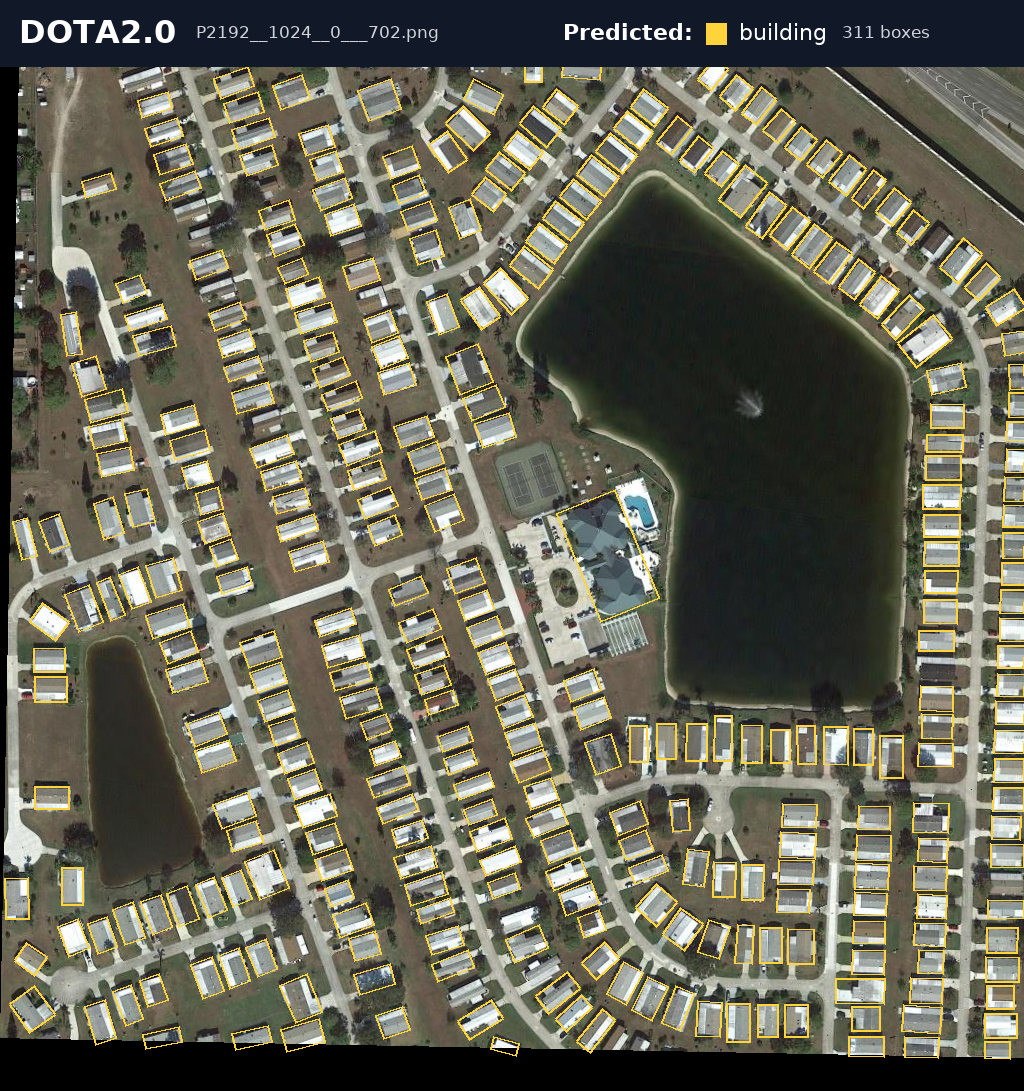}%
    \hfill
    \includegraphics[width=0.24\linewidth]{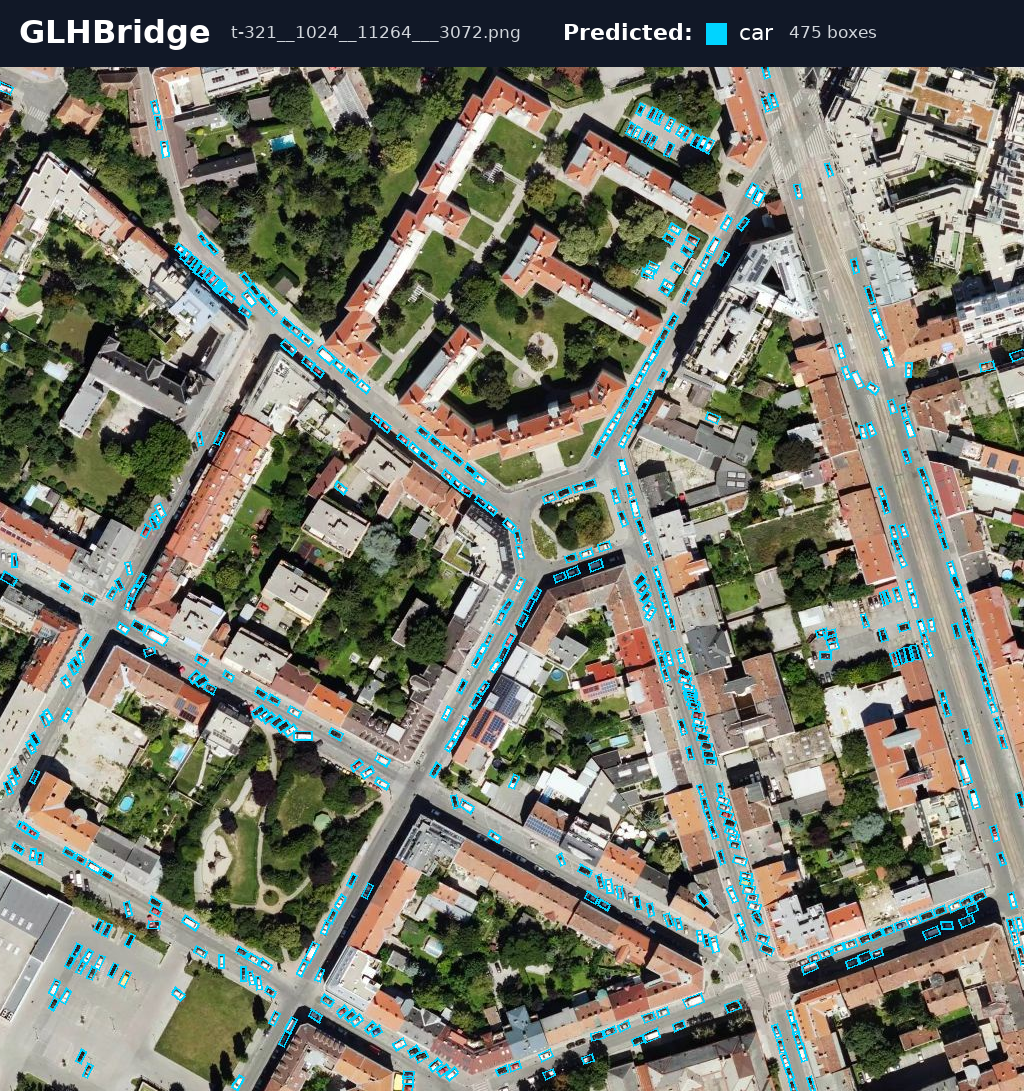}%
    \hfill
    \includegraphics[width=0.24\linewidth]{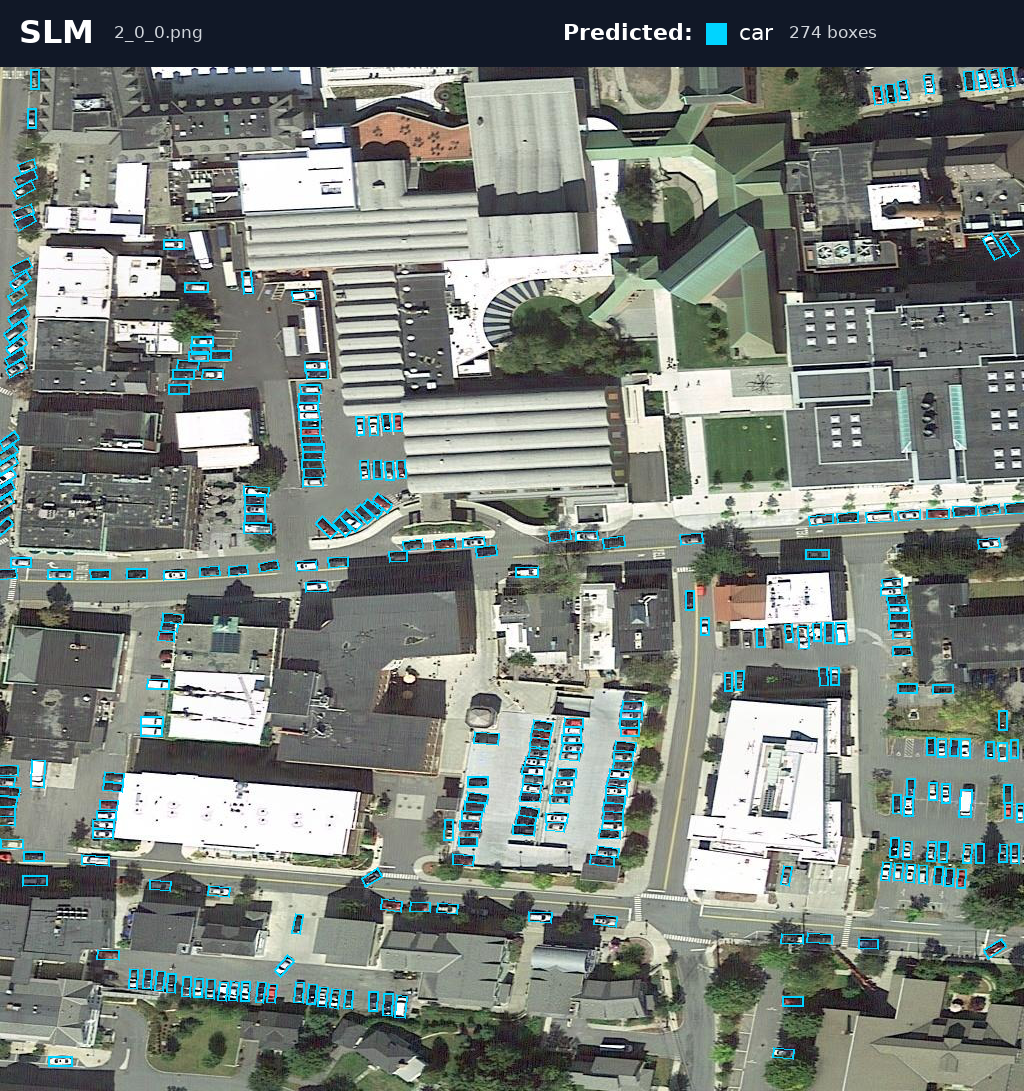}\par
    \smallskip

    \makebox[0.49\linewidth]{\small\textbf{(a)} Buildings}%
    \hfill
    \makebox[0.49\linewidth]{\small\textbf{(b)} Cars}\par
    \vspace{2mm}

    \includegraphics[width=0.24\linewidth]{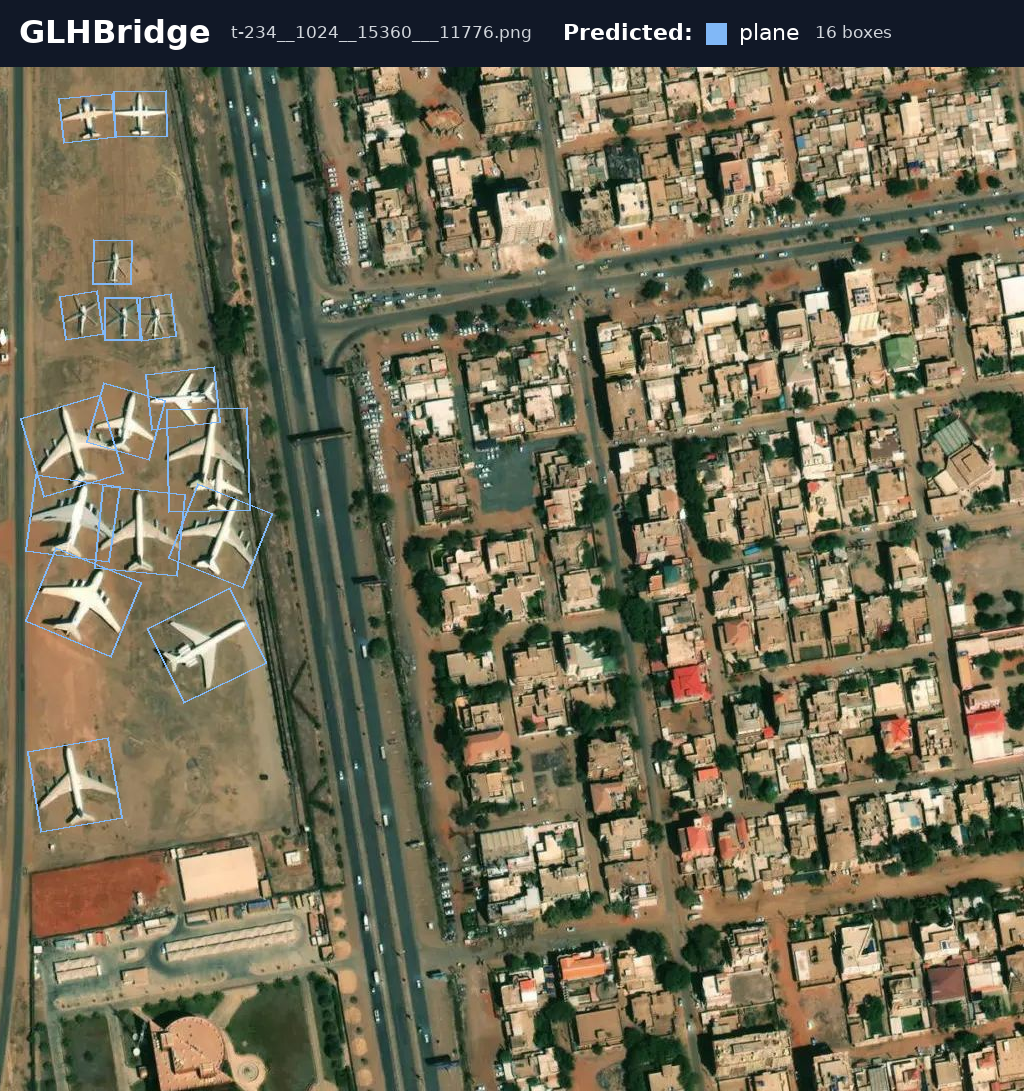}%
    \hfill
    \includegraphics[width=0.24\linewidth]{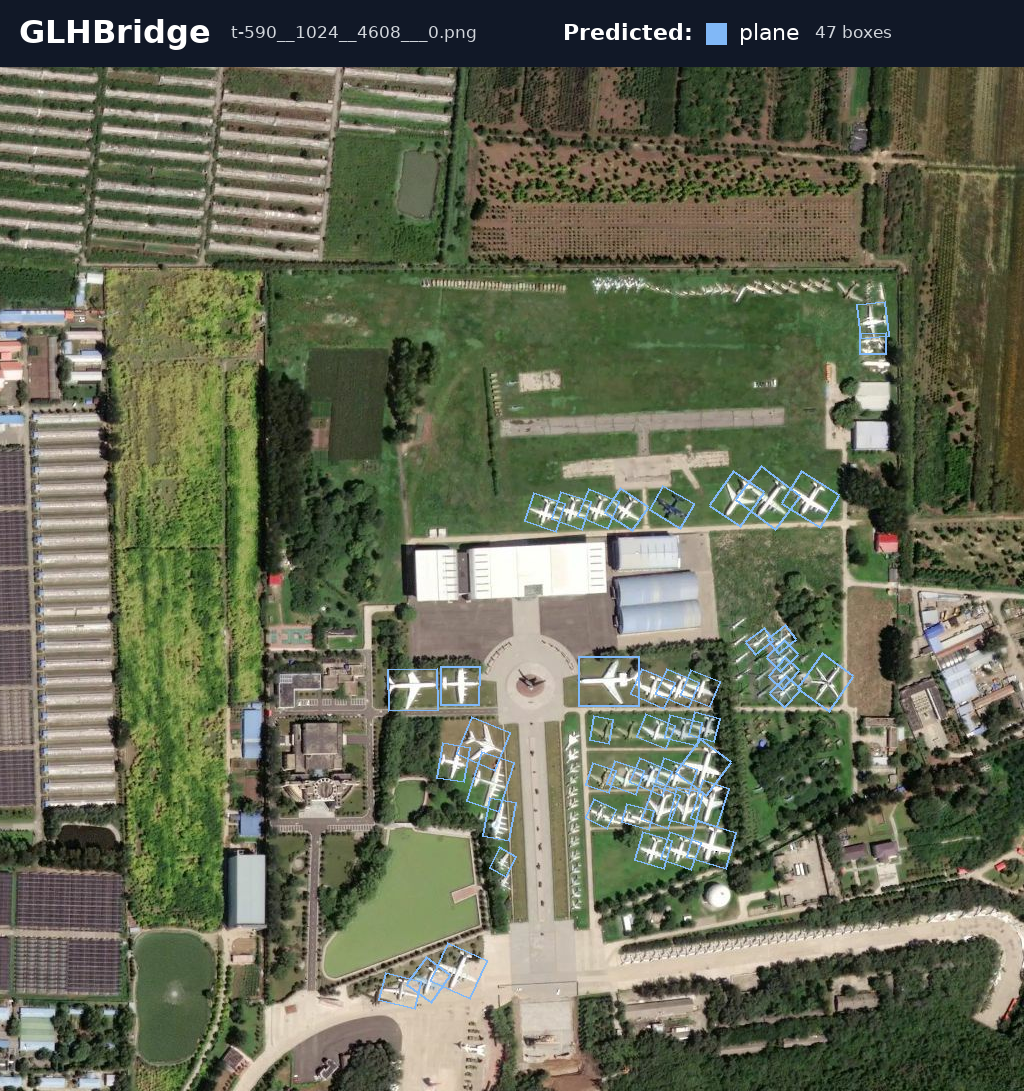}%
    \hfill
    \includegraphics[width=0.24\linewidth]{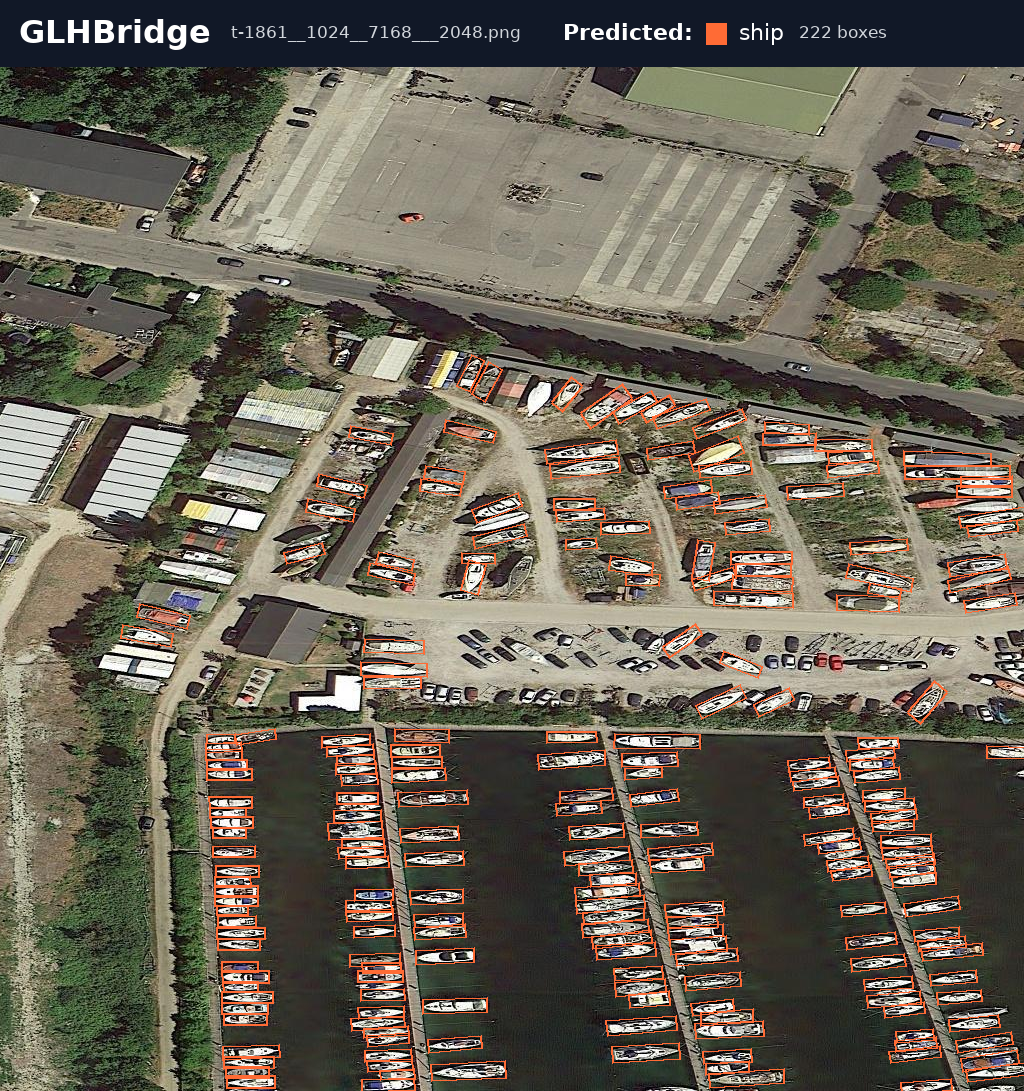}%
    \hfill
    \includegraphics[width=0.24\linewidth]{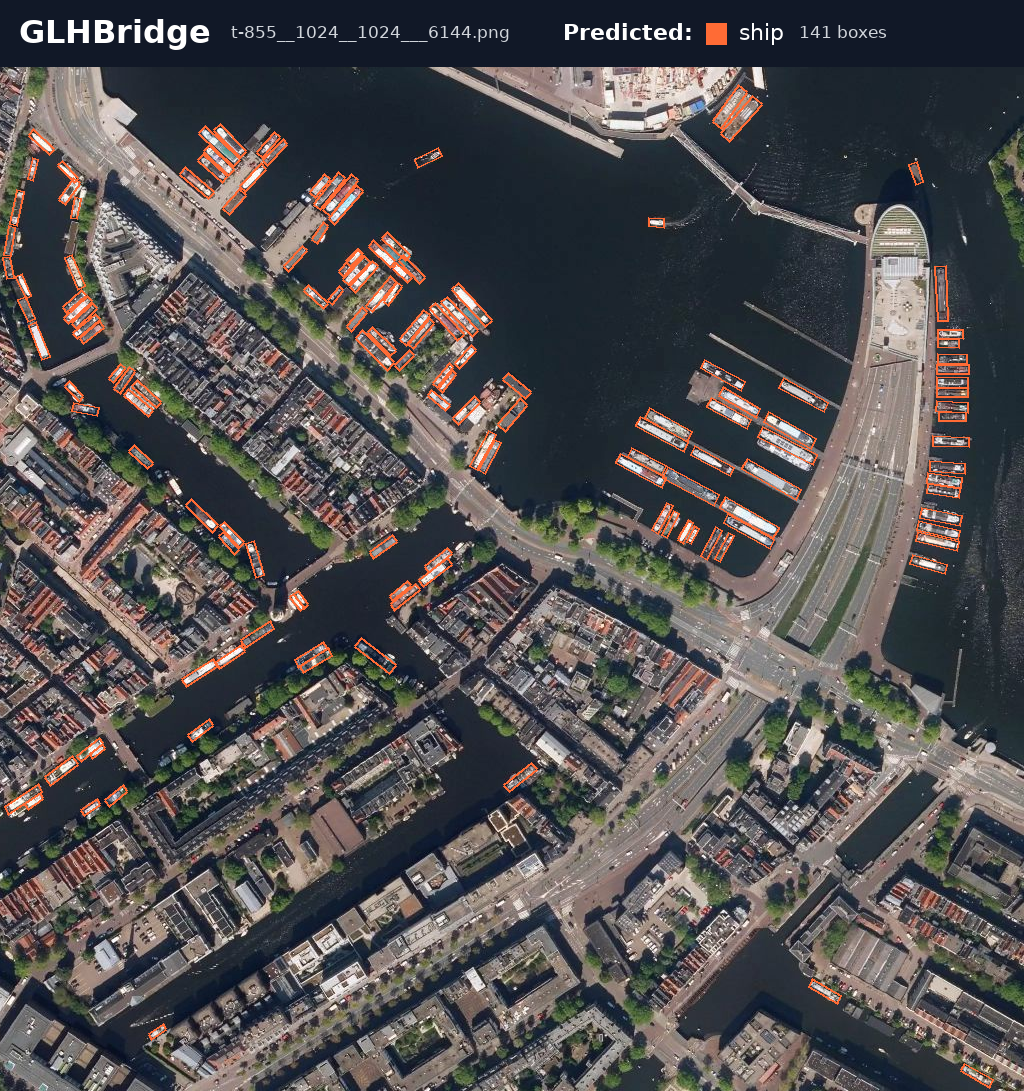}\par
    \smallskip

    \makebox[0.49\linewidth]{\small\textbf{(c)} Airplanes}%
    \hfill
    \makebox[0.49\linewidth]{\small\textbf{(d)} Ships}\par

    \caption{Qualitative detection results of Geo-DINO in remote sensing
    imagery. Predicted oriented bounding boxes are overlaid on each image. The data source, the text-specified predicted category, and the predicted box count are indicated at the top of each panel.}
    \label{fig:qualitative_results}
\end{figure*}

Fig.~\ref{fig:qualitative_results} presents the qualitative detection results of the proposed Geo-DINO across diverse remote sensing scenarios. In dense building areas (Fig.~\ref{fig:qualitative_results}(a)), the predicted oriented bounding boxes tightly encompass the building footprints with accurate orientations and clear spatial arrangements. In Fig.~\ref{fig:qualitative_results}(b), the model effectively identifies almost all cars on roads and in parking lots, demonstrating strong robustness to small object sizes and high spatial density. In Fig.~\ref{fig:qualitative_results}(c), adjacent aircraft with overlapping wing projections receive separate detections even where their predicted boxes overlap substantially. For ships in harbors and on the water (Fig.~\ref{fig:qualitative_results}(d)), the predicted boxes tightly enclose elongated hulls at different orientations. These results stem from multi-source joint training, which enriches intra-category diversity; the dynamic resolution strategy, which retains object details without distortion; and selective HBB-to-OBB conversion, which strengthens orientation supervision. Collectively, the overall framework enhances detection robustness across varying scenes, allowing the model to reliably detect specified categories across datasets via text prompts and validating its open-vocabulary detection generalization.

Furthermore, Appendix \ref{supple_visual_results} provides additional qualitative results for more challenging categories, including storage tanks, swimming pools, overpasses, multiple types of sports fields, and intersections/roundabouts, highlighting the framework's robust detection performance across a wider vocabulary.

\section{Discussion}\label{sec5}

This study focuses on multi-source data utilization, missing-annotation handling, and category phrase-level visual-semantic alignment to advance open-vocabulary oriented object detection in remote sensing imagery. These strategies yield significant improvements in training efficiency, supervision quality, and fine-grained category discrimination. Nevertheless, several aspects of this work warrant further discussion.

First, multi-source joint training expands category coverage and enriches the appearance diversity of identical categories, providing richer supervision to enhance the model adaptability across diverse remote sensing scenes. However, compared to the massive web-scale image-text resources in the field of natural images, the aerial remote sensing field still lacks image-text resources of comparable scale and concept coverage. Therefore, specifying categories via text prompts does not guarantee the reliable recognition of arbitrary unseen concepts. The detectable category scope and generalization capability remain constrained by the category coverage of training data and the expressiveness of textual representations.

Regarding missing-annotation handling, online missing-object mining is effective in discovering unannotated instances and mitigating the impact of erroneous negative supervision on detection performance. However, this benefit does not necessarily translate to an increase in evaluation accuracy on all datasets. Particularly when the evaluation data suffers from severely incomplete annotations, correctly detecting unannotated targets may be misclassified as false positives, resulting in an underestimation of precision. Additionally,  a small number of hard negative samples may satisfy the cross-decoder-layer consistency criteria for missing objects. Neglecting the negative supervision applied to these challenging instances may weaken the model's discriminative capability. Consequently, future research could further refine candidate filtering strategies to more reliably distinguish true missing instances from hard negatives. Furthermore, online missing-annotation mining is particularly beneficial during self-training. Since the pseudo-annotations generated by the model often fail to encompass all target instances, online mining identifies missed instances and masks their negative supervision, thereby further enhancing the efficacy of self-training.

Lastly, the proposed PhraseAlign effectively alleviates fine-grained category confusion. However, for long-tail distributions or highly complex categories, performance remains constrained despite enhanced phrase-level supervision. Future research could explore the integration of visual instances to supplement appearance information and finer-grained attribute descriptions, thereby further enhancing the model's discriminative capability for fine-grained categories.

In summary, this study presents a new foundation model for open-vocabulary detection in remote sensing imagery, offering high accuracy and strong generalization to support applications with varying category demands.

\section{Conclusion}\label{sec6}

This study presents a multi-source joint training framework for open-vocabulary oriented object detection in remote sensing imagery, named Geo-DINO. First, to accommodate differences in image size and annotation format across datasets, the framework establishes a unified data organization and training strategy. By integrating selective HBB-to-OBB conversion, dynamic resolution, and size-aware dynamic batching, this strategy effectively improves joint training efficiency while preserving fine object details. Second, Geo-DINO introduces a comprehensive handling strategy to mitigate supervision conflicts caused by missing annotations without relying on auxiliary teacher models. Cross-layer consistency is first leveraged to mine unannotated candidates online and suppress their erroneous negative supervision, while cross-epoch stability further filters and recovers these candidates as valid positive samples. Lastly, to address the difficulty of distinguishing fine-grained similar categories, especially those sharing head nouns, a phrase-level visual-semantic alignment mechanism (PhraseAlign) is designed. By elevating the supervision granularity to holistic phrase concepts and incorporating inference reranking, PhraseAlign significantly enhances the model's fine-grained category discrimination. Ultimately, extensive experiments on multiple datasets and zero-shot cross-dataset evaluations demonstrate that Geo-DINO outperforms state-of-the-art methods, exhibiting both high detection accuracy and robust generalization capability. Therefore, this study provides practical insights and references for improving the accuracy and adaptability of open-vocabulary oriented object detection in remote sensing imagery.







\FloatBarrier
\appendix

\setcounter{figure}{0}
\setcounter{table}{0}
\renewcommand{\thefigure}{A\arabic{figure}}
\renewcommand{\thetable}{A\arabic{table}}

\ifdefined\theHfigure
    \renewcommand{\theHfigure}{appendix.\arabic{figure}}
\fi
\ifdefined\theHtable
    \renewcommand{\theHtable}{appendix.\arabic{table}}
\fi

\section*{Appendix}
\section{Datasets}\label{data}
The multi-source joint training set consists of 18 remote sensing datasets, and 274,370 images are used in each epoch. Table~\ref{tab:datasets} summarizes the original annotation format, the number of training classes, data division, the subsets used for training and evaluation, as well as the image dimensions of each dataset. It also reports the actual number of samples from each dataset used in training. 

\begin{table*}[!t]
\centering
\caption{Datasets used for joint training before self-training. Training image counts reflect the effective training set sizes after sampling.}
\label{tab:datasets}
\footnotesize
\setlength{\tabcolsep}{3pt}
\renewcommand{\arraystretch}{1.20}
\resizebox{\textwidth}{!}{%
    \begin{tabular}{@{}llcclccr@{}}
        \toprule
        Dataset & Data partitions & \makecell[c]{Native annotations} & \makecell[c]{Classes\\used} & \makecell[l]{Training data} & \makecell[c]{Evaluation split} & \makecell[c]{Training image size\\($W\times H$, pixels)} & \makecell[r]{Training\\images} \\
        \midrule
        DOTA-v2.0~\citep{ding2022dotav2} & Train / Val / Test & OBB & 18 & Train & Val & $1024 \times 1024$ & 22,656 \\
        DIOR~\citep{cheng2022diorr} & Train / Val / Test & OBB & 20 & Train + Val & Test & $800 \times 800$ & 11,725 \\
        FAIR1M2.0~\citep{sun2022fair1m} & Train / Val / Test & OBB & 37 & Train & Val & $800 \times 800$ & 49,573 \\
        HRSC2016~\citep{liu2017hrsc2016} & Train / Val / Test & HBB / OBB & 31 & Train + Val & Test & $[481, 1238] \times [411, 844]$ & 617 \\
        STAR~\citep{li2025star} & Train / Val / Test & OBB & 48 & Train subset & Val & $1024 \times 1024$ & 24,756 \\
        GLH-Bridge~\citep{li2024glhbridge} & Train / Val / Test & HBB / OBB & 1 & Train subset & Val & $1024 \times 1024$ & 59,540 \\
        ShipRSImageNet~\citep{zhang2021shiprsimagenet} & Train / Val / Test & HBB / OBB / Polygon & 50 & Train & Val & $[481, 1207] \times [411, 930]$ & 2,198 \\
        VEDAI~\citep{razakarivony2016vedai} & \textemdash{} & OBB & 11 & All images & \textemdash{} & $1024 \times 1024$ & 1,268 \\
        Power Plant~\citep{pan2025laedino} & Train / Val / Test & HBB & 4 & Train + Val & \textemdash{} & $[304, 997] \times [304, 997]$ & 861 \\
        RSOD~\citep{long2017rsod} & Four class subsets & HBB & 4 & All subsets & \textemdash{} & $[512, 1961] \times [512, 1193]$ & 936 \\
        UCAS-AOD~\citep{zhu2015ucasaod} & CAR/PLANE/NEG & OBB & 2 & All subsets & \textemdash{} & $[780, 1372] \times [499, 941]$ & 1,925 \\
        NWPU VHR-10~\citep{cheng2014nwpuvhr10} & Positive / Negative & HBB & 10 & Positive images & \textemdash{} & $[533, 1728] \times [358, 1028]$ & 650 \\
        VisDrone2019-DET~\citep{du2019visdronedet} & Train / Val / Test & HBB & 10 & Train & \textemdash{} & $[480, 2000] \times [360, 1500]$ & 6,471 \\
        xView~\citep{lam2018xview} & Train / Val & HBB & 60 & Train tiles & \textemdash{} & $800 \times 800$ & 24,767 \\
        WHU-Mix~\citep{luo2023whumix} & Train / Val & Polygon / Mask & 1 & Train & Val & \makecell[c]{$300 \times 300$;$512 \times 512$;$650 \times 650$} & 43,755 \\
        HRRSD~\citep{zhang2019hrrsd} & Train / Val / Test & HBB & 13 & Train + Val & Test & $[152, 10569] \times [152, 10569]$ & 10,818 \\
        SpaceNet2~\citep{vanetten2018spacenet} & Four AOIs & Polygon & 1 & Train (four AOIs) & \textemdash{} & $650 \times 650$ & 10,584 \\
        windTurbineDataSet~\citep{mi2023windturbine} & \textemdash{} & HBB & 1 & All images & \textemdash{} & $[321, 711] \times [406, 774]$ & 1,270 \\
        \midrule
        \multicolumn{7}{@{}l}{\textbf{Total training images}} & \textbf{274,370} \\
        \bottomrule
    \end{tabular}%
}

\par\vspace{4pt}
\begin{minipage}{\textwidth}
\footnotesize
\raggedright
\textit{Notes.}
(1) HBB: horizontal bounding box; OBB: oriented bounding box; Val: validation set; AOI: area of interest.
\par\smallskip
(2) STAR and GLH-Bridge use all training images with ground-truth annotations, plus a fixed subset of 5,000 images without ground-truth annotations from each dataset, sampled without replacement.
\par\smallskip
(3) Image sizes are measured before training-time augmentation and reported as width $\times$ height in pixels. For datasets with varying image sizes, $[W_{\min},W_{\max}]\times[H_{\min},H_{\max}]$ denotes the independent minimum--maximum ranges of image width and height, respectively.
\end{minipage}
\end{table*}

\section{Category Prompt Expansion Across Datasets}\label{prompt_extend}

In multi-source remote sensing datasets, the same visual category often bears varying textual names. For instance, aircraft may be labeled as ``plane'', ``airplane'', or ``aircraft'', while storage tanks may be expressed as ``storage tank'', ``oil storage tank'', or ``oil tank''. Using the original names as fixed prompts during joint training may reinforce associations between visually similar instances and dataset-specific terminology. To mitigate the impact of such naming discrepancies, this study introduces category-prompt expansion during training. By incorporating multiple semantically consistent textual expressions, this approach enables same-category samples across datasets to share common linguistic supervision.

Specifically, prompt expansion adheres to the principle of preserving original category semantics and annotation boundaries, solely increasing naming diversity without introducing additional descriptions like perspective, scene, shape, or scale. To this end, a candidate set is pre-constructed for each category, comprising the original name along with its generic synonyms and semantically aligned names from other datasets. For each image fed into the model, an expression is randomly sampled for each category, and all instances of that category within the image share this sampled expression.

For fine-grained categories, the expanded expressions must strictly maintain their original category hierarchy. On the one hand, critical distinguishing information within the original names (e.g., object variants, functions, or operating states) must be retained. On the other hand, broad parent classes like ship, aircraft, or vehicle are strictly prohibited from replacing specific sub-categories. Conversely, for categories possessing stable cross-dataset meanings and lacking necessary alternatives (e.g., building), the original prompts are directly adopted without forced expansion. Consequently, the same visual category is associated with multiple consistent textual expressions across different iterations, while original class assignments and annotation boundaries remain unchanged.

\section{Additional Experimental Settings}
\label{addition_exper_set}

\textbf{Loss Function Settings.} The weights for the classification loss, bounding box \(L_1\) loss, GIoU loss, and angle regression loss are set to 1, 5, 2, and 1, respectively. Focal Loss is adopted for classification with parameters \(\alpha=0.25\) and \(\gamma=2\), and Smooth L1 Loss is employed to supervise the Phase-Shifting Coder (PSC) encoding for angle regression. The phrase alignment loss weight is set to \(\lambda_{\mathrm{PA}} = 1.0\), and the inference fusion weight for combining token and phrase scores is set to \(\rho = 0.3\).

\textbf{Missing-annotation Mining Settings.} Online missing-annotation mining is activated from epoch 11 onward (\(E_0 = 10\)). The final-layer category-response threshold is set to \(\tau_s = 0.6\). The cross-layer consistency constraints are defined as follows: the per-layer confidence threshold \(\tau_v = 0.5\); the rotated IoU threshold between the intermediate and final-layer boxes \(\tau_g = 0.6\); and the stricter adjacent-layer threshold \(\tau_{\mathrm{adj}} = 0.7\). The maximum rotated IoU between a candidate and existing ground-truth annotations is restricted to \(\tau_{\mathrm{gt}} = 0.15\). The filtered candidates are then used to mask the corresponding negative classification supervision.

\textbf{Cross-epoch Candidate Filtering Settings.} Candidate predictions from epochs 11 to 24 are aggregated, and the cross-epoch association threshold is set to \(\tau_{\mathrm{assoc}} = 0.5\). A valid observation requires the corresponding category to be included in the prompt and the candidate to be fully within the valid image region. To be retained, a candidate group must satisfy the following: the minimum detection count \(n_{\min} = 3\); the detection frequency \(\tau_f = 0.5\); the mean category response \(\tau_{\mu} = 0.6\); and the mean pairwise rotated IoU \(\tau_{\rho} = 0.7\). Furthermore, the overlap threshold with existing annotations remains \(\tau_{\mathrm{gt}} = 0.15\).

\begin{table}[!t]
    \centering
    \caption{Per-class AP50 comparison on the FAIR1M2.0 validation set.}
    \label{tab:fair1m_per_class}
    \footnotesize
    \setlength{\tabcolsep}{3pt}
    \renewcommand{\arraystretch}{1.02}
    \resizebox{\columnwidth}{!}{%
        \begin{tabular}{@{}llrrr@{}}
            \toprule
            \shortstack[l]{Coarse\\Category} & \shortstack[l]{Sub\\Category} & \shortstack[r]{GT\\instances} & \shortstack[r]{Baseline\\AP50 (\%)} & \shortstack[r]{PA+RR\\AP50 (\%)} \\
            \midrule
            Airplane & Boeing 737 & 3,621 & 40.51 & 41.70~($+1.20$) \\
            & Boeing 777 & 546 & 12.44 & 11.34~($-1.10$) \\
            & Boeing 747 & 1,672 & 85.17 & 84.08~($-1.10$) \\
            & Boeing 787 & 1,348 & 48.53 & 45.30~($-3.23$) \\
            & Airbus A321 & 2,022 & 55.33 & 61.11~($+5.78$) \\
            & Airbus A220 & 4,137 & 46.27 & 45.91~($-0.37$) \\
            & Airbus A330 & 1,092 & 46.55 & 52.74~($+6.19$) \\
            & Airbus A350 & 659 & 62.35 & 64.36~($+2.01$) \\
            & COMAC C919 & 35 & 2.18 & 2.34~($+0.15$) \\
            & COMAC ARJ21 & 241 & 7.61 & 6.60~($-1.01$) \\
            & other-airplane & 8,093 & 73.39 & 75.37~($+1.98$) \\
            \midrule
            Ship & passenger ship & 2,285 & 32.45 & 39.83~($+7.39$) \\
            & motorboat & 13,819 & 65.12 & 66.77~($+1.65$) \\
            & fishing boat & 6,913 & 34.47 & 42.96~($+8.48$) \\
            & tugboat & 795 & 19.20 & 30.81~($+11.61$) \\
            & engineering ship & 4,394 & 40.07 & 42.17~($+2.10$) \\
            & liquid cargo ship & 1,676 & 35.84 & 32.28~($-3.56$) \\
            & dry cargo ship & 14,647 & 65.13 & 67.61~($+2.48$) \\
            & warship & 957 & 41.03 & 51.74~($+10.71$) \\
            & other-ship & 3,763 & 16.13 & 10.36~($-5.77$) \\
            \midrule
            Vehicle & small car & 114,870 & 72.74 & 72.67~($-0.07$) \\
            & bus & 1,207 & 26.80 & 34.93~($+8.14$) \\
            & cargo truck & 13,344 & 51.50 & 54.44~($+2.95$) \\
            & dump truck & 14,586 & 51.36 & 52.35~($+1.00$) \\
            & van & 126,592 & 72.19 & 73.37~($+1.19$) \\
            & trailer & 1,129 & 11.84 & 14.95~($+3.11$) \\
            & tractor & 67 & 0.76 & 0.90~($+0.14$) \\
            & truck tractor & 788 & 49.72 & 48.61~($-1.10$) \\
            & excavator & 737 & 31.98 & 35.96~($+3.98$) \\
            & other-vehicle & 6,215 & 10.91 & 6.48~($-4.42$) \\
            \midrule
            Court & baseball field & 748 & 88.53 & 87.50~($-1.03$) \\
            & basketball court & 702 & 53.25 & 55.70~($+2.45$) \\
            & football field & 856 & 66.22 & 62.16~($-4.06$) \\
            & tennis court & 2,420 & 86.65 & 88.78~($+2.13$) \\
            \midrule
            Road & roundabout & 534 & 59.72 & 67.21~($+7.49$) \\
            & intersection & 7,212 & 51.30 & 52.05~($+0.75$) \\
            & bridge & 1,241 & 52.38 & 51.11~($-1.26$) \\
            \bottomrule
        \end{tabular}%
    }
    \par\smallskip
    \begin{minipage}{\columnwidth}
        \footnotesize
        \raggedright
        \textit{Note.} GT denotes ground truth. PA+RR denotes PhraseAlign with reranking. Values in parentheses are changes from the baseline in percentage points.
    \end{minipage}
\end{table}

\begin{table}[!t]
    \centering
    \caption{Extended comparison of bidirectional category-pair confusion on the FAIR1M2.0 validation set.}
    \label{tab:fair1m_confusion_extended}
    \footnotesize
    \setlength{\tabcolsep}{3pt}
    \renewcommand{\arraystretch}{1.08}
    \resizebox{\columnwidth}{!}{%
        \begin{tabular}{@{}lrr@{}}
            \toprule
            Category pair & \shortstack[r]{Baseline\\count} & \shortstack[r]{PA+RR\\count ($\Delta$Count)} \\
            \midrule
            \multicolumn{3}{@{}l}{\textit{Aircraft}} \\
            Boeing 737 $\leftrightarrow$ Airbus A220 & 3,116 & 3,669~($+553$) \\
            Boeing 737 $\leftrightarrow$ other-airplane & 701 & 894~($+193$) \\
            Airbus A321 $\leftrightarrow$ Airbus A220 & 646 & 496~($-150$) \\
            Airbus A330 $\leftrightarrow$ Airbus A350 & 260 & 137~($-123$) \\
            Airbus A330 $\leftrightarrow$ other-airplane & 208 & 109~($-99$) \\
            \midrule
            \multicolumn{3}{@{}l}{\textit{Ships}} \\
            fishing boat $\leftrightarrow$ other-ship & 2,775 & 1,205~($-1{,}570$) \\
            dry cargo ship $\leftrightarrow$ other-ship & 1,222 & 437~($-785$) \\
            passenger ship $\leftrightarrow$ dry cargo ship & 845 & 492~($-353$) \\
            passenger ship $\leftrightarrow$ other-ship & 480 & 171~($-309$) \\
            motorboat $\leftrightarrow$ fishing boat & 926 & 625~($-301$) \\
            \midrule
            \multicolumn{3}{@{}l}{\textit{Vehicles}} \\
            small car $\leftrightarrow$ van & 85,493 & 82,431~($-3{,}062$) \\
            small car $\leftrightarrow$ dump truck & 5,653 & 4,991~($-662$) \\
            cargo truck $\leftrightarrow$ van & 4,574 & 4,968~($+394$) \\
            small car $\leftrightarrow$ other-vehicle & 1,805 & 1,440~($-365$) \\
            dump truck $\leftrightarrow$ van & 4,314 & 4,073~($-241$) \\
            \midrule
            \multicolumn{3}{@{}l}{\textit{Courts}} \\
            basketball court $\leftrightarrow$ tennis court & 30 & 49~($+19$) \\
            baseball field $\leftrightarrow$ basketball court & 4 & 8~($+4$) \\
            \midrule
            \multicolumn{3}{@{}l}{\textit{Roads}} \\
            roundabout $\leftrightarrow$ intersection & 38 & 12~($-26$) \\
            intersection $\leftrightarrow$ bridge & 19 & 7~($-12$) \\
            \midrule
            \multicolumn{3}{@{}l}{\textit{Cross-group pairs}} \\
            motorboat $\leftrightarrow$ small car & 49 & 33~($-16$) \\
            dry cargo ship $\leftrightarrow$ cargo truck & 1 & 12~($+11$) \\
            Boeing 737 $\leftrightarrow$ dump truck & 13 & 3~($-10$) \\
            football field $\leftrightarrow$ intersection & 2 & 14~($+12$) \\
            \bottomrule
        \end{tabular}%
    }
    \par\smallskip
    \begin{minipage}{\columnwidth}
        \footnotesize
        \raggedright
        \textit{Note.} Counts sum wrong-class responses in both directions. PA+RR denotes PhraseAlign with reranking.
    \end{minipage}
\end{table}

\section{Supplementary Results on the Effectiveness of PhraseAlign}
\label{supple_phrase_align}

To supplement the evaluation of PhraseAlign, particularly its effectiveness in recognizing fine-grained categories, this Appendix reports the complete per-category AP50 and extended category confusion results on the FAIR1M2.0 dataset. FAIR1M2.0 is a fine-grained object detection dataset for high-resolution remote sensing imagery with oriented bounding box annotations, comprising 37 fine-grained sub-categories grouped into 5 major categories: aircraft, ships, vehicles, sports fields, and road facilities. This taxonomy requires the model to recognize the major categories while distinguishing specific aircraft models, ship types, and vehicle types.

Table~\ref{tab:fair1m_per_class} presents the AP50 for all 37 categories under the baseline and the combined PhraseAlign plus reranking configurations, including the number of ground-truth instances and the corresponding AP variations for each category. Specifically, AP50 improves in 24 categories but declines in 13, indicating that the responses to this mechanism vary across different categories. These results provide more detailed evidence for the overall accuracy and category-group analyses in the main text.

Table~\ref{tab:fair1m_confusion_extended} provides an extended analysis of bidirectional confusion statistics for 23 category pairs, spanning the five major groups (aircraft, ships, vehicles, courts, and roads) along with their cross-group pairs.

\section{Qualitative Results of Online Missing-Object Mining}
\label{append_miss_vis}

\begin{figure*}[!t]
    \centering

    \includegraphics[width=\linewidth,height=0.130\textheight,keepaspectratio]
    {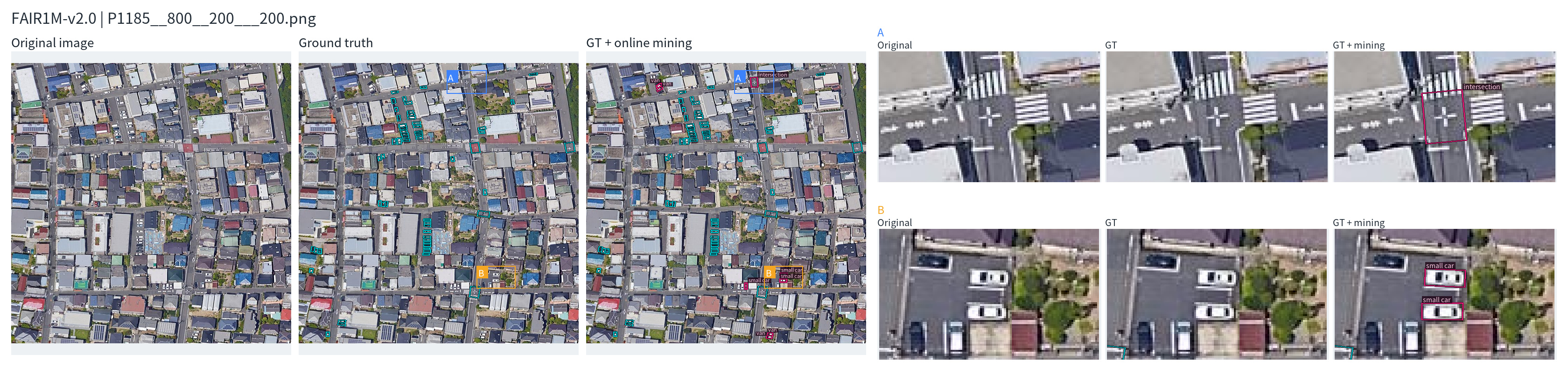}\par\vspace{2pt}

    \includegraphics[width=\linewidth,height=0.130\textheight,keepaspectratio]
    {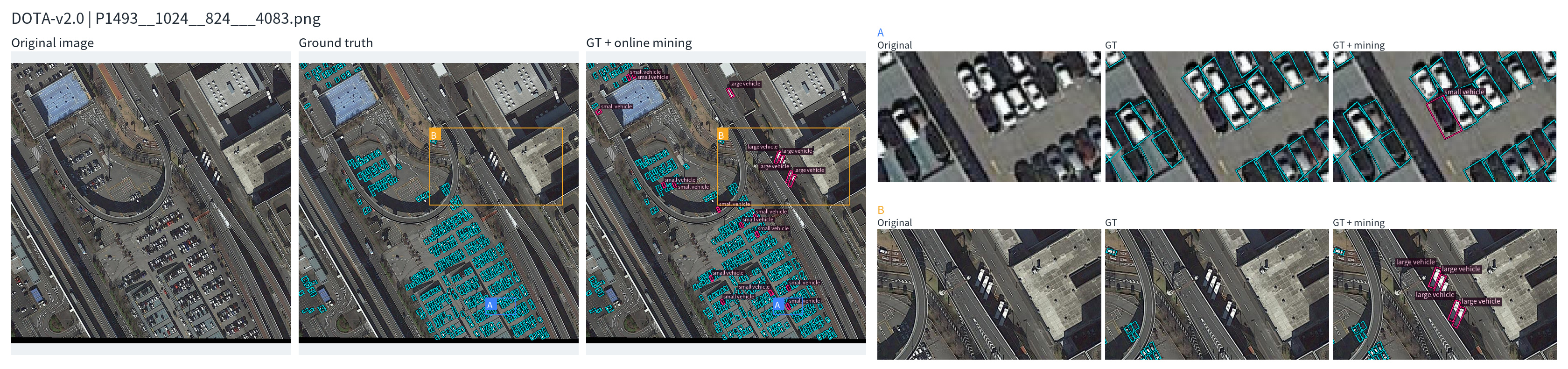}\par\vspace{2pt}

    \includegraphics[width=\linewidth,height=0.130\textheight,keepaspectratio]
    {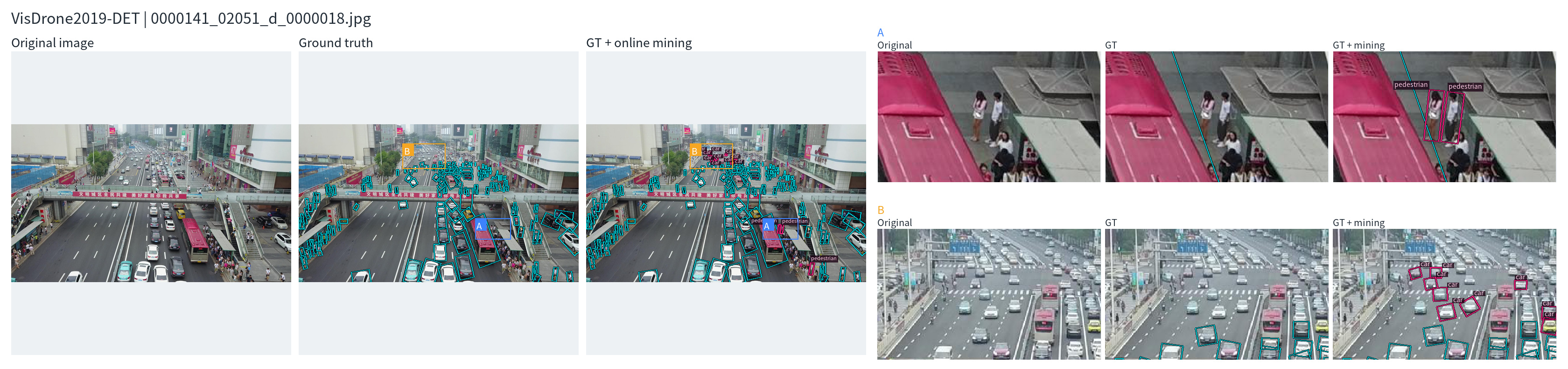}\par\vspace{2pt}

    \includegraphics[width=\linewidth,height=0.130\textheight,keepaspectratio]
    {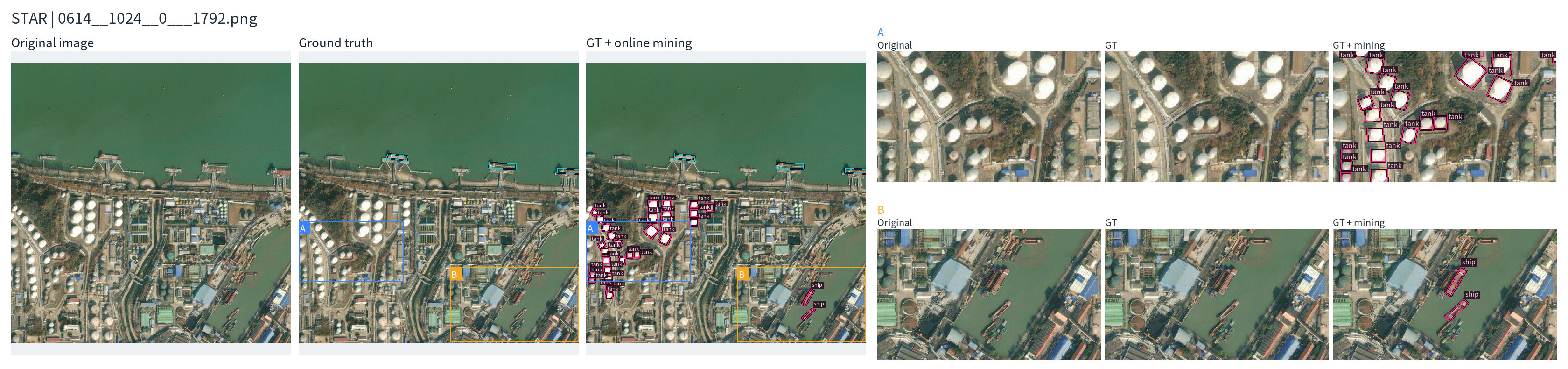}\par\vspace{2pt}

    \includegraphics[width=\linewidth,height=0.130\textheight,keepaspectratio]
    {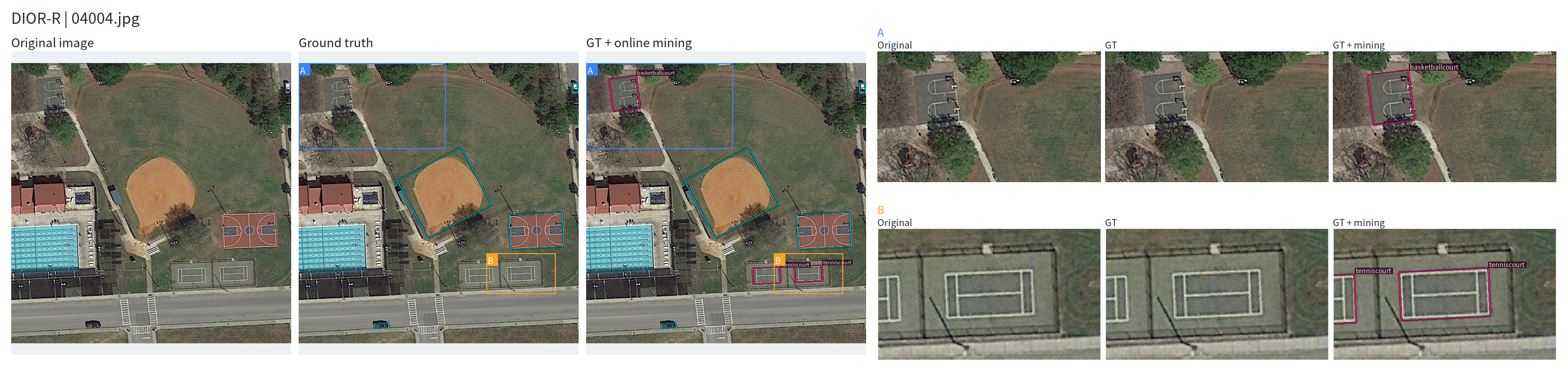}\par\vspace{2pt}

    \includegraphics[width=\linewidth,height=0.130\textheight,keepaspectratio]
    {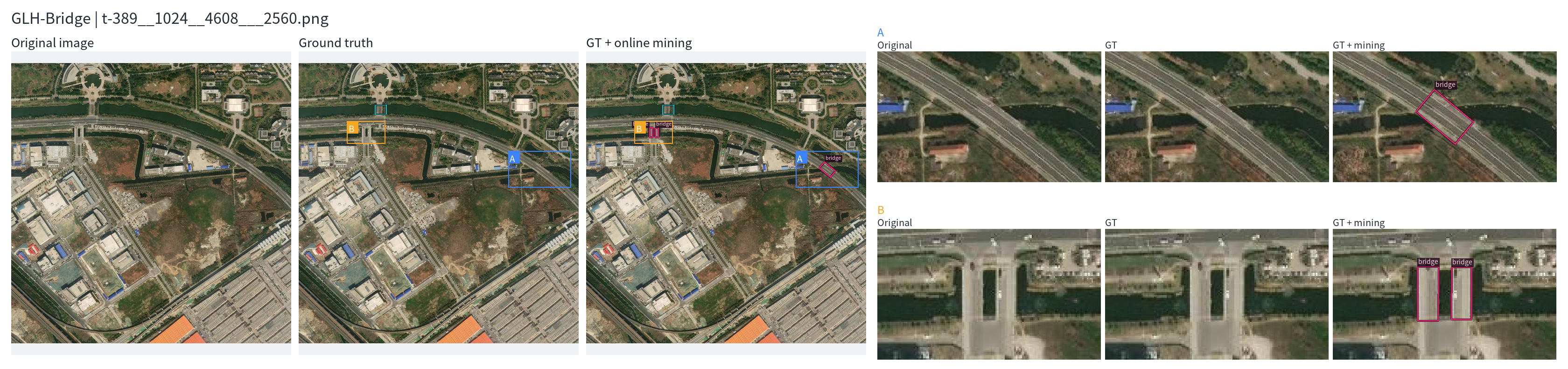}\par\vspace{2pt}

    \includegraphics[width=\linewidth,height=0.130\textheight,keepaspectratio]
    {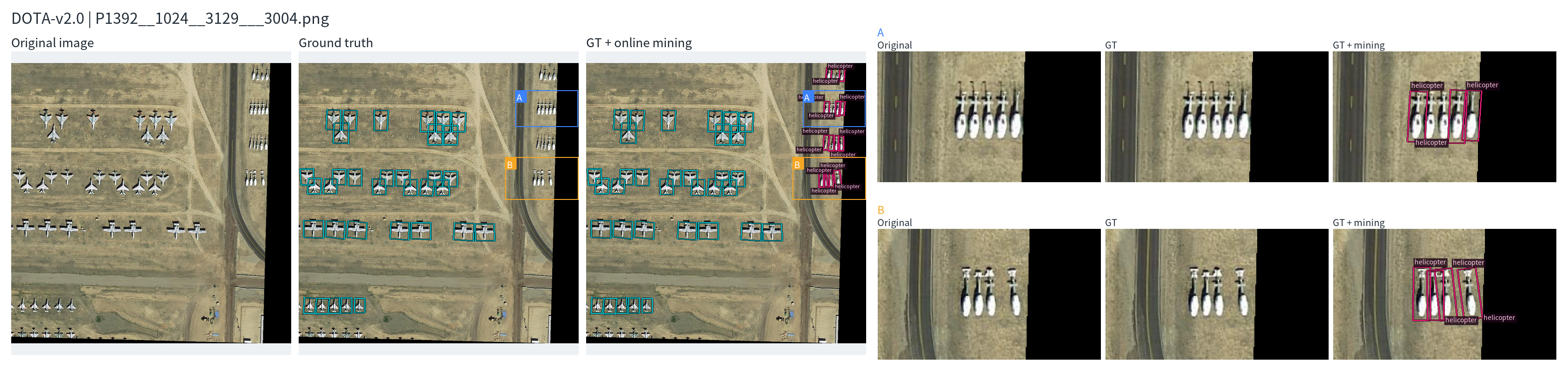}

    \caption{Qualitative examples of online missing-object mining. Each row shows the original image, ground-truth annotations, and an overlay of annotations and mined candidates, with two enlarged regions.}
    \label{fig:qualitative_mining}
\end{figure*}

Fig.~\ref{fig:qualitative_mining} supplements the ablation analysis of missing-object mining in the main text with qualitative examples from different remote sensing datasets, covering vehicles, ships, helicopters, and bridges. Each example uses online predictions from a single training epoch and presents the original image, the original ground-truth (GT) annotations, and an overlay of GT annotations and mined candidates, together with enlarged views of two local regions. The enlarged views reveal visually identifiable objects absent from the original annotations but detected as candidates, including densely arranged small instances and objects in complex backgrounds. These examples illustrate the ability of online mining to identify potentially unannotated objects. The overall reliability of the candidate set is assessed through manual review of randomly sampled candidates in the main text.

\begin{table*}[!t]
    \centering
    \caption{Per-category AP50 on the unseen DOSR dataset.}
    \label{tab:dosr_per_class}
    \resizebox{\textwidth}{!}{
        \begin{tabular}{l c c c c c c c c c c c c c c c c c c c c c}
            \toprule
            \textbf{Method} & \textbf{BCV.} & \textbf{Fis.} & \textbf{DeB.} & \textbf{Yac.} & \textbf{FTS.} & \textbf{Mul.} & \textbf{Tug} & \textbf{Com.} & \textbf{Spe.} & \textbf{Car.} & \textbf{Cru.} & \textbf{Flo.} & \textbf{Tan.} & \textbf{DeS.} & \textbf{Sub.} & \textbf{Con.} & \textbf{Bar.} & \textbf{Tra.} & \textbf{Aux.} & \textbf{Mli.} & \textbf{mAP50} \\
            \midrule
            YOLO-World-R     & 6.60 & 6.90 & 1.80 & 58.50 & 0.60 & 0.40 & 24.00 & 0.00 & 34.40 & 22.50 & 6.40 & 0.70 & 15.90 & 1.00 & 39.00 & 8.80 & 1.40 & 1.20 & 9.90 & 29.10 & 13.46 \\
            LAE-DINO-R       & \textbf{10.35} & 7.51 & 0.58 & 17.31 & 1.23 & 0.02 & 29.64 & 0.08 & 11.31 & 7.66 & 13.04 & 0.84 & 14.60 & 1.09 & 59.79 & \textbf{24.73} & 0.93 & 0.21 & 4.56 & 9.24 & 10.74 \\
            Grounding DINO-R & 5.58 & 13.66 & 2.29 & 51.63 & 1.12 & 0.96 & 3.04 & 0.14 & 17.02 & 1.61 & 3.95 & 1.71 & 0.70 & \textbf{1.68} & 59.59 & 1.68 & \textbf{2.03} & 2.19 & 9.97 & 39.16 & 10.99 \\
            OpenRSD          & 4.65 & \textbf{23.77} & \textbf{19.29} & \textbf{58.65} & \textbf{9.20} & \textbf{2.25} & \textbf{80.21} & 0.01 & 44.64 & \textbf{67.04} & \textbf{32.81} & 2.67 & 43.39 & 1.43 & \textbf{94.55} & 13.97 & 0.68 & 4.44 & 0.78 & 70.65 & \textbf{28.75} \\
            LocateAnything   & 0.35 & 0.06 & 0.00 & 10.50 & 0.00 & 0.26 & 0.00 & 0.00 & 1.52 & 0.02 & 0.29 & 1.05 & 4.76 & 0.06 & 0.00 & 8.36 & 0.00 & 0.11 & 0.23 & 0.10 & 1.38 \\
            OTA-Det-L        & 7.41 & 15.57 & 10.96 & 48.92 & 1.29 & 0.71 & 68.73 & \textbf{0.19} & \textbf{50.29} & 5.30 & 27.05 & 5.90 & \textbf{49.44} & 1.53 & 3.49 & 3.70 & 0.44 & \textbf{19.16} & 8.90 & \textbf{74.92} & 20.20 \\
            ITC-OVAD         & 5.00 & 18.60 & 1.51 & 48.36 & 0.05 & 0.13 & 45.20 & \textbf{0.19} & 9.83 & 5.31 & 3.78 & \textbf{25.08} & 38.47 & 0.46 & 0.01 & 0.74 & 0.66 & 2.92 & 6.29 & 19.44 & 11.60 \\
            \midrule
            \textbf{Geo-DINO} & 5.35 & 12.19 & 3.95 & 45.10 & 1.43 & 1.05 & 42.70 & 0.07 & 44.34 & 4.56 & 4.37 & 0.82 & 41.62 & 0.97 & 66.28 & 4.03 & 1.24 & 10.82 & \textbf{12.79} & 40.73 & 17.22 \\
            \bottomrule
        \end{tabular}
    }
    \par\smallskip
    \begin{minipage}{\textwidth}
        \footnotesize
        \raggedright
        \textit{Note.} Category abbreviations follow the official DOSR dataset~\citep{han2022dosr}. The categories, in column order, are bulk cargo vessel (BCV.), fishing boat (Fis.), deckbarge (DeB.), yacht (Yac.), flat traffic ship (FTS.), multihull (Mul.), tug (Tug), communication ship (Com.), speedboat (Spe.), cargo (Car.), cruise (Cru.), floating crane (Flo.), tanker (Tan.), deckship (DeS.), submarine (Sub.), container (Con.), barge (Bar.), transport (Tra.), auxiliary ship (Aux.), and military ship (Mli.).
    \end{minipage}
\end{table*}

\begin{table*}[!t]
    \centering
    \caption{Per-category AP50 on the unseen SODA-A dataset.}
    \label{tab:sodaa_per_class}
    \resizebox{\textwidth}{!}{
        \begin{tabular}{l c c c c c c c c c c}
            \toprule
            \textbf{Method} & \textbf{Airplane} & \textbf{Helicopter} & \textbf{Small Veh.} & \textbf{Large Veh.} & \textbf{Ship} & \textbf{Container} & \textbf{Storage Tank} & \textbf{Swim. Pool} & \textbf{Windmill} & \textbf{mAP50} \\
            \midrule
            YOLO-World-R     & 74.00 & 0.70 & 67.10 & 36.00 & 77.80 & 13.10 & 64.60 & 58.20 & 38.80 & 47.80 \\
            LAE-DINO-R       & 73.52 & 4.36 & 46.09 & 35.97 & 67.20 & 0.39 & 64.34 & 73.69 & 45.38 & 45.66 \\
            Grounding DINO-R & 77.59 & 28.08 & 49.63 & 45.17 & 71.19 & 0.01 & 55.75 & 55.89 & 44.07 & 47.49 \\
            OpenRSD          & \textbf{85.26} & 38.78 & \textbf{76.94} & 39.73 & \textbf{88.71} & 11.32 & \textbf{73.34} & \textbf{77.65} & \textbf{51.53} & \textbf{60.36} \\
            LocateAnything  & 32.48 & 5.12 & 2.99 & 0.44 & 0.99 & 0.28 & 8.76 & 42.92 & 0.04 & 10.45 \\
            OTA-Det-L        & 70.90 & 1.95 & 40.40 & 41.91 & 57.14 & 6.75 & 51.84 & 66.26 & 29.96 & 40.79 \\
            ITC-OVAD         & 83.93 & 3.68 & 46.03 & \textbf{45.90} & 73.52 & 0.09 & 62.09 & 68.01 & 20.41 & 44.85 \\
            \midrule
            \textbf{Geo-DINO} & 83.47 & \textbf{51.96} & 60.75 & 35.52 & 78.42 & \textbf{16.23} & 72.99 & 70.35 & 51.23 & 57.88 \\
            \bottomrule
        \end{tabular}
    }
\end{table*}

\begin{table}[pos=p]
    \centering
    \caption{Per-category AP50 on the unseen UAV-OBB dataset.}
    \label{tab:uavobb_per_class}
    \resizebox{\columnwidth}{!}{
        \begin{tabular}{l c c c c c c c}
            \toprule
            \textbf{Method} & \textbf{Bike} & \textbf{Bus} & \textbf{Car} & \textbf{Other Veh.} & \textbf{Taxi} & \textbf{Truck} & \textbf{mAP50} \\
            \midrule
            YOLO-World-R     & 0.00 & 60.90 & 49.40 & 2.80 & 20.60 & 3.50 & 22.86 \\
            LAE-DINO-R       & \textbf{32.58} & 59.07 & 66.40 & 0.00 & 2.84 & 6.54 & 27.90 \\
            Grounding DINO-R & 13.38 & 73.59 & 71.78 & \textbf{36.80} & 0.00 & 24.04 & 36.60 \\
            OpenRSD          & 1.56 & 23.05 & 47.92 & 8.62 & 50.13 & 13.54 & 24.14 \\
            LocateAnything  & 9.34 & 76.36 & 60.62 & 2.88 & 43.41 & 17.80 & 35.07 \\
            OTA-Det-L        & 24.88 & 68.46 & 55.15 & 3.22 & \textbf{78.03} & 13.49 & \textbf{40.54} \\
            ITC-OVAD         & 0.52 & 41.17 & 55.18 & 4.54 & 16.04 & 3.30 & 20.12 \\
            \midrule
            \textbf{Geo-DINO} & 16.90 & \textbf{82.07} & \textbf{75.92} & 1.21 & 0.10 & \textbf{25.78} & 33.66 \\
            \bottomrule
        \end{tabular}
    }
\end{table}

\begin{table}[pos=p]
    \centering
    \caption{Per-category AP50 on the unseen DroneVehicle-RGB dataset.}
    \label{tab:drone_rgb_per_class}
    \resizebox{\columnwidth}{!}{
        \begin{tabular}{l c c c c c c}
            \toprule
            \textbf{Method} & \textbf{Car} & \textbf{Truck} & \textbf{Bus} & \textbf{Van} & \textbf{Freight Car} & \textbf{mAP50} \\
            \midrule
            YOLO-World-R     & 67.20 & 9.10 & 10.60 & 3.00 & \textbf{5.90} & 19.16 \\
            LAE-DINO-R       & 71.85 & 19.11 & 17.40 & 6.96 & 0.72 & 23.21 \\
            Grounding DINO-R & 73.19 & 25.34 & 28.75 & \textbf{8.03} & 3.27 & 27.72 \\
            OpenRSD          & 68.02 & 5.80 & 10.08 & 4.29 & 5.16 & 18.67 \\
            LocateAnything  & 41.09 & 6.88 & 10.23 & 0.71 & 0.77 & 11.93 \\
            OTA-Det-L        & 69.24 & 15.61 & 29.71 & 5.61 & 5.08 & 25.05 \\
            ITC-OVAD         & 72.22 & 4.43 & 15.81 & 3.17 & 5.81 & 20.29 \\
            \midrule
            \textbf{Geo-DINO} & \textbf{74.93} & \textbf{27.16} & \textbf{46.61} & 6.22 & 0.39 & \textbf{31.06} \\
            \bottomrule
        \end{tabular}
    }
\end{table}

\begin{table}[pos=p]
    \centering
    \caption{Per-category AP50 on the unseen DroneVehicle-IR dataset.}
    \label{tab:drone_ir_per_class}
    \resizebox{\columnwidth}{!}{
        \begin{tabular}{l c c c c c c}
            \toprule
            \textbf{Method} & \textbf{Car} & \textbf{Truck} & \textbf{Bus} & \textbf{Van} & \textbf{Freight Car} & \textbf{mAP50} \\
            \midrule
            YOLO-World-R     & 64.50 & 6.10 & 5.90 & 5.20 & 2.60 & 16.87 \\
            LAE-DINO-R       & 68.32 & 7.02 & 8.30 & \textbf{10.87} & 1.77 & 19.26 \\
            Grounding DINO-R & 61.32 & \textbf{13.69} & 15.44 & 3.12 & 2.61 & 19.24 \\
            OpenRSD          & 58.20 & 1.68 & 2.42 & 1.10 & 0.57 & 12.79 \\
            LocateAnything  & 49.87 & 1.03 & 13.55 & 0.21 & 0.99 & 13.13 \\
            OTA-Det-L        & \textbf{74.13} & 4.42 & 12.56 & 2.38 & \textbf{2.93} & 19.28 \\
            ITC-OVAD         & 71.81 & 2.02 & 8.61 & 1.82 & 2.20 & 17.29 \\
            \midrule
            \textbf{Geo-DINO} & 69.33 & 12.57 & \textbf{28.60} & 2.61 & 0.29 & \textbf{22.68} \\
            \bottomrule
        \end{tabular}
    }
\end{table}

\section{Supplementary results for cross-dataset evaluation}
\label{supple_cross-dataset}

To further comprehensively verify the generalization capability of the proposed method, this Appendix details the per-category accuracy comparisons on the four unseen remote sensing datasets. Specifically, \textbf{DOSR}~\citep{han2022dosr} is primarily utilized for fine-grained ship detection, covering 20 categories of vessels with various functions; \textbf{SODA-A }~\citep{cheng2023soda} is a large-scale multi-category dataset for aerial imagery; \textbf{UAV-OBB}~\citep{ahmad2026uavobb} focuses on common vehicle detection from Unmanned Aerial Vehicle (UAV) perspectives; and \textbf{DroneVehicle}~\citep{sun2022dronevehicle} includes cross-modal data consisting of visible RGB and infrared (IR) imagery, mainly covering 5 categories such as cars, trucks, and buses. The detailed category definitions and per-category accuracy results for all methods are provided in Tables \ref{tab:dosr_per_class} to \ref{tab:drone_ir_per_class}.

\section{Supplementary Qualitative Detection Results}
\label{supple_visual_results}

\begin{figure*}[pos=t]
    \centering

    \includegraphics[width=0.19\linewidth]{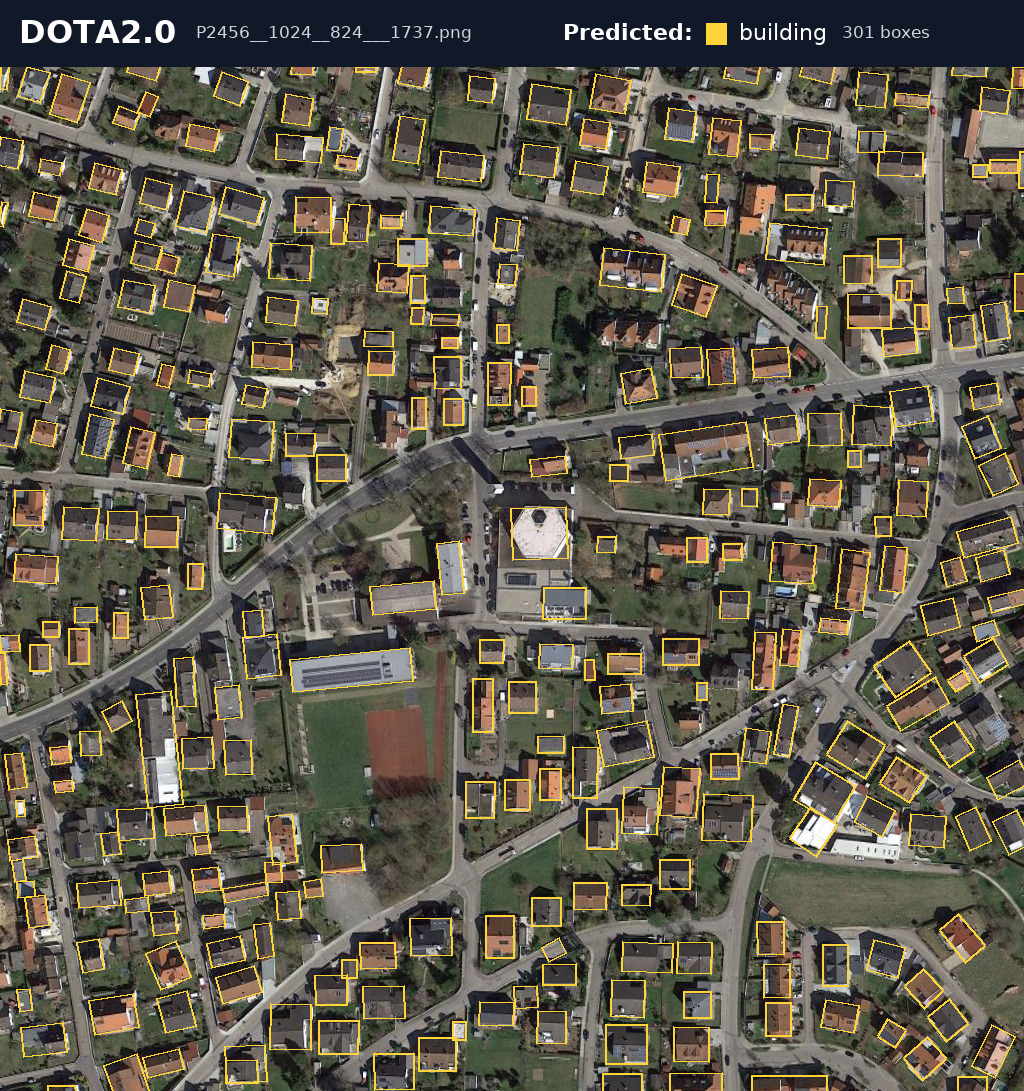}%
    \hfill
    \includegraphics[width=0.19\linewidth]{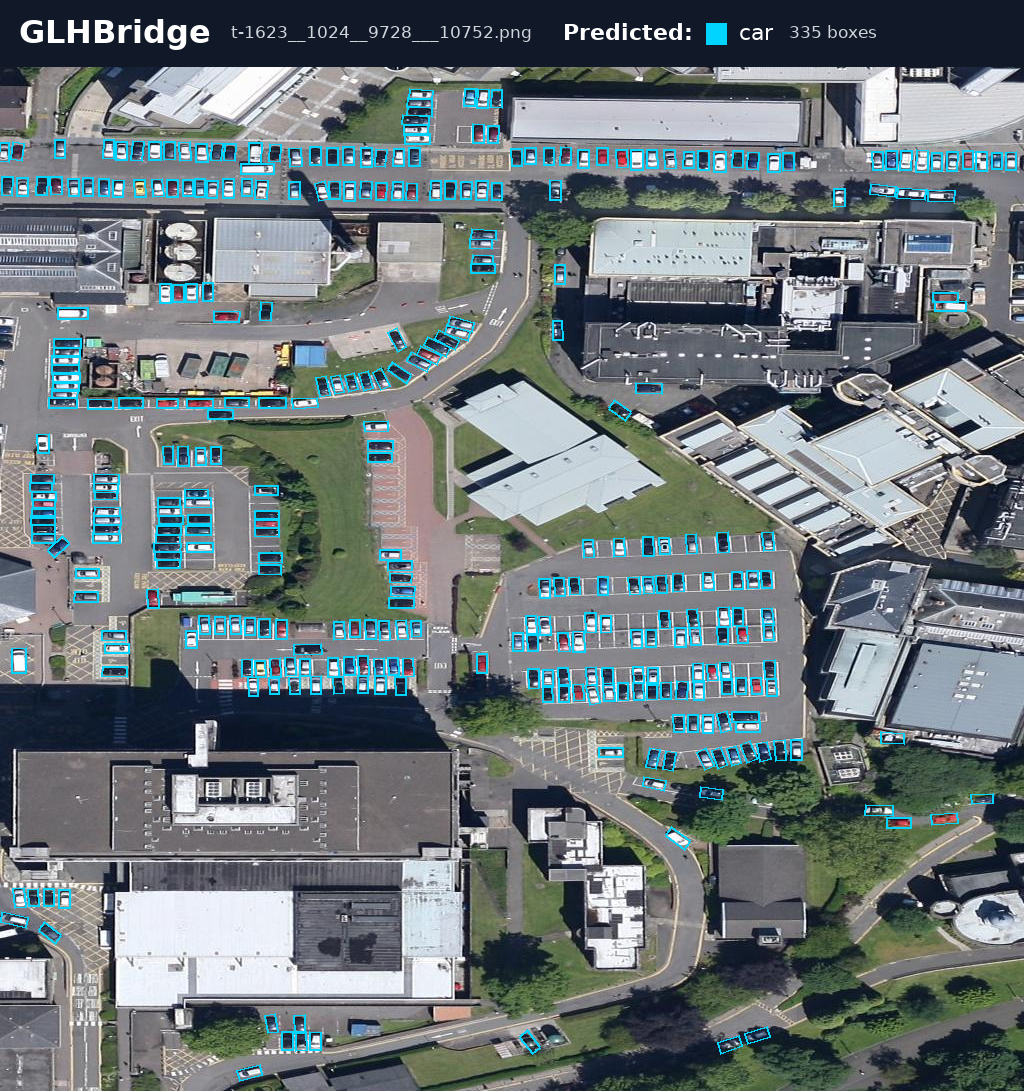}%
    \hfill
    \includegraphics[width=0.19\linewidth]{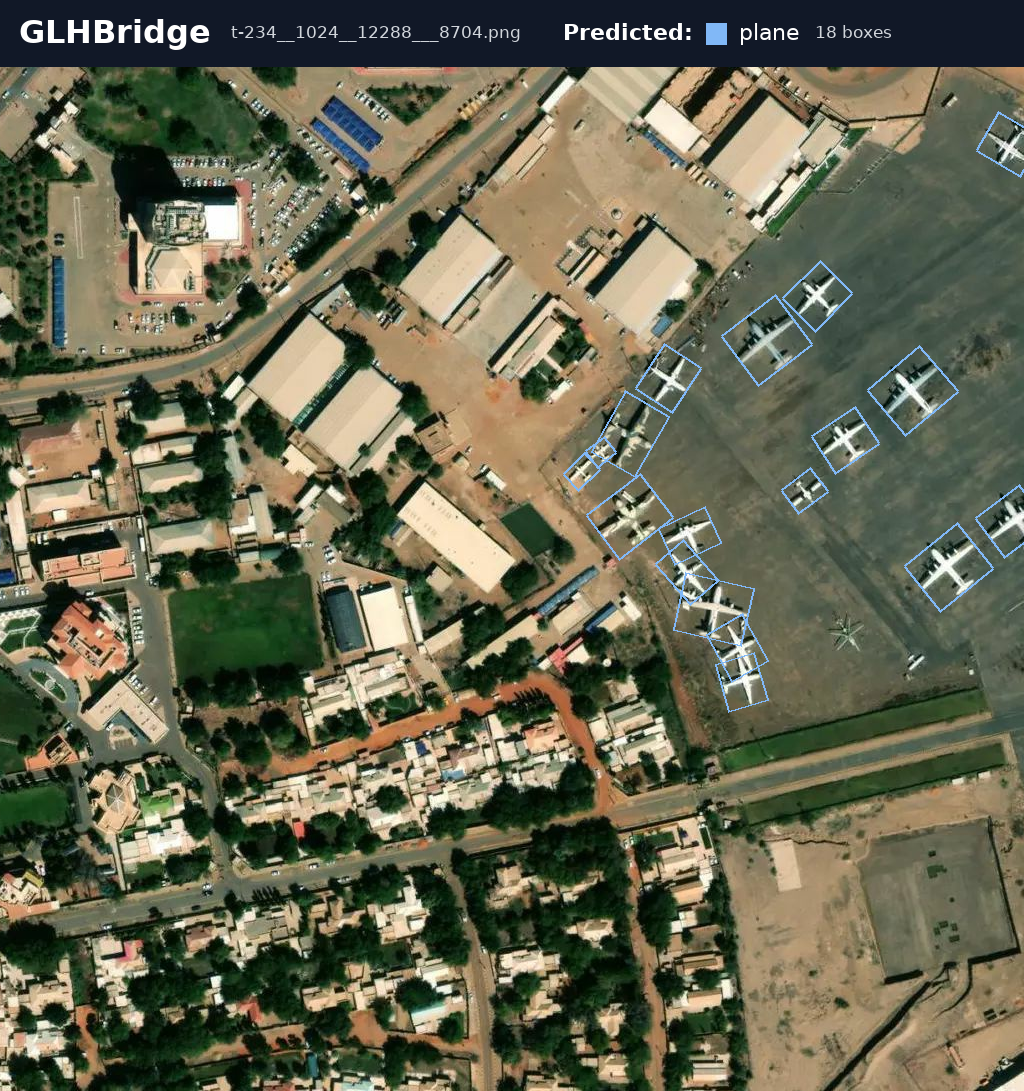}%
    \hfill
    \includegraphics[width=0.19\linewidth]{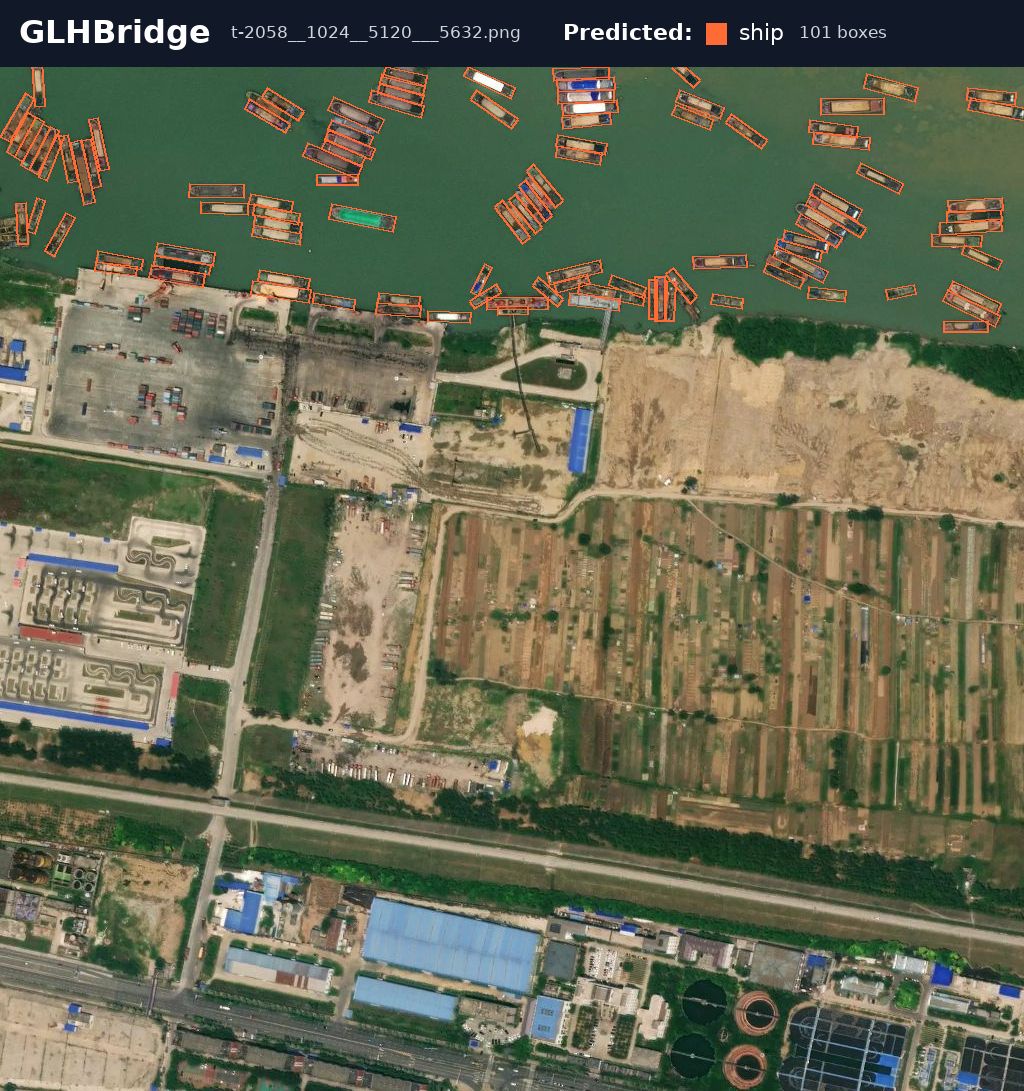}%
    \hfill
    \includegraphics[width=0.19\linewidth]{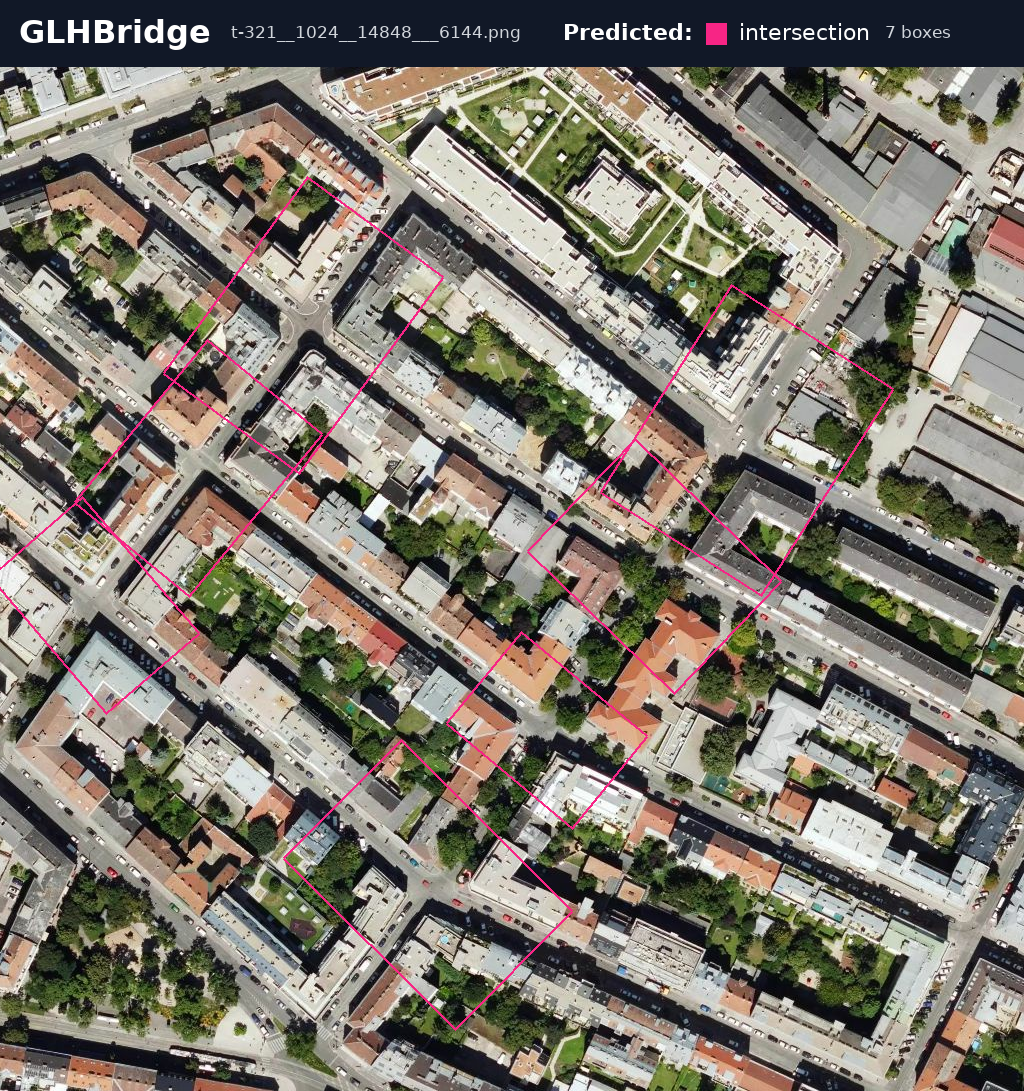}\par
    \vspace{2mm}

    \includegraphics[width=0.19\linewidth]{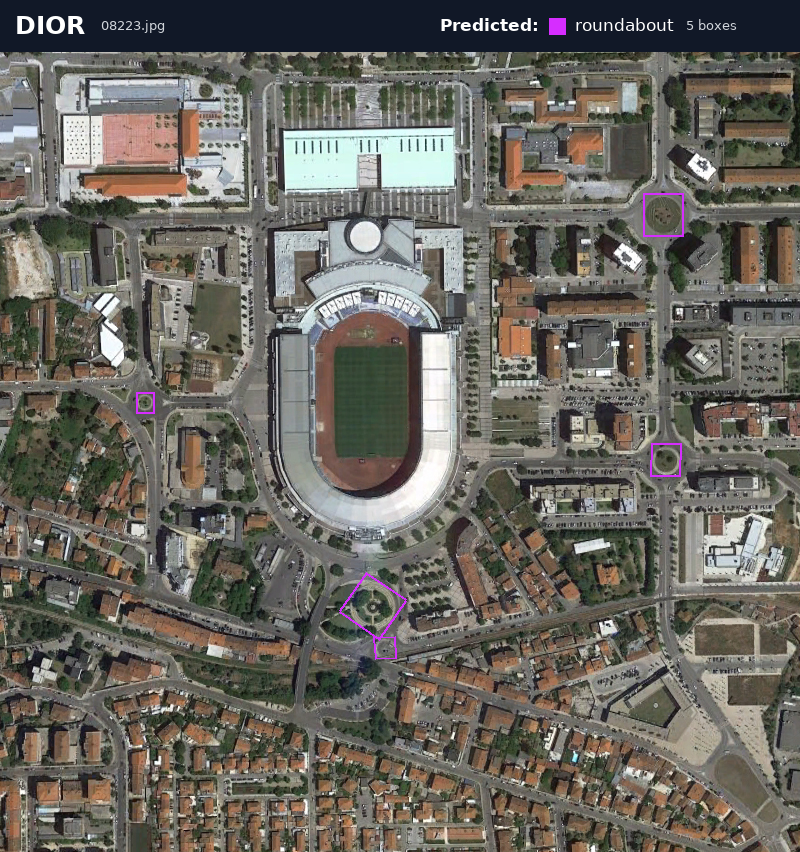}%
    \hfill
    \includegraphics[width=0.19\linewidth]{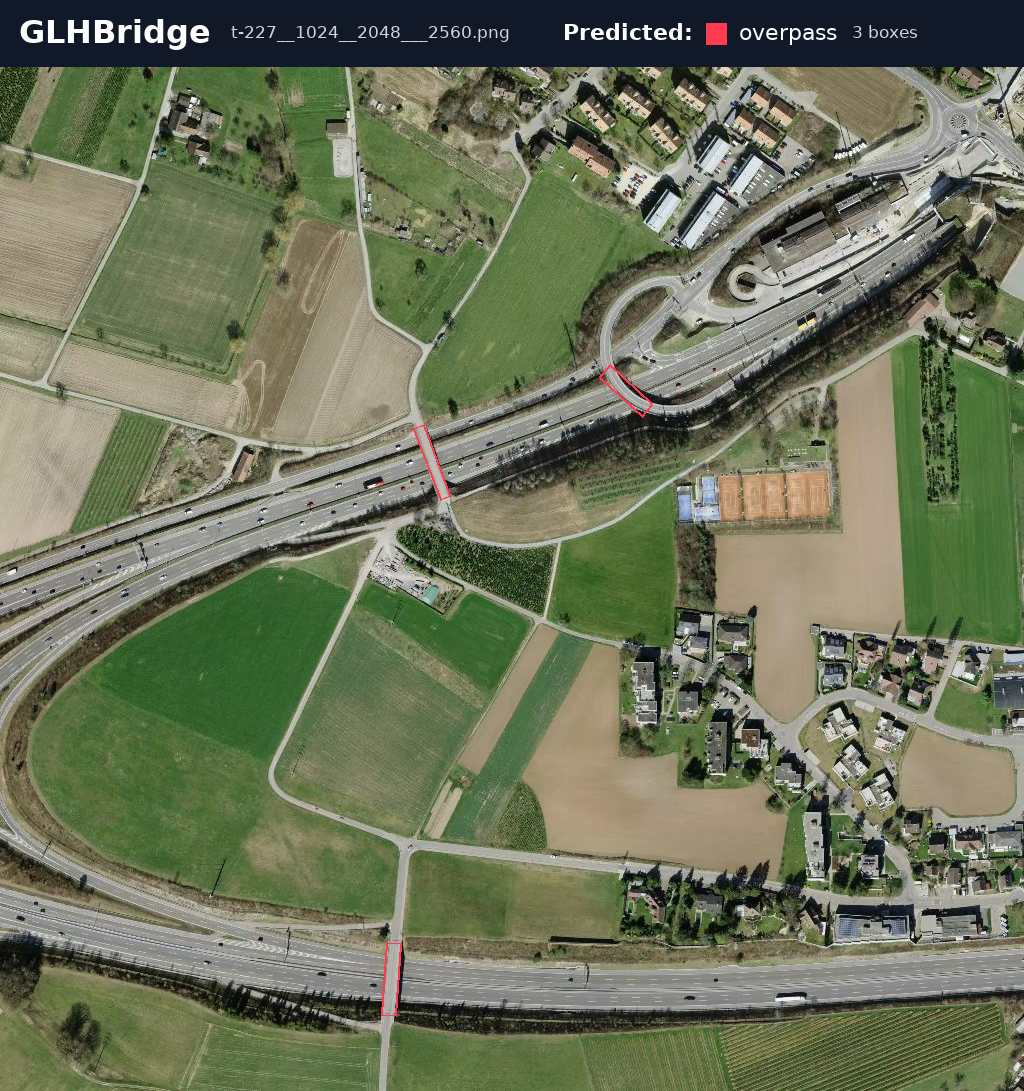}%
    \hfill
    \includegraphics[width=0.19\linewidth]{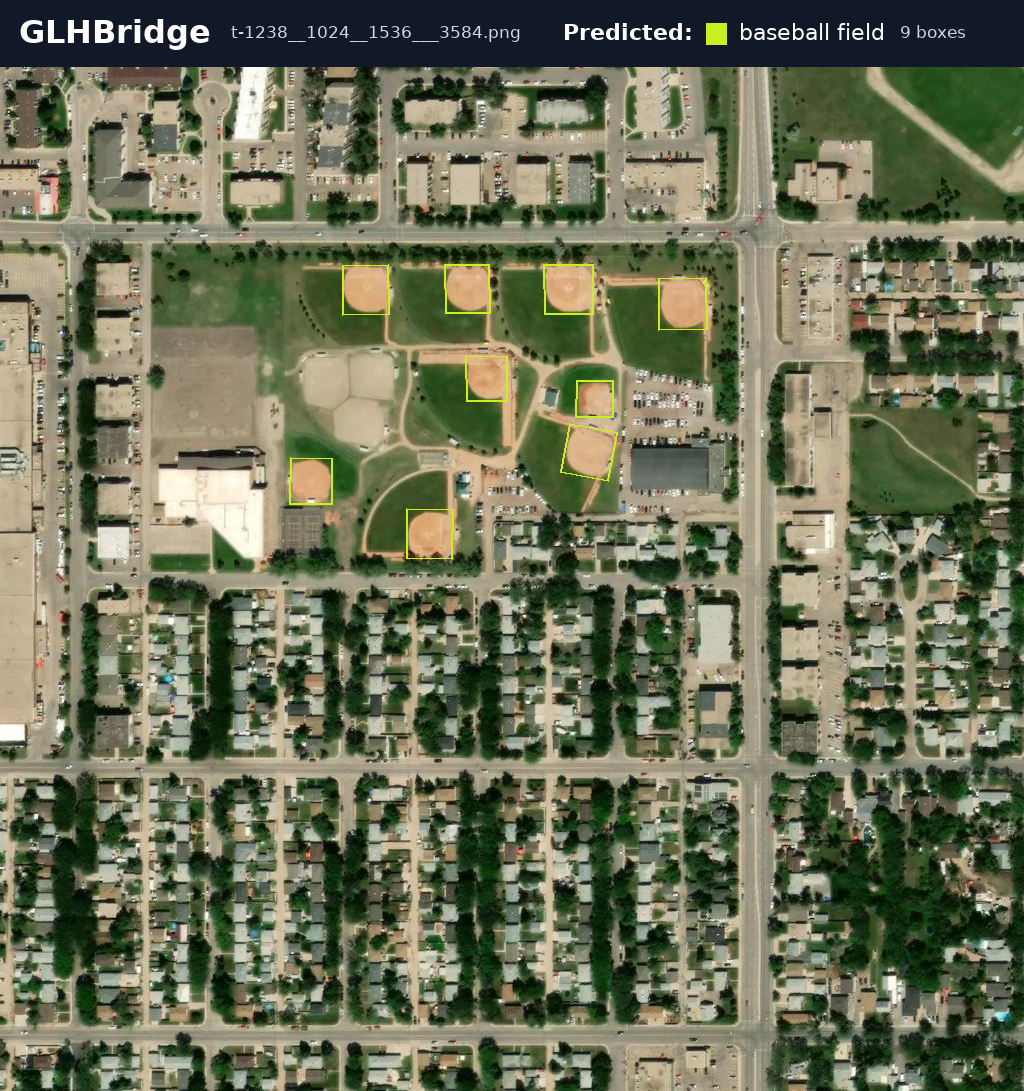}%
    \hfill
    \includegraphics[width=0.19\linewidth]{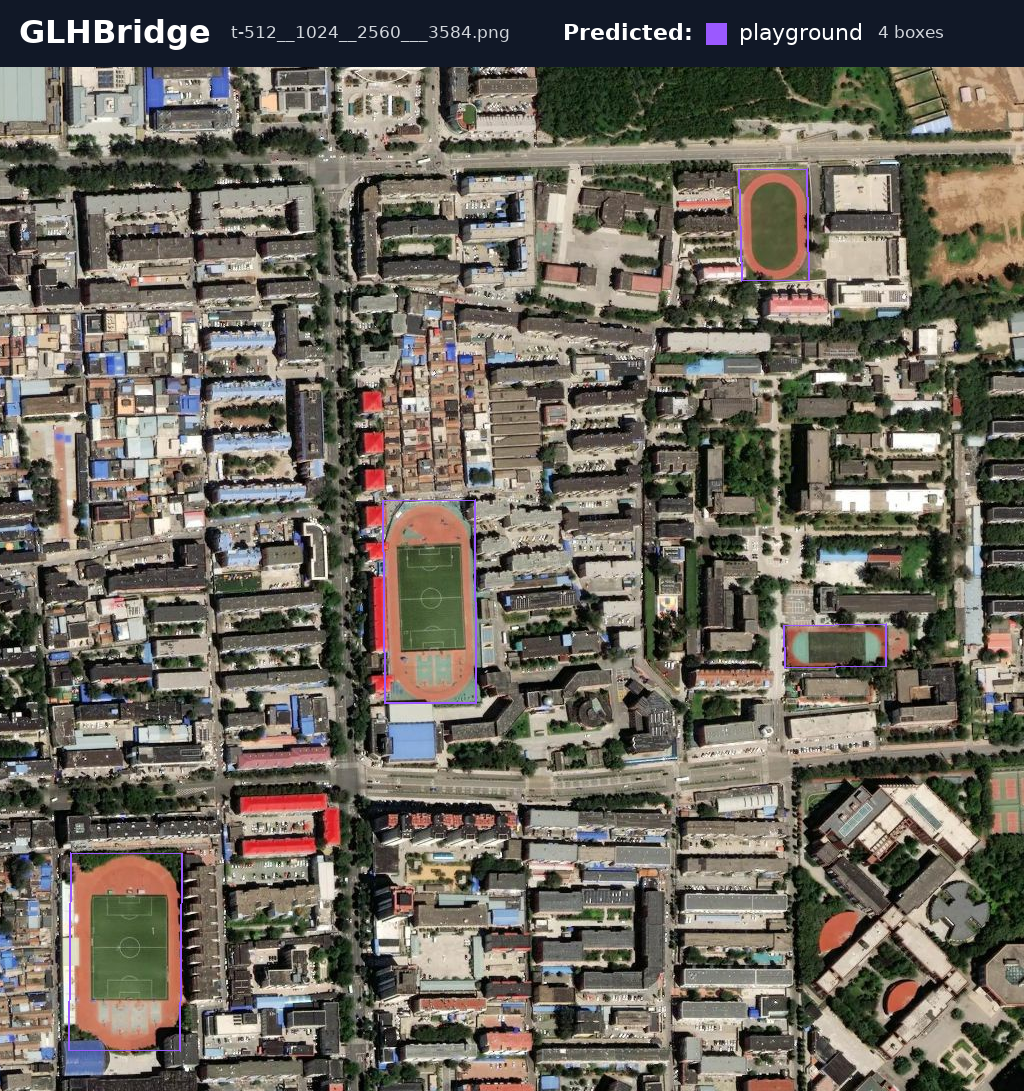}%
    \hfill
    \includegraphics[width=0.19\linewidth]{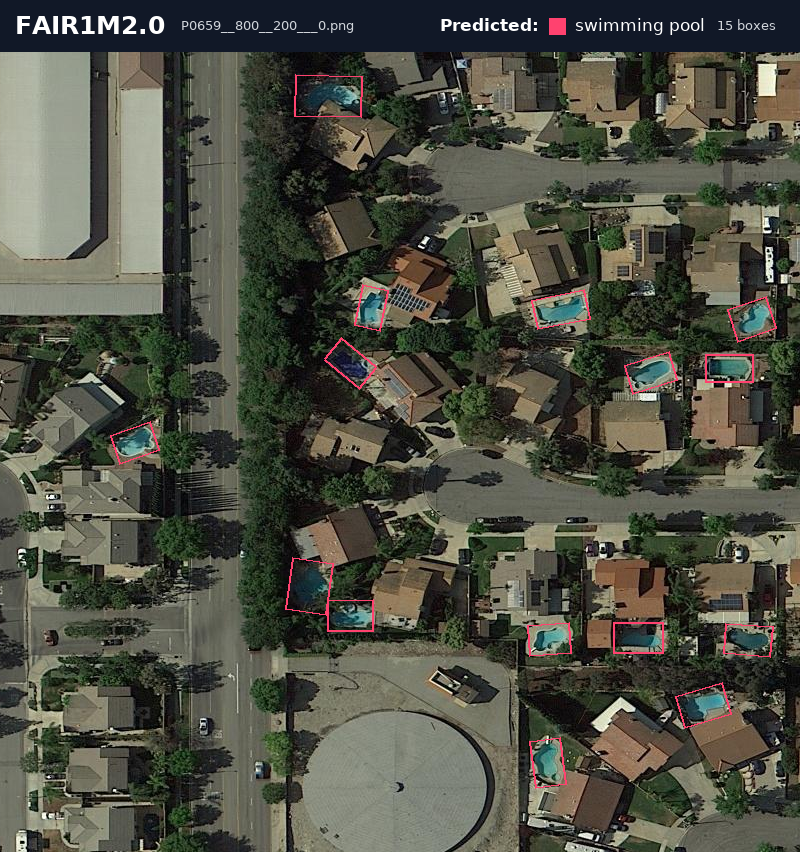}\par
    \vspace{2mm}

    \includegraphics[width=0.19\linewidth]{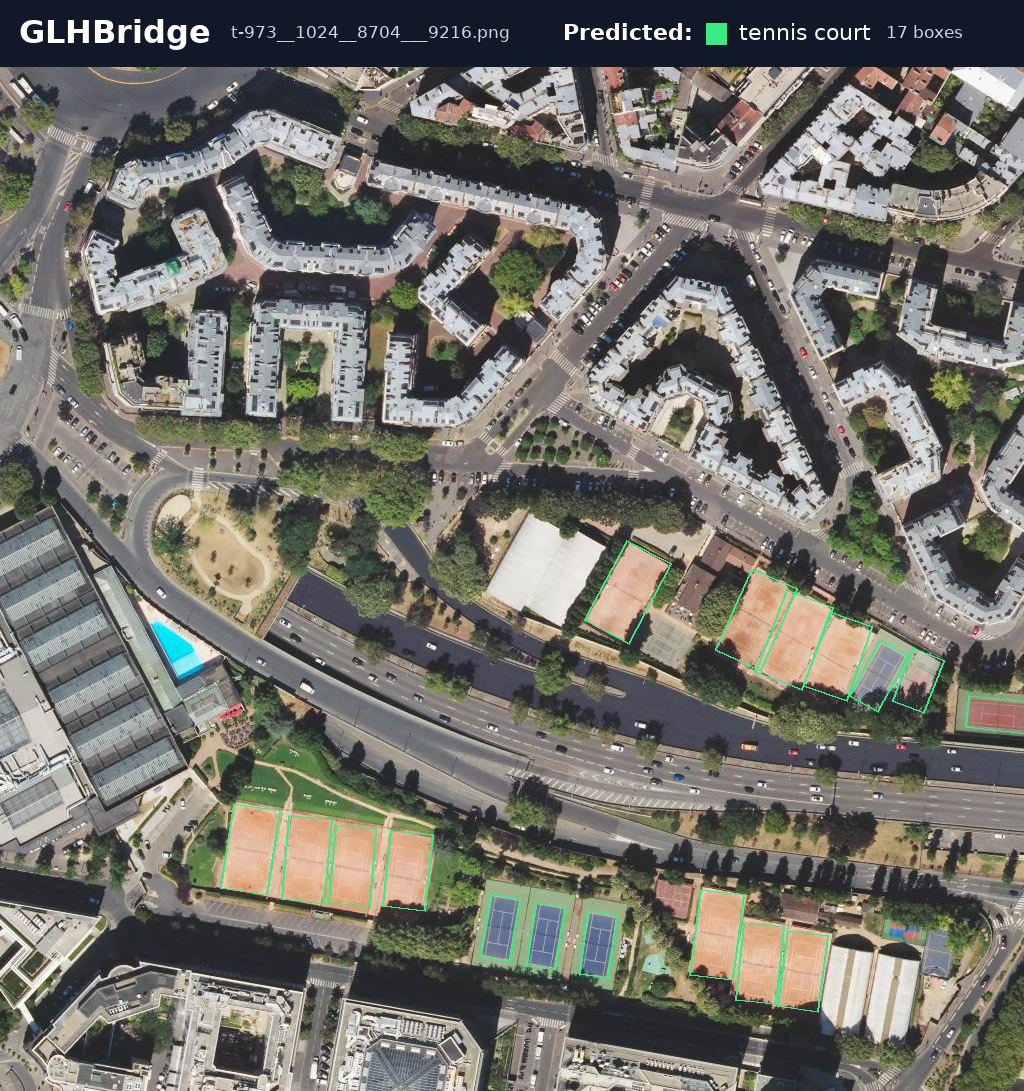}%
    \hfill
    \includegraphics[width=0.19\linewidth]{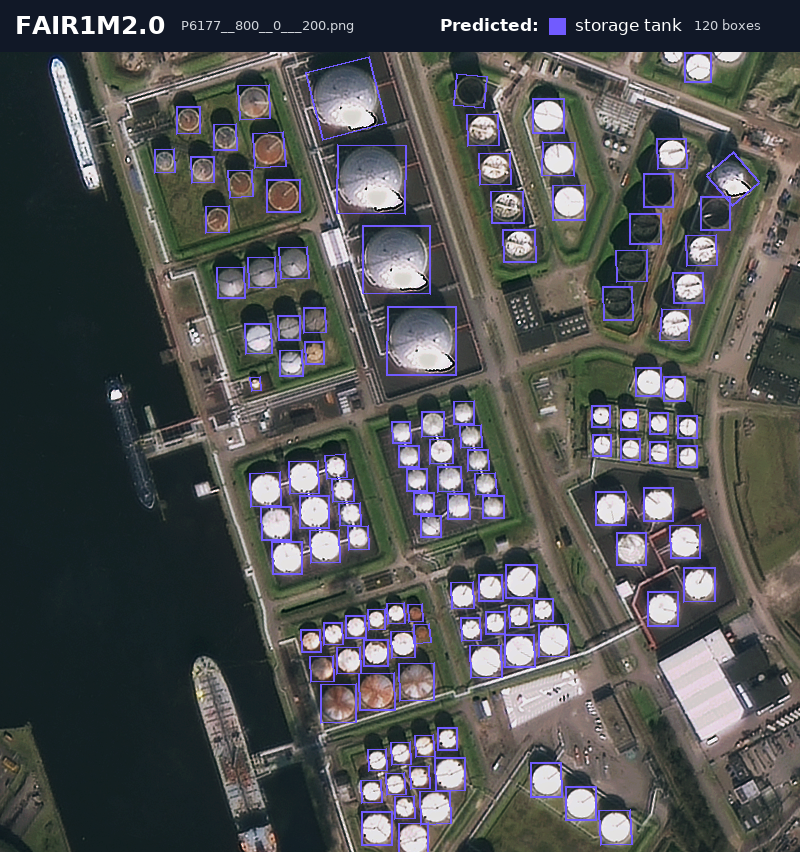}%
    \hfill
    \includegraphics[width=0.19\linewidth]{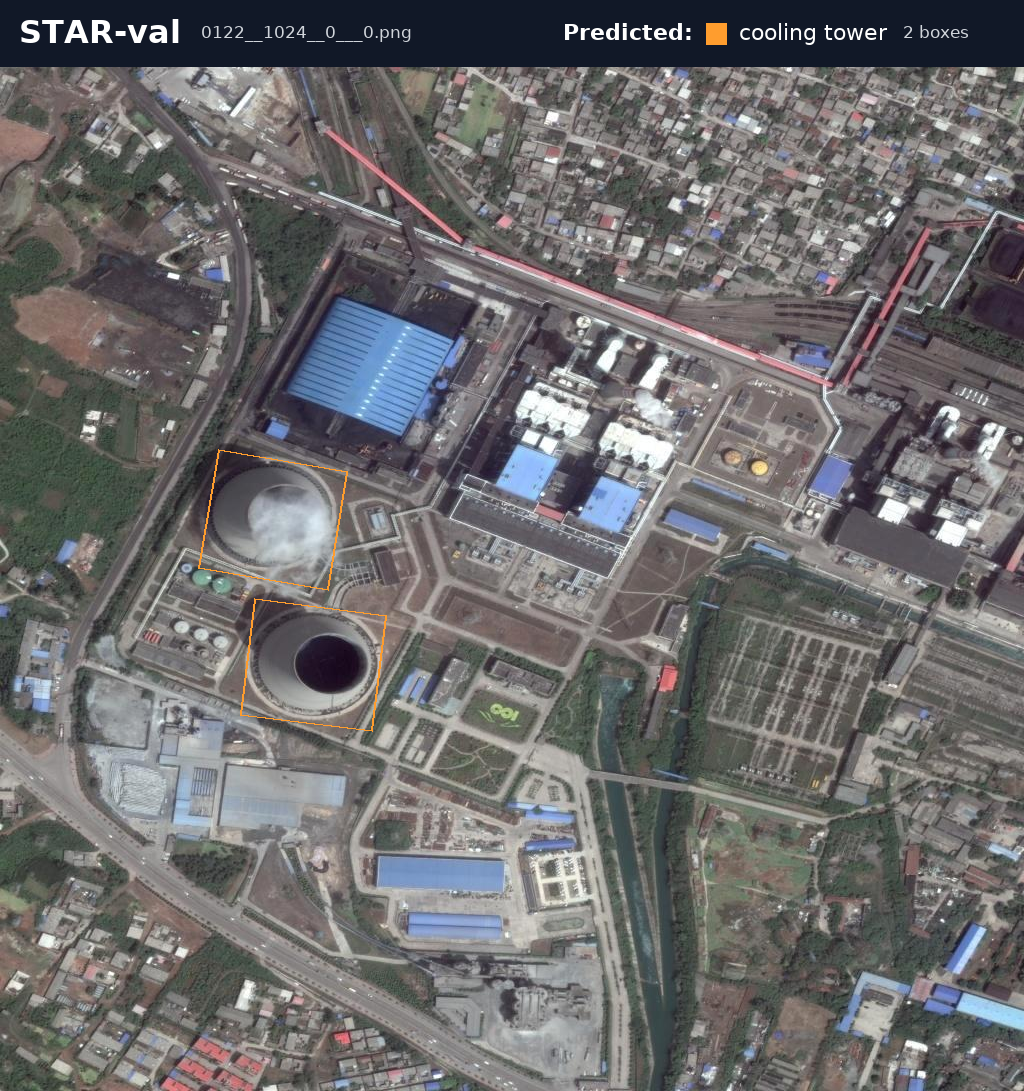}%
    \hfill
    \includegraphics[width=0.19\linewidth]{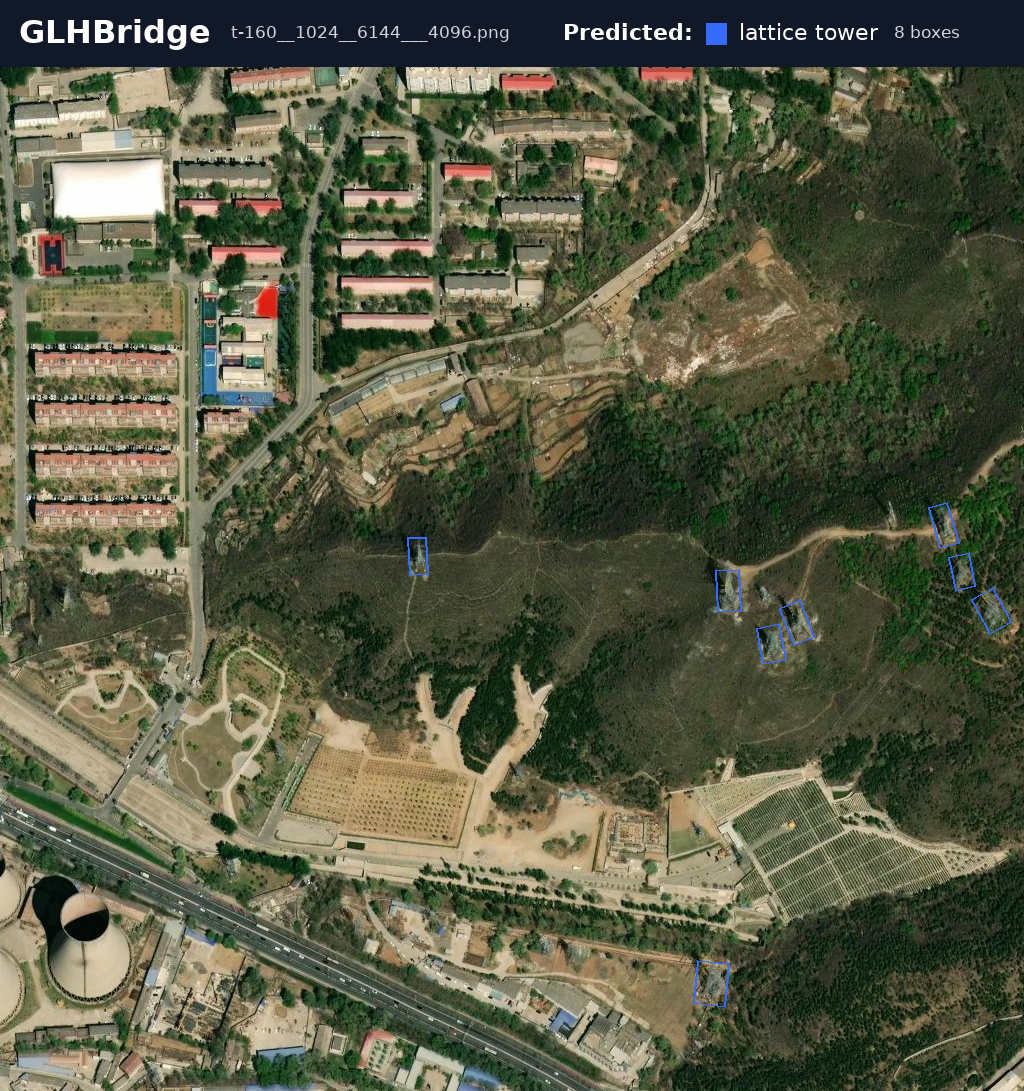}%
    \hfill
    \includegraphics[width=0.19\linewidth]{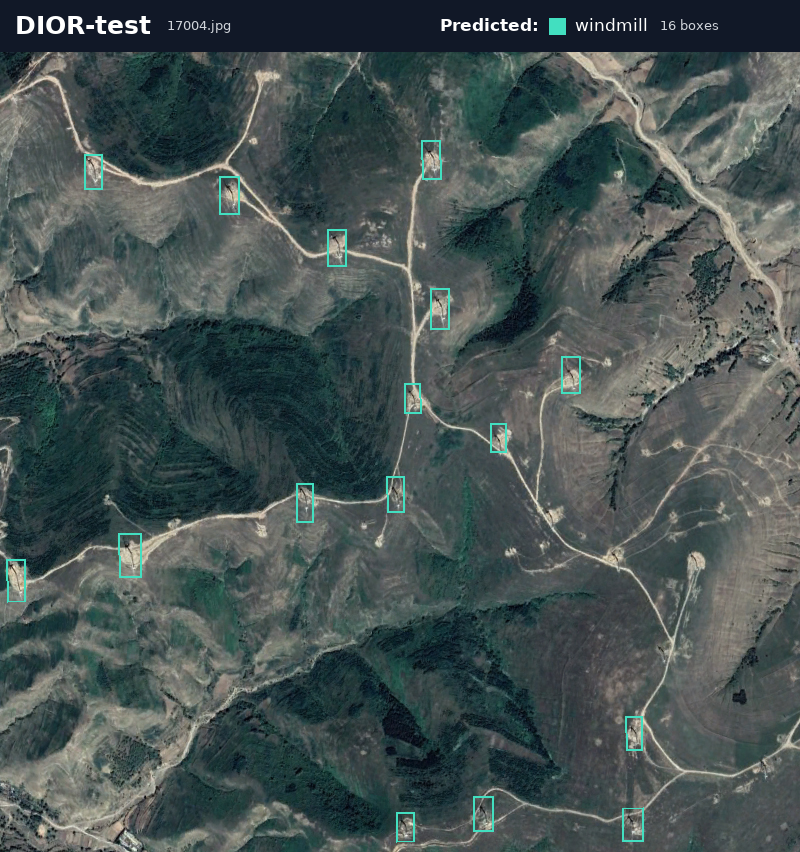}\par

    \caption{Supplementary qualitative detection results of Geo-DINO for
    15 object categories in remote sensing imagery. Predicted oriented
    bounding boxes are overlaid on each image. The data source, the text-specified predicted category, and the predicted box count are indicated at the top of each panel.}
    \label{fig:supplement_visual_results}
\end{figure*}

Beyond the representative categories presented in the main text, this Appendix provides supplementary qualitative detection results for 15 object categories across multiple remote sensing datasets, as shown in Fig.~\ref{fig:supplement_visual_results}. These categories include storage tanks, swimming pools, overpasses, various sports fields, intersections, and windmills, further demonstrating the detection capability of Geo-DINO under a broader vocabulary.

\printcredits

\section*{Acknowledgements}

This work was funded by the National Key Research and Development Program of China, grant number 2025YFB391\newline{}0302; the Guangxi Science and Technology Program, grant number GKFN2600640051; and the National Natural Science Foundation of China, grant numbers 42394061 and 42371451.

\section*{Declaration of generative AI and AI-assisted technologies in the manuscript preparation process}
During the preparation of this work, the authors used ChatGPT (OpenAI) and DeepSeek for language polishing and grammatical refinement. After using these tools, the authors reviewed and edited the content as needed and take full responsibility for the content of the published article.


\bibliographystyle{cas-model2-names}

\bibliography{references}



\end{document}